%% file: terminalworld_multimodal.tex
\documentclass[10pt,twocolumn,letterpaper]{article}
\PassOptionsToPackage{nameinlink}{cleveref}

\usepackage[pagenumbers]{cvpr}

\input{preamble}

\input{math_commands.tex}

\usepackage[utf8]{inputenc}
\usepackage[T1]{fontenc}
\usepackage{amsfonts}
\usepackage{nicefrac}
\usepackage{microtype}
\usepackage{pifont}

\usepackage{xspace}
\newcommand{\benchmark}{{{TerminalWorld Multimodal}}\xspace}
\input{tables/task-counts}

\usepackage{tikz}

\newcommand{\graycircle}[1]{%
  \tikz[baseline=(char.base)]{
    \node[
      shape=circle,
      fill=gray!30,
      text=black,
      inner sep=0.2pt,
      minimum size=1em,
      font=\sffamily\small
    ] (char) {#1};}}

\newcommand{\parabf}[1]{\smallskip \noindent\textbf{#1}\xspace}

\usepackage{wrapfig}
\usepackage{makecell}
\usepackage{multirow}
\usepackage{stfloats}

\definecolor{cvprblue}{rgb}{0.21,0.49,0.74}
\usepackage[pagebackref,breaklinks,colorlinks,allcolors=cvprblue]{hyperref}

\AtEndPreamble{\crefname{appendix}{Supp.}{Supp.}}

\def\confName{CVPR}
\def\confYear{2027}

\title{\benchmark: Agentic Terminal Use Is Visual}

\newcommand\blfootnote[1]{%
  \begingroup
  \renewcommand\thefootnote{}\footnote{#1}%
  \addtocounter{footnote}{-1}%
  \endgroup
  \ignorespaces
}
\author{
  Zhaoyang Chu$^{*}$ \quad
  Tianyi Zhao$^{*}$ \quad
  Shuaiting Li$^{*}$ \quad
  Peter O'Hearn \\
  Mark Harman \quad
  Earl T. Barr \quad
  Federica Sarro \quad
  He Ye$^{\dagger}$ \\[4pt]
  University College London \\[4pt]
  \url{https://terminalworld.ai/multimodal}
}

\begin{document}
\twocolumn[{%
\renewcommand\twocolumn[1][]{#1}%
\maketitle
\vspace{-1.4em}
\begin{center}
    \captionsetup{type=figure}
    \newcommand{\mainexcard}[4]{%
    \begin{subfigure}[t]{0.24\textwidth}
    \centering
    {\setlength{\fboxsep}{0pt}\colorbox{black}{\parbox[c][0.56\linewidth][c]{\linewidth}{\centering\includegraphics[width=\linewidth,height=0.56\linewidth,keepaspectratio]{figures/examples/pool/#1}}}}\\[2pt]
    \parbox[t]{\linewidth}{\scriptsize\raggedright \texttt{#3}: #4}
    \caption{#2}
    \end{subfigure}%
    }%
    \mainexcard{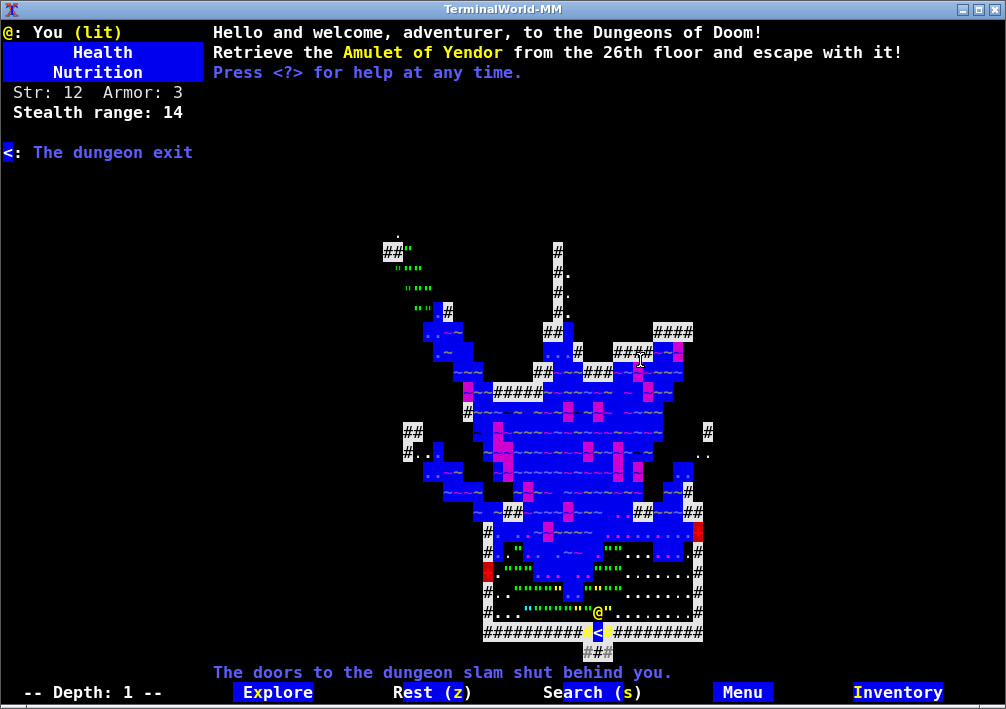}{Games}{Brogue CE}{Retrieve the Amulet on depth 26, descend further for at least 11 lumenstones, and return alive to depth 1 in a single life.}\hfill
    \mainexcard{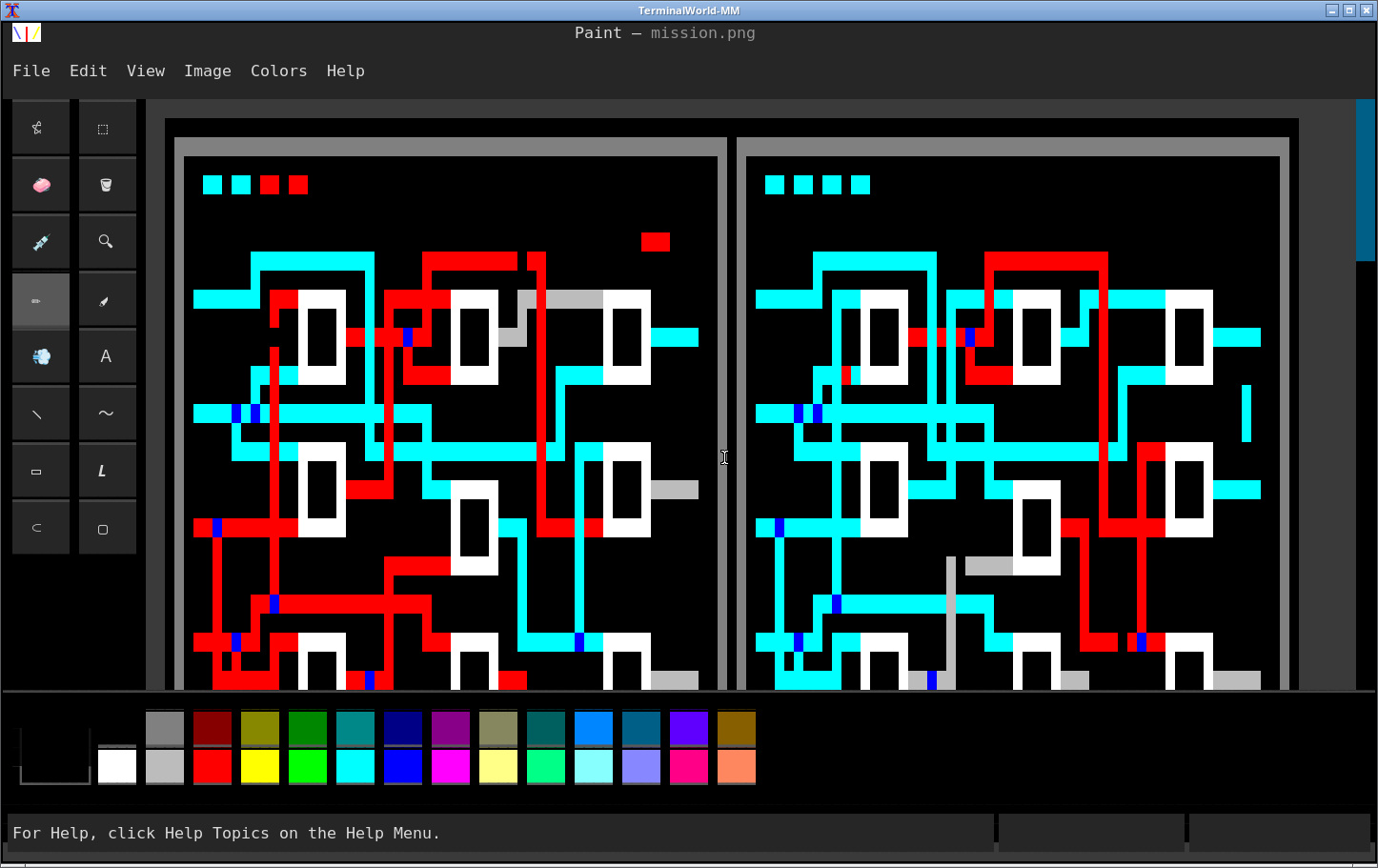}{Graphic Design}{Textual Paint}{Repair a damaged six-panel logic-circuit PNG pixel by pixel by deducing missing wire states from the gate rules.}\hfill
    \mainexcard{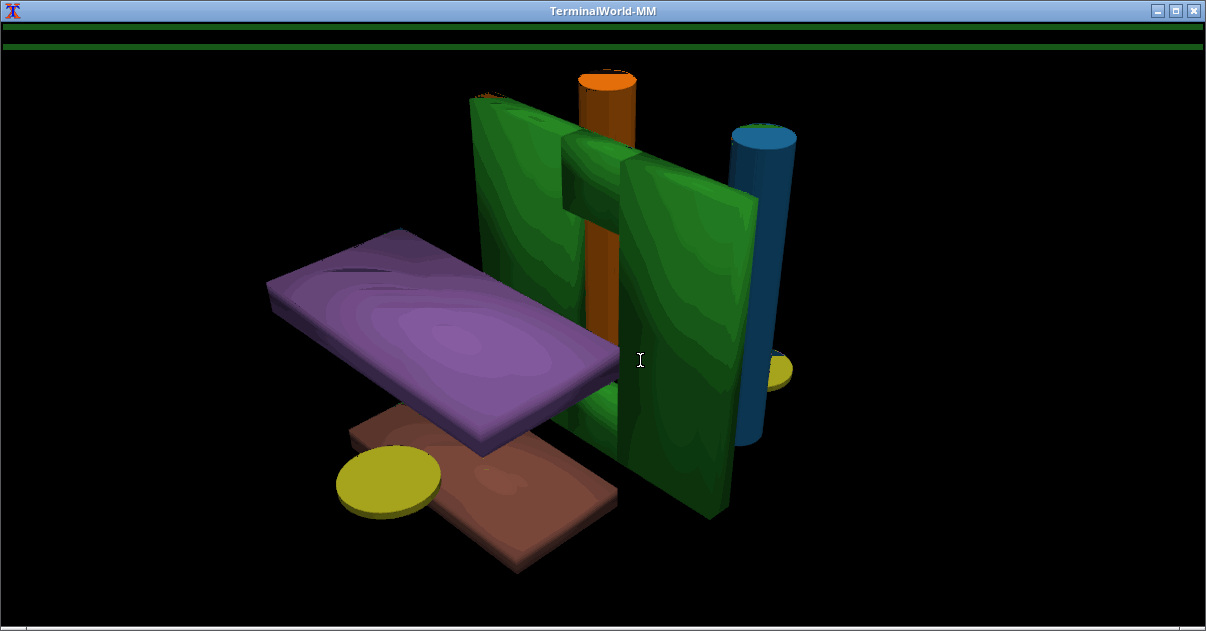}{3D Modeling}{PyVista TUI}{Inspect a 3D obstacle course and five 12-waypoint carrier paths to find the only collision-free trajectory and each failure segment.}\hfill
    \mainexcard{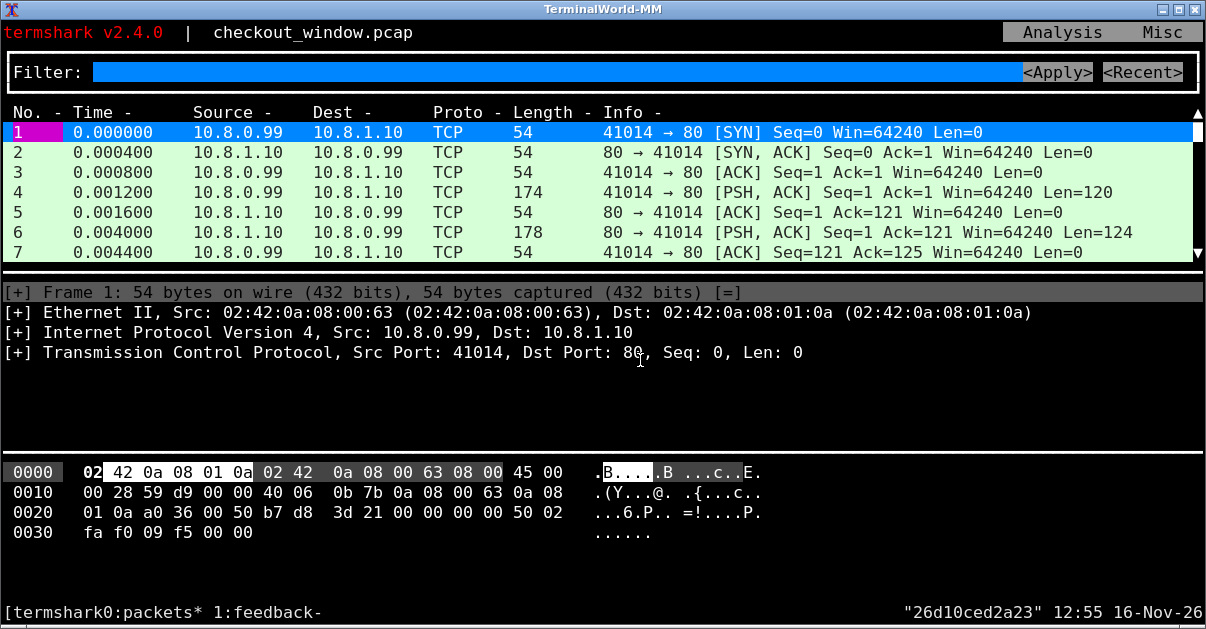}{System Administration}{Termshark}{Trace a retried shop order from raw TCP payloads (with HTTP decoding disabled) and report its status codes, retry delay, and receipt.}\\[4pt]
    \mainexcard{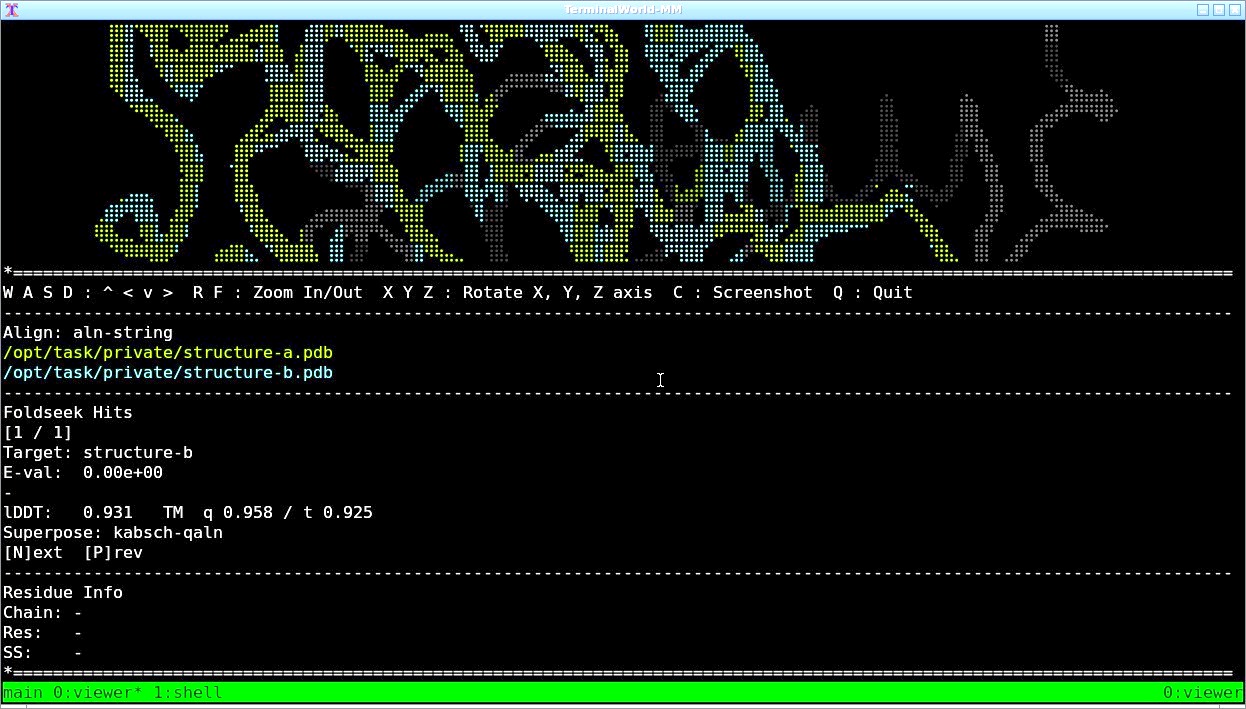}{Biophysics}{StrucTTY}{Compare two superposed protein conformations across 3D views to locate two divergent backbone regions and report lDDT and TM-scores.}\hfill
    \mainexcard{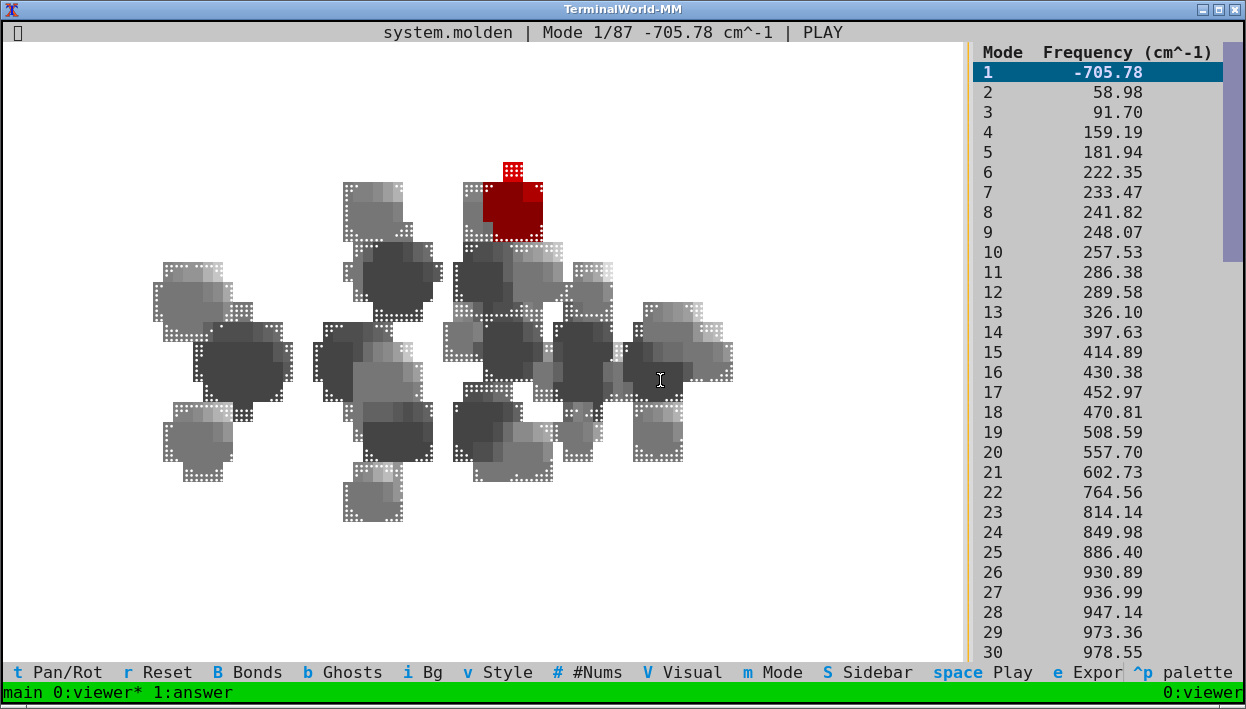}{Chemistry}{molTUI}{Watch animated normal modes of menthol to identify dominant C--H swings, relative atom phases, and the peak-amplitude mode of a target atom.}\hfill
    \mainexcard{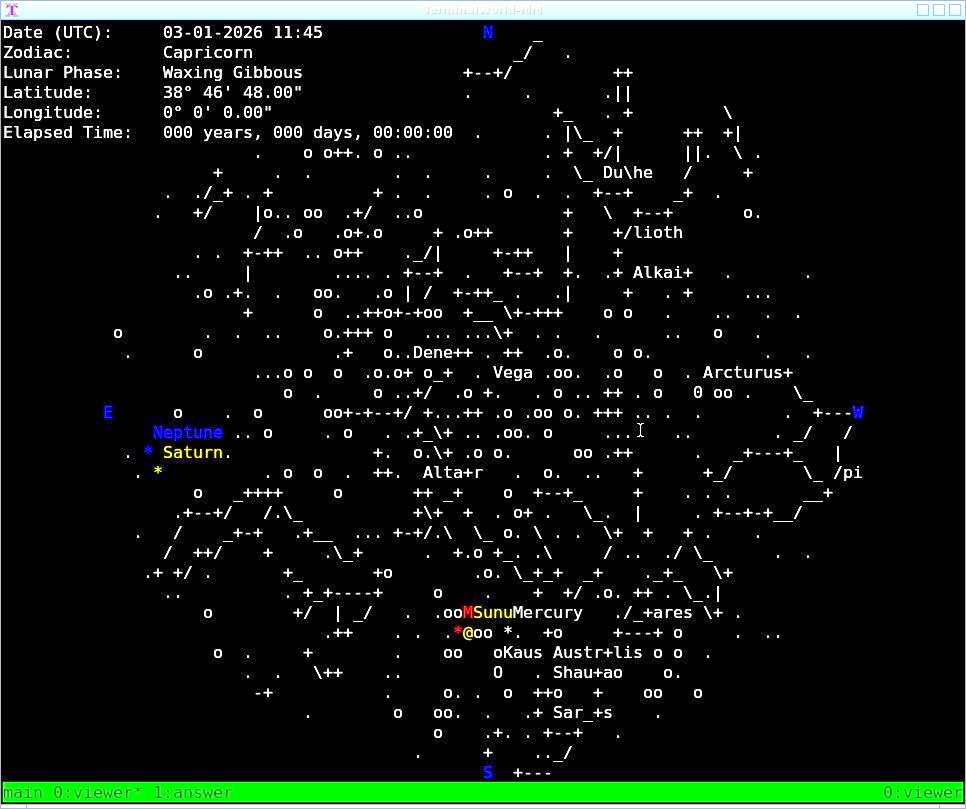}{Astronomy}{astroterm}{Read an all-sky star chart for a fixed observer location and UTC time to determine which of six bright stars lie above the horizon.}\hfill
    \mainexcard{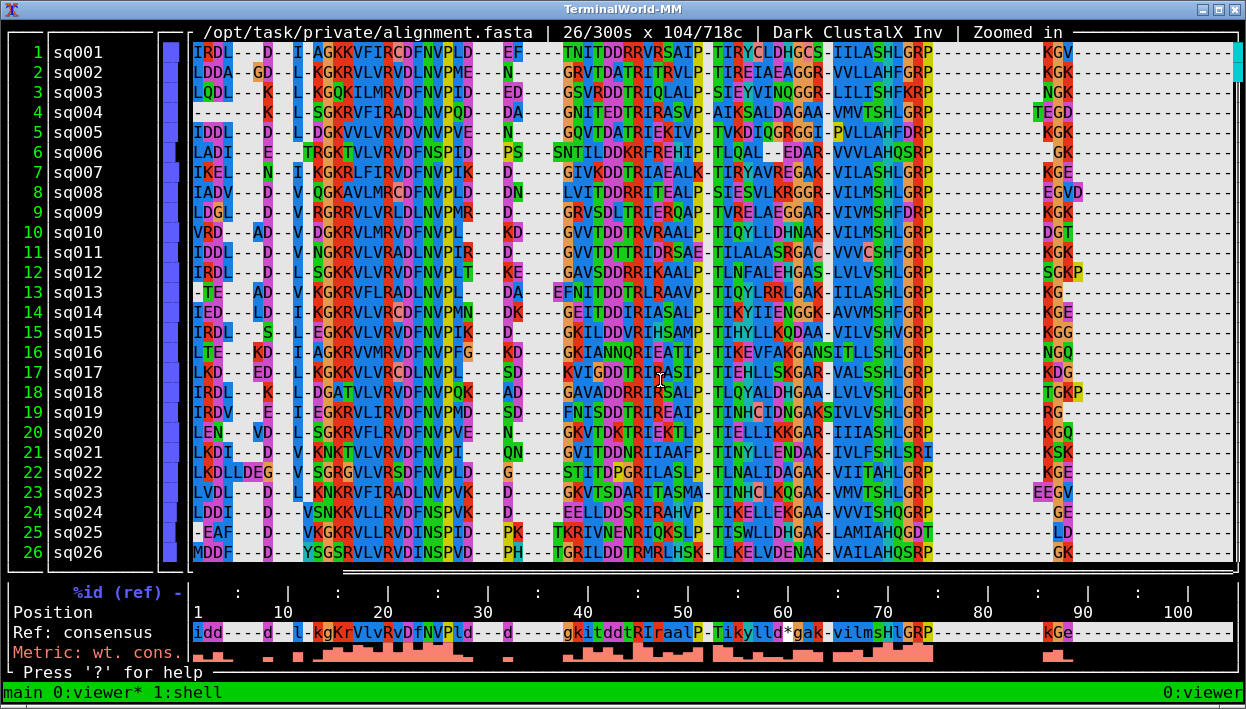}{Bioinformatics}{termal}{Scroll a 300-sequence, 718-column Pfam alignment to report all gap-free columns that are invariant or differ in only one sequence.}
    \caption{\textbf{Example tasks in \benchmark.} Beyond command-line text streams, real-world terminal applications render rich visual interfaces. Here, we show representative tasks across eight categories, each pairing the rendered terminal screen with a shortened instruction (see~\cref{fig:categories} for all \benchmarktaskcount{} tasks across \benchmarkappcount{} TUI applications and \benchmarkcategorycount{} categories, and~\cref{app:examples} for more examples). To solve them, agents observe 2D layouts, 3D structures, and animations via screenshots or video and act through keystrokes and mouse input.}
    \label{fig:task-examples}
\end{center}
}]

\begin{abstract}
\blfootnote{$^{*}$Equal contribution. $^{\dagger}$Corresponding author: \texttt{he.ye@ucl.ac.uk}}%
\input{sections/0-abstract.tex}
\end{abstract}

\input{sections/1-introduction.tex}
\input{sections/2-related-work.tex}
\input{sections/3-environment.tex}
\input{sections/4-benchmark.tex}

\input{sections/5-experiments.tex}
\input{sections/6-conclusion.tex}

\section*{Acknowledgments}

We gratefully acknowledge Amazon Web Services (AWS) for supporting this research through AWS credits and Bedrock access support. These resources were used in part for large-scale model evaluation in \benchmark. We also thank the AWS team supporting UCL for their guidance and support.

{
    \small
    \bibliographystyle{ieeenat_fullname}
    \bibliography{references}
}

\clearpage
\maketitlesupplementary
\input{sections/99-appendix.tex}

\end{document}

%% file: preamble.tex
\newcommand{\modelicon}[1]{%
  \makebox[1.45em][l]{\raisebox{-0.12em}{%
    \includegraphics[width=1.15em,height=0.95em,keepaspectratio]{figures/model-icons/#1.pdf}}}}

%% file: math_commands.tex
\usepackage{amsmath,amsfonts,bm}

\def\eqref#1{equation~\ref{#1}}

\def\1{\bm{1}}

\DeclareMathAlphabet{\mathsfit}{\encodingdefault}{\sfdefault}{m}{sl}
\SetMathAlphabet{\mathsfit}{bold}{\encodingdefault}{\sfdefault}{bx}{n}

%% file: tables/task-counts.tex
\newcommand{\benchmarktaskcount}{365}
\newcommand{\benchmarkappcount}{60}
\newcommand{\benchmarkcategorycount}{12}

\newcommand{\benchmarkeasycount}{165}
\newcommand{\benchmarkhardcount}{200}

%% file: sections/0-abstract.tex
Terminals play a central role in computer use, yet they have been largely overlooked by existing multimodal research.
One might assume that terminal interaction is simply a textual sequence-to-sequence problem, naturally suited to a language model issuing shell commands and reading character streams.
Yet we argue that the terminal is inherently a visually rich environment: modern \textit{Terminal User Interface} (TUI) applications render complex two-dimensional displays and animations, supporting tasks across 3D modeling (\textit{e.g.}, CAD design, mesh segmentation), scientific research (\textit{e.g.}, protein structure analysis, gene sequence alignment), and real-time control (\textit{e.g.}, strategy gaming, cluster monitoring).

\newpage
In this work, we introduce \benchmark, a benchmark of \benchmarktaskcount{} tasks across \benchmarkappcount{} TUI applications in \benchmarkcategorycount{} categories, in which an agent must accomplish a terminal goal by observing the rendered screen and acting through keystrokes and mouse input.
Comprehensive experiments across 12 frontier multimodal models on the hard subset of \benchmarkhardcount{} tasks show that current agents still struggle: the strongest proprietary model, GPT-6 Astra, solves only 45.5\% overall, and open-weight models reach at most 12.0\%.
Although most models already handle routine software and system tasks well (up to 70.0\%), even the best model solves fewer than half of the scientific tasks (47.8\%), and its success rate drops further when tasks span multiple applications (31.8\%) or require real-time control (23.3\%).

%% file: sections/1-introduction.tex
\begin{figure}[t]
\centering
\includegraphics[width=\columnwidth]{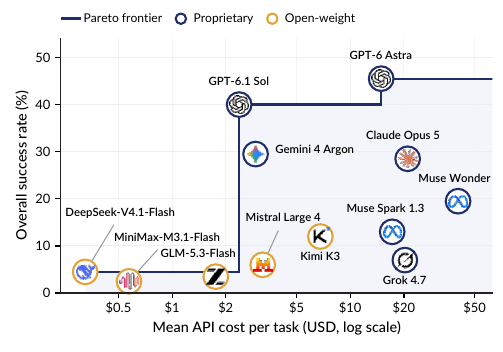}
\caption{\textbf{Pareto frontier on \benchmark.} We evaluate 12 frontier MLLMs paired with their official agent harnesses on the \textit{hard} subset under pixel observations. Even the strongest model, GPT-6 Astra, solves only 45.5\% of the tasks (\$14.90 per task).}
\label{fig:pareto}
\end{figure}

\section{Introduction}
\label{sec:intro}

Driven by advances in \textit{Multimodal Large Language Models} (MLLMs), exemplified by GPT-6 Astra~\citep{openai2026gpt6astra}, Claude Opus 5~\citep{anthropic2026opus5}, and Gemini 4 Argon~\citep{google2026gemini4argon}, agents can now operate computers through \textit{Graphical User Interfaces} (GUIs), observing the rendered screen and acting with clicks and keystrokes, much as a human user does.
This progress has been measured by a series of recent benchmarks across desktop software~\citep{xie2024osworld, bonatti2025windows_agent_arena, ai2026prosoftarena, yuan2026osworld2}, web interfaces~\citep{deng2023mind2web, zhou2024webarena, koh2024visualwebarena}, and mobile apps~\citep{rawles2025androidworld, lu2025guiodyssey}.

Computers, however, are not always used through a GUI: on machines such as remote servers, compute clusters, and embedded devices, interaction primarily happens in the terminal.
Moreover, the terminal has become the primary workspace of today's most widely adopted agents, including Claude Code~\citep{anthropic2025claudecode} and Codex~\citep{openai2025codex}.
In these settings, it is often assumed that terminal use is a purely sequence-to-sequence problem, requiring only a language model to natively process the character stream of a command line, as reflected in existing terminal benchmarks~\citep{merrill2026terminalbench, chu2026terminalworld}.

Yet the terminal is inherently a spatial, visual environment: by design, every terminal emulator renders a two-dimensional display, composing colors, cursor positioning, and spatial layout from standardized control sequences~\citep{ecma48} and, in modern emulators, even inline raster images~\citep{dec1988sixel, goyal2026kittygraphics}.
\textit{Terminal User Interface} (TUI) applications exploit this display to maintain interactive state and organize information spatially on the rendered screen, rather than merely exchanging sequential command and output text.
For example, system dashboards, 3D CAD editors, and molecular viewers (see~\cref{fig:task-examples}) are visual by nature, much like their GUI counterparts.
This reflects a broader limitation of treating computer interaction as purely sequential: even source code, despite its textual representation, carries useful spatial information through its two-dimensional layout~\citep{kabore2023codegrid}.
Despite the visual nature of TUIs, visually grounded terminal tasks remain largely absent from existing work on multimodal agents.

In this work, we curate \benchmark, a benchmark of \benchmarktaskcount{} tasks across \benchmarkappcount{} open-source TUI applications in \benchmarkcategorycount{} categories, grounded in real-world tool workflows and domain databases.
Solving these tasks requires fine-grained visual perception, open-ended reasoning, precise or real-time control, and coordination across multiple TUI tools.
Rather than exposing a command-line text pipe, \benchmark runs each task in a sandboxed visual environment that blocks backend shell and file access, forcing agents to observe the live screen via screenshots or video and act through keystrokes and mouse input.
Upon completion, each task is scored by a hidden, outcome-based programmatic verifier rather than relying on MLLM judges or rigid keystroke matching.

We evaluate 12 frontier MLLMs (seven proprietary and five open-weight) on the hard subset of \benchmarkhardcount{} tasks, pairing each model with its official agent harness.
Our experiments reveal four key findings.
\graycircle{1}~As shown in~\cref{fig:pareto}, even the strongest proprietary model, GPT-6 Astra, solves only 45.5\% of the tasks, open-weight models reach at most 12.0\% (Kimi K3), and 74 tasks (37.0\%) remain unsolved by every agent.
\graycircle{2}~Although agents already handle routine software and system TUIs well (up to 70.0\%), even the best model solves fewer than half of the scientific tasks (47.8\%) and drops further on cross-application workflows (31.8\%) and real-time control (23.3\%).
\graycircle{3}~Under higher per-task budgets, test-time scaling brings only modest gains, with GPT-6 Astra adding just 5.5 points over GPT-6.1 Sol at 6.3$\times$ the mean API cost (\$14.90 \textit{vs.}\ \$2.38).
\graycircle{4}~Comparing the two observation modalities (pixels \textit{vs.}\ an information-isomorphic 2D character grid) shows that vision helps agents grasp global 3D geometry and inline graphics, yet still bottlenecks them on dense symbols and exact coordinates that they can already reason over on the grid.

Our contributions are summarized as follows:
\begin{itemize}
    \item We reframe agentic terminal use as a visual problem and develop a sandboxed environment for evaluating multimodal agents on live, rendered terminal screens.
    \item We curate \benchmark, a benchmark of \benchmarktaskcount{} tasks across \benchmarkappcount{} open-source TUI applications in \benchmarkcategorycount{} categories, grounded in real-world workflows and paired with outcome-based programmatic verifiers.
    \item We benchmark 12 frontier MLLMs paired with their official agent harnesses, showing that current agents still struggle with fine-grained perception, open-ended reasoning, precise or real-time control, and multi-tool coordination on visual terminal tasks.
\end{itemize}

%% file: sections/2-related-work.tex
\section{Related Work}
\label{sec:related}

Multimodal computer-use benchmarks (\cref{sec:related-cu}) evaluate visual interaction across web, desktop, and professional GUIs while overlooking terminal applications, whereas terminal benchmarks (\cref{sec:related-terminal}) target software and system workflows but model the terminal as a command-and-text stream.
\benchmark complements both lines of work by evaluating agents directly on the rendered screens of interactive TUI applications.

\begin{figure*}[!t]
\centering
\includegraphics[width=0.98\textwidth]{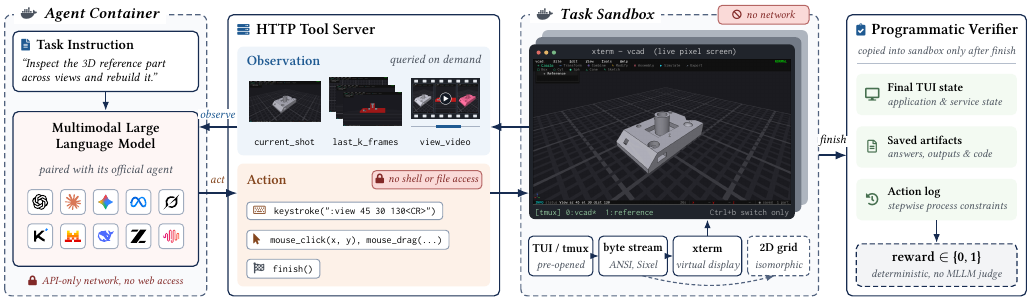}
\caption{\textbf{Overview of the \benchmark environment (illustrated on a \texttt{vcad} 3D reconstruction task).} An isolated agent interacts with a network-free task sandbox solely through an HTTP tool server, querying visual observations on demand and acting via keystrokes and mouse input. Calling \texttt{finish} triggers a programmatic verifier that assigns a binary reward.}
\label{fig:environment}
\end{figure*}

\subsection{Computer-Use Agents and Benchmarks}
\label{sec:related-cu}
Computer-use agents interact directly with GUIs via mouse and keyboard actions to complete tasks across web~\citep{zheng2024seeact}, mobile~\citep{hong2024cogagent, lu2025guiodyssey}, and desktop environments~\citep{kapoor2024omniact, bonatti2025windows_agent_arena}.
Early approaches represent these GUIs as structured text, such as HTML documents~\citep{deng2023mind2web} or accessibility trees~\citep{zhou2024webarena, rawles2025androidworld}.
Yet such representations are often incomplete or unavailable in practice, and fail to capture icons, images, and spatial relations on the rendered screen.
MLLM-based agents therefore turn to raw screenshots and ground their actions directly in pixel coordinates~\citep{lin2025showui, gou2025uground}, motivating benchmarks that require visual screen understanding~\citep{koh2024visualwebarena, xie2024osworld, agrawal2025uinavbench, wang2026mmbenchgui, yuan2026osworld2}.
Recent work further pushes beyond routine web and office use toward professional and 3D software~\citep{gao2024assistgui, gu2025blendergym, ai2026prosoftarena}, scientific workflows~\citep{cao2024spider2v, sun2026scienceboard, zou2026labosbench, dai2026osworldscience}, and dynamic or real-time environments~\citep{liu2026dynamicguibench, xu2026vsbench, magne2026nitrogen}.
While these efforts advance multimodal agents across GUIs, real-world computer use also involves interactive TUI applications rendered in the terminal, which remain absent from current evaluations.

\subsection{Terminal Agents and Benchmarks}
\label{sec:related-terminal}
Terminal-based agents, exemplified by Claude Code~\citep{anthropic2025claudecode} and Codex~\citep{openai2025codex}, automate software and system tasks by executing shell commands and reading textual outputs.
Corresponding benchmarks have progressed from isolated command-line tasks~\citep{yang2023intercode, liu2024agentbench} and repository-level issue resolution~\citep{jimenez2024swebench} to end-to-end, multi-step terminal workflows in interactive shell sandboxes~\citep{merrill2026terminalbench, chu2026terminalworld}.
Across this lineage, however, the terminal is modeled strictly as a character stream instead of a rendered screen, confining evaluation to command-line tools and scripts.
Even when recent benchmarks incorporate visual issue descriptions~\citep{yang2025swebenchmm} or multimodal file processing~\citep{heo2026mmtb}, these visual prompts and media files are preloaded outside the terminal rather than rendered on the display.
Meanwhile, work that directly examines character-rendered visuals remains limited to static ASCII-art recognition~\citep{jia2026asciieval} or isolated roguelike games~\citep{paglieri2025balrog}.
To bridge this gap, \benchmark brings visual computer-use evaluation into containerized terminal environments, testing multimodal agents directly on the rendered screens of diverse TUI applications.

%% file: sections/3-environment.tex
\section{\benchmark Environment}
\label{sec:environment}

Existing terminal benchmarks~\citep{merrill2026terminalbench, chu2026terminalworld} reduce interaction to a command-line text pipe, where the agent issues shell commands and reads raw \texttt{stdout} and \texttt{stderr} streams, often ignoring TUI applications that rely on visual rendering.
To evaluate agents on such applications, \benchmark formulates each task as a closed-loop interaction with a live terminal display, as illustrated in~\cref{fig:environment}.
Given a natural-language instruction, the agent repeatedly \textit{observes} the rendered screen, \textit{acts} through keystrokes and mouse input, and calls \texttt{finish}, triggering a hidden verifier that checks the resulting state and assigns a binary reward.
Below, we detail the underlying terminal infrastructure (\cref{sec:infra}), observation space (\cref{sec:obs}), and action space (\cref{sec:action}).

\subsection{Multimodal Terminal Infrastructure}
\label{sec:infra}

The \benchmark infrastructure rests on two core components: sandboxed terminal sessions that isolate task execution and verification, and a visual rendering pipeline that turns terminal byte streams into a live screen.

\subsubsection{Sandboxed Terminal Sessions}
For each task, we initialize an isolated, network-free Docker container where the target TUI application is opened in a predefined working state, ensuring reproducibility across runs.
Meanwhile, we run the agent in a separate container whose outbound network access is allowlisted solely to its model API and a local HTTP tool server, blocking all public web access.
This tool server exposes only screen observation and action tools, blocking backend shell execution and direct file access on both the host machine and the task sandbox so that the agent must solve tasks strictly through the rendered screen.
For tasks spanning multiple applications, we pre-open the required TUI tools in separate windows of a restricted \texttt{tmux} session that permits only window-switching operations (\textit{e.g.}, \texttt{Ctrl+b} followed by a window index), enabling cross-application workflows without exposing a shell.

Moreover, we follow the evaluation protocol of Terminal-Bench~\citep{merrill2026terminalbench}, strictly decoupling agent execution from verification to prevent test leakage and reward hacking.
Specifically, once the agent finishes its task and exits, the task sandbox is handed over to the host controller, which copies a hidden programmatic verifier into the container and executes it.
The verifier evaluates task completion by querying the final TUI state, inspecting saved artifacts, or replaying interaction logs, and assigns a binary reward (see~\cref{sec:bench-construction} for verifier design).

\subsubsection{Visual Terminal Rendering}
To mirror a real terminal environment, we run a terminal emulator (\textit{i.e.}, \texttt{xterm}) on a virtual display inside the sandbox, turning the TUI application's raw byte stream (\textit{e.g.}, character glyphs and ANSI control sequences) into a live two-dimensional pixel screen with colors, cursor states, and spatial layouts.
Such a byte-stream pipeline supports both pixel rendering and parsing the same stream into an information-isomorphic 2D character grid, enabling a controlled comparison between the two observation modalities (see~\cref{sec:exp-grid-vs-pixel} for details).
Furthermore, through terminal graphics protocols (\textit{e.g.}, Sixel), the emulator decodes bitmap data to render inline raster images directly over the character grid.
Combined with continuous screen refreshes, such rendering allows the terminal canvas to host diverse visual workloads, ranging from interactive TUI panels and 3D views to live animations.

\subsection{Observation Space}
\label{sec:obs}

To capture the rich visual states on the terminal screen, \benchmark provides agents with both screenshots and video recordings.
Specifically, the agent can take a single screenshot to inspect the current screen state (\textit{e.g.}, molecular structures, geographic maps, or color-coded dashboards), or retrieve the last $k$ captured frames to compare screen changes across recent interaction steps.
For dynamic content (\textit{e.g.}, real-time gameplay, animated signal flows, or live resource monitoring), the agent can record the screen over a time window and inspect specific time intervals of the video clip as needed.
We also provide a parallel set of tools for the 2D character-grid observations, including single-grid snapshots, last-$k$ grids, and time-stamped grid recordings.
Rather than pushing a frame after every action, \benchmark allows the agent to request observations on demand, avoiding flooding its context window with redundant frames.
Together, these designs evaluate the agent's \textit{perception strategy}, requiring it to decide when to observe, which observation tool to query, and how to manage its visual context.

\subsection{Action Space}
\label{sec:action}

To control TUI applications on the live screen, \benchmark equips agents with a human-like action space consisting of keyboard keystrokes and mouse actions.
For keyboard input, the agent sends VimGolf-style keystroke sequences~\citep{vimgolf} that combine plain text with special key tokens (\textit{e.g.}, \texttt{<CR>}, \texttt{<Esc>}, \texttt{<Up>}, or \texttt{ihello<Esc>:wq<CR>}) to navigate menus, trigger shortcuts, and edit content.
For pointer-driven interactions (\textit{e.g.}, clicking buttons, selecting cells, or drawing on a canvas), the agent can execute mouse clicks and drags by specifying pixel coordinates \texttt{(x, y)} on the current screenshot.
In the 2D character-grid setting, keyboard actions remain identical, while mouse actions are guided by grid cell coordinates \texttt{(row, col)} instead of pixels.
Coupled with a \texttt{finish} call, these actions require the agent to translate its visual observations into precise keystroke sequences and spatial pointer control.

%% file: sections/4-benchmark.tex
\section{\benchmark Benchmark}
\label{sec:benchmark}

This section introduces \benchmark, detailing our four-stage construction pipeline (\cref{sec:bench-construction}) and the resulting task distribution and visual properties (\cref{sec:bench-stats}).

\subsection{Benchmark Construction}
\label{sec:bench-construction}

Grounded in real-world terminal applications and their practical use cases, we systematically build \benchmark across four key stages, \textit{i.e.}, TUI application selection, task design, task construction, and verifier design.
The entire benchmark was built by the authors over five months, involving extensive manual inspection and iterative refinement across all stages to ensure task quality.

\subsubsection{TUI Application Selection}
\begin{figure*}[!t]
\centering
\includegraphics[width=\textwidth]{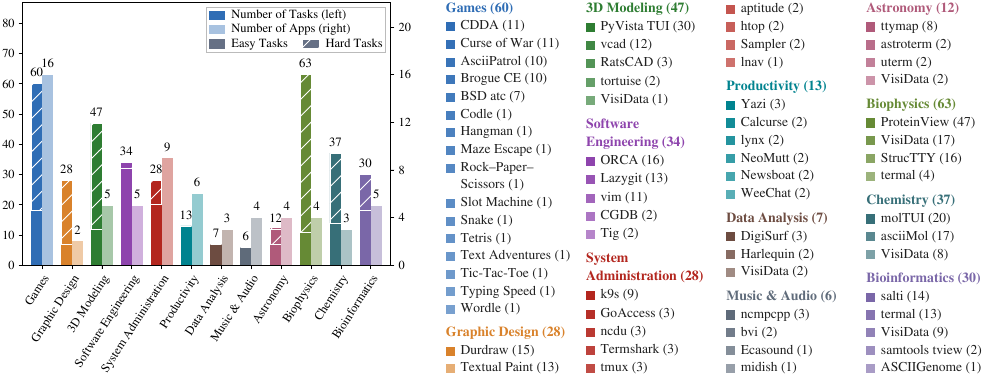}
\caption{\textbf{Task and application coverage in \benchmark.} Left: tasks (left axis) and applications (right axis) per category; solid and hatched task-bar segments denote easy and hard tasks. Right: applications in each category, with task counts in parentheses.}
\label{fig:categories}
\end{figure*}

To build a benchmark spanning diverse multimodal terminal workflows, we collect candidate open-source TUI applications from community-curated lists~\citep{garrison2019awesometuis, terminaltrove} and supplement this collection with keyword searches on GitHub, Google, and YouTube (\textit{e.g.}, \texttt{terminal CAD}, \texttt{terminal molecular viewer}, and \texttt{Kubernetes dashboard TUI}).
We examine project documentation, usage examples, and demonstration videos to understand the workflows and select applications that support tasks requiring visual perception for analysis, decision-making, or control, such as designing interlocking CAD parts, comparing 3D protein structures to identify conformational differences, or coordinating aircraft routes from radar displays.
As shown in~\cref{fig:categories}, this process yields \benchmarkappcount{} applications across \benchmarkcategorycount{} categories, with full application details in~\cref{app:tui_apps}.

\subsubsection{Task Design}
For each selected application, we derive tasks from two main sources: its official application documentation and relevant professional domain resources.

Specifically, official manuals, examples, and test suites document how a TUI application is used in practice, from which we derive concrete task goals.
For example, we draw on Kubernetes' pod-debugging guidance and operational runbooks to design a \texttt{k9s} task that requires monitoring live, color-coded dashboard views to diagnose persistent crashes and isolate the affected workload without disrupting healthy services.
Moreover, we develop tasks from domain-specific databases and datasets covering biophysics (\textit{e.g.}, PDB~\citep{berman2000pdb} and CATH~\citep{sillitoe2021cath}), chemistry (\textit{e.g.}, PubChem~\citep{kim2025pubchem}), bioinformatics (\textit{e.g.}, Pfam~\citep{mistry2021pfam} and ClinVar~\citep{landrum2020clinvar}), and 3D modeling (\textit{e.g.}, Thingi10K~\citep{zhou2016thingi10k}); see~\cref{app:data} for details.
Taking protein structure matching in \texttt{ProteinView} as an example, we use CATH's curated classifications to pair homologous proteins that share the same 3D fold and mix them with structurally distinct distractors.
This task requires rotating the rendered protein structures across views to compare their 3D geometry.
Together, these two sources ensure that both task goals and ground-truth answers are governed by established domain knowledge or intrinsic data properties rather than ad-hoc manual labeling.

\subsubsection{Task Construction}
Based on these designs, we write the \textit{task instruction} to specify the task objective and operational constraints (\textit{e.g.}, existing services or content to preserve).
To instantiate each task in its Docker sandbox, we prepare the working environment (\textit{e.g.}, staging a live cluster with both persistently crashing and self-healing workloads) and initialize the TUI application in a predefined starting state (\textit{e.g.}, launching \texttt{k9s} directly on the pod-monitoring view).

Beyond single-application tasks, we also construct cross-application workflows by pairing complementary TUI tools within the restricted \texttt{tmux} session.
In these workflows, visual observations or edits in one application directly drive downstream operations in another, such as inspecting 3D protein structures in \texttt{ProteinView} to join and filter candidate records in \texttt{VisiData}, or resolving code changes in \texttt{vim} before staging commits in \texttt{Lazygit}.

Finally, each task requires calling \texttt{finish} to trigger the hidden verifier after submitting the answer through either a dedicated interface (\textit{e.g.}, reporting protein pairs via \texttt{.submit}) or in-application operations (\textit{e.g.}, saving edits in \texttt{Textual Paint} with \texttt{Ctrl+s}).

\subsubsection{Verifier Design}
Rather than relying on MLLM-as-a-judge scoring or rigid keystroke matching, we design an outcome-based programmatic verifier for each task that checks whether both the task objective and operational constraints are satisfied, assigning a binary reward of 1 only if all checks pass.

Specifically, the verifier compares the submitted answers and saved artifacts against ground-truth references from domain knowledge or data properties, such as matching reported protein pairs against CATH labels for \texttt{ProteinView} tasks or checking that a 3D part saved from \texttt{vcad} satisfies geometric and clearance constraints.
When the submission is an executable program or code edit, the verifier runs the modified artifact to test its runtime behavior, such as executing a 2D live-coding program edited in \texttt{ORCA} to check its emitted event sequence or running regression tests on repaired code.
For tasks that modify a live application or system, the verifier directly queries the final application state via service APIs, such as inspecting the underlying Kubernetes cluster for \texttt{k9s} tasks to confirm that the crashing workload is isolated while healthy services remain intact.
Moreover, when the final state alone cannot capture mid-episode violations, the verifier replays the recorded action log to verify process constraints, such as checking waypoint order, crossing altitudes, and collision avoidance across an \texttt{atc} aircraft routing session.

Finally, we validate each verifier against both reference solutions (\textit{e.g.}, answers from curated molecular databases, 3D models built to exact dimensions, or human game playthroughs) that must pass and three negative controls (\textit{i.e.}, no-op runs, partial completions, and shortcut attempts) that must fail.
More verifier details are provided in~\cref{app:verifier}.

\subsection{Task Categories and Statistics}
\label{sec:bench-stats}

As shown in~\cref{fig:categories}, \benchmark comprises \benchmarktaskcount{} tasks across \benchmarkappcount{} TUI applications in \benchmarkcategorycount{} categories, with representative examples illustrated in~\cref{fig:task-examples}.
Beyond application and domain diversity, the tasks span distinct forms of visual terminal interaction: static and dynamic displays; textual layouts, color-coded interfaces, and inline graphics; analysis, editing, and real-time control; and both single- and multi-application workflows. This breadth is deliberate: \benchmark is designed to exercise the range of visual perception, reasoning, and control required by modern TUI applications rather than any single class of terminal task.
By difficulty, the benchmark is divided into \benchmarkeasycount{} \textit{easy} tasks (45.2\%) and \benchmarkhardcount{} \textit{hard} tasks (54.8\%).
Easy tasks cover standard TUI workflows and direct visual inspection, whereas hard tasks require fine-grained visual perception, open-ended reasoning, and precise or real-time control, serving as our primary testbed in~\cref{sec:experiments}.

Across the \benchmarkcategorycount{} categories, four scientific domains (\textit{Biophysics}, \textit{Chemistry}, \textit{Bioinformatics}, and \textit{Astronomy}) account for 142 tasks (38.9\%), and four creative and entertainment domains (\textit{Games}, \textit{3D Modeling}, \textit{Graphic Design}, and \textit{Music \& Audio}) contribute another 141 tasks (38.6\%).
The remaining categories cover conventional terminal workflows across \textit{Software Engineering}, \textit{System Administration}, \textit{Productivity}, and \textit{Data Analysis} (82 tasks, 22.5\%).
At the workflow level, the majority of tasks operate within a single application (317 tasks, 86.8\%), while 48 tasks (13.2\%) involve multi-application workflows across two or three tools.

Moreover, beyond rendering 2D layouts and 3D views with ANSI colors and Unicode block or Braille glyphs, 29 tasks (7.9\%) display inline raster graphics on the screen via the Sixel protocol (\textit{e.g.}, in \texttt{PyVista TUI} and \texttt{vcad}).
In addition, 35 tasks (9.6\%) demand real-time control under a live clock (\textit{e.g.}, arcade and strategy gameplay or live cluster cutovers), 22 tasks (6.0\%) involve live telemetry streams or ticking signal grids (\textit{e.g.}, \texttt{GoAccess} and \texttt{ORCA}), and 56 tasks (15.3\%) feature animated playback or multi-frame trajectories (\textit{e.g.}, molecular vibrations in \texttt{molTUI}).
Detailed category-level statistics are provided in~\cref{app:category-stats}.

\input{tables/main-results}

%% file: tables/main-results.tex
\begin{table*}[!t]
\centering
\caption{\textbf{Success rate (\%) on the \textit{hard} subset of \benchmark.} Category task counts are in parentheses, with \textit{SWE \& SysAdmin} combining \textit{Software Engineering} (2) and \textit{System Administration} (8). Best results are in \textbf{bold} and second best are \underline{underlined}.}
\label{tab:main-results}
\small
\setlength{\tabcolsep}{2pt}
\resizebox{\textwidth}{!}{%
\begin{tabular}{@{}llccccccccc@{}}
\toprule
Model & Harness \input{tables/category-count-header} \\
\midrule
\multicolumn{11}{@{}l}{\textit{Proprietary models}} \\
\modelicon{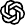} GPT-6 Astra       &  Codex        & \textbf{16.7} & \textbf{47.6} & \textbf{68.6} & \underline{60.0} & \textbf{60.0} & \textbf{46.2} & \textbf{65.2} & 16.7 & \textbf{45.5} \\
\modelicon{openai} GPT-6.1 Sol       &  Codex        & \underline{14.3} & \underline{38.1} & \underline{62.9} & \textbf{70.0} & \textbf{60.0} & \underline{40.4} & \underline{39.1} & 33.3 & \underline{40.0} \\
\modelicon{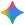} Gemini 4 Argon    &  Antigravity  & 9.5 & 33.3 & 45.7 & \textbf{70.0} & \underline{40.0} & \underline{40.4} & 8.7 & 0.0 & 29.5 \\
\modelicon{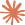} Claude Opus 5     &  Claude Code  & 9.5 & 28.6 & 40.0 & \underline{60.0} & 20.0 & 25.0 & 17.4 & \textbf{75.0} & 28.5 \\
\modelicon{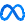} Muse Wonder       &  Muse Code    & 0.0 & 19.0 & 37.1 & \underline{60.0} & 20.0 & 19.2 & 0.0 & \underline{41.7} & 19.5 \\
\modelicon{meta} Muse Spark 1.3       &  Muse Code    & 0.0 & 0.0 & 20.0 & \underline{60.0} & 20.0 & 21.2 & 0.0 & 8.3 & 13.0 \\
\modelicon{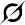} Grok 4.7          &  Grok Build   & 0.0 & 0.0 & 8.6 & \underline{60.0} & 0.0 & 7.7 & 0.0 & 8.3 & 7.0 \\
\midrule
\multicolumn{11}{@{}l}{\textit{Open-weight models}} \\
\modelicon{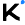} Kimi K3              &  Kimi Code     & 0.0 & 9.5 & 20.0 & \underline{60.0} & 20.0 & 15.4 & 0.0 & 0.0 & 12.0 \\
\modelicon{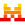} Mistral Large 4      &  Vibe          & 0.0 & 0.0 & 5.7 & 50.0 & 0.0 & 9.6 & 0.0 & 0.0 & 6.0 \\
\modelicon{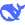} DeepSeek-V4.1-Flash &  DeepSeek Harness  & 0.0 & 0.0 & 5.7 & 40.0 & 0.0 & 5.8 & 0.0 & 0.0 & 4.5 \\
\modelicon{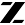} GLM-5.3-Flash        &  ZCode         & 0.0 & 0.0 & 8.6 & 30.0 & 0.0 & 1.9 & 0.0 & 0.0 & 3.5 \\
\modelicon{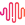} MiniMax-M3.1-Flash   &  MiniMax Code  & 0.0 & 0.0 & 2.9 & 20.0 & 0.0 & 3.8 & 0.0 & 0.0 & 2.5 \\
\bottomrule
\end{tabular}%
}
\end{table*}

%% file: tables/category-count-header.tex
& \makecell{Games\\(42)} & \makecell{Graphic\\Design\\(21)} & \makecell{3D\\Modeling\\(35)} & \makecell{SWE \&\\SysAdmin\\(10)} & \makecell{Astronomy\\(5)} & \makecell{Biophysics\\(52)} & \makecell{Chemistry\\(23)} & \makecell{Bioinformatics\\(12)} & \makecell{Overall\\(200)}

%% file: sections/5-experiments.tex
\section{Experiments}
\label{sec:experiments}

We evaluate 12 frontier MLLMs with their official agent harnesses on the \textit{hard} subset of \benchmark, presenting our experimental setup (\cref{sec:exp-setup}), main results (\cref{sec:exp-main}), test-time scaling (\cref{sec:exp-scaling}), and analysis of observation modalities (\cref{sec:exp-grid-vs-pixel}).

\subsection{Experimental Setup}
\label{sec:exp-setup}

We use the \textit{hard} subset of \benchmark to evaluate 12 frontier MLLMs, comprising seven proprietary models (\textit{i.e.}, GPT-6 Astra~\citep{openai2026gpt6astra}, GPT-6.1 Sol~\citep{openai2026gpt61sol}, Gemini 4 Argon~\citep{google2026gemini4argon}, Claude Opus 5~\citep{anthropic2026opus5}, Muse Wonder~\citep{meta2026musewonder}, Muse Spark 1.3~\citep{meta2026musespark13}, and Grok 4.7~\citep{xai2026grok47}) and five open-weight models (\textit{i.e.}, Kimi K3~\citep{kimi2026kimik3}, Mistral Large 4~\citep{mistral2026large4}, DeepSeek-V4.1-Flash~\citep{deepseek2026v41flash}, GLM-5.3-Flash~\citep{zai2026glm53flash}, and MiniMax-M3.1-Flash~\citep{minimax2026m31flash}).
We pair each model with its official agent harness to evaluate their combined capability, while connecting all agents to the sandbox strictly through the same tool interface.
For models with configurable reasoning effort, we set it to \textit{high} across all runs for a fair comparison (see~\cref{app:models} for model and harness details).
For each task, we set a maximum of 600 model turns and a time limit of 2 hours.
A task counts as solved only if the agent calls \texttt{finish} within these limits and passes the hidden verifier.
By default, we evaluate all models under pixel observations, and additionally compare against 2D character-grid observations on the 178 tasks without Sixel graphics in~\cref{sec:exp-grid-vs-pixel}.

\subsection{Main Results}
\label{sec:exp-main}

\parabf{Visual terminal tasks remain challenging for frontier agents.}
As shown in~\cref{tab:main-results}, the strongest model, GPT-6 Astra, solves only 45.5\% of the tasks, followed by GPT-6.1 Sol (40.0\%), Gemini 4 Argon (29.5\%), and Claude Opus 5 (28.5\%), while all remaining models fall below 20\%.
Moreover, 74 tasks (37.0\%) are not solved by any model, and only one is solved by all 12.
Thus, even with their official agent harnesses, current MLLMs still struggle with visual terminal use.
Despite this, higher-tier models achieve clear gains on visually demanding categories: under the same harness, GPT-6 Astra outperforms GPT-6.1 Sol by 26.1 points on \textit{Chemistry} and 9.5 points on \textit{Graphic Design}, while Muse Wonder surpasses Muse Spark 1.3 by 17.1 points on \textit{3D Modeling} and 33.4 points on \textit{Bioinformatics}.

\parabf{Open-weight models lag far behind proprietary ones.}
The best open-weight model, Kimi K3, reaches only 12.0\% (\textit{vs.}\ 45.5\% for GPT-6 Astra), and the other four score at most 6.0\%.
In addition, their solved tasks come almost entirely from \textit{SWE \& SysAdmin} (20.0\%--60.0\%) alongside a few \textit{3D Modeling} and \textit{Biophysics} cases, whereas all five score 0.0\% on \textit{Games}, \textit{Chemistry}, and \textit{Bioinformatics}.
This shows that recent open-weight advances in coding agents have not yet transferred to visual terminal interaction.

\parabf{Agents handle routine software and system TUIs well, but struggle on scientific, cross-application, and real-time tasks.}
On \textit{SWE \& SysAdmin}, models reach up to 70.0\%, and eight of the 12 models score at least 60.0\%, reflecting strong prior familiarity with routine software and operational tools.
Once tasks move into less familiar visual domains, success rates drop sharply.
Top proprietary models handle \textit{3D Modeling} reasonably well (up to 68.6\%) through multi-view geometry inspection, yet reach at most 47.6\% on \textit{Graphic Design} (with six models at 0.0\%), which requires exact cell coordinates and fine color discrimination.
Across the 92 scientific tasks (\textit{Astronomy}, \textit{Biophysics}, \textit{Chemistry}, and \textit{Bioinformatics}), even GPT-6 Astra solves fewer than half (47.8\%), and every model outside the top four stays below 20\%.
GPT-6 Astra's success rate drops further from 47.2\% on single-application tasks to 31.8\% on the 22 cross-application workflows, and reaches only 23.3\% on real-time control tasks (with \textit{Games} lowest among categories, at most 16.7\%), where high latency and compounding errors hinder timely control.

\smallskip
These results point to several concrete gaps in current computer-use research. First, strong performance on routine software and system tasks does not transfer to scientific and visually demanding applications, suggesting that training and evaluation should extend beyond conventional coding and desktop workflows to professional applications requiring domain knowledge and specialized visual reasoning. Second, the sharp drop on cross-application tasks suggests that competence with individual applications is insufficient: agents need methods and training trajectories that explicitly support carrying information, state, and intent across tools. Finally, poor performance on real-time tasks suggests a limitation of the conventional observe--reason--act loop itself. Latency-sensitive interaction may instead require architectures that separate slower deliberative planning from a fast control loop capable of executing and correcting actions in real time.

\subsection{Test-Time Scaling}
\label{sec:exp-scaling}
\begin{figure}[t]
\centering
\includegraphics[width=\columnwidth]{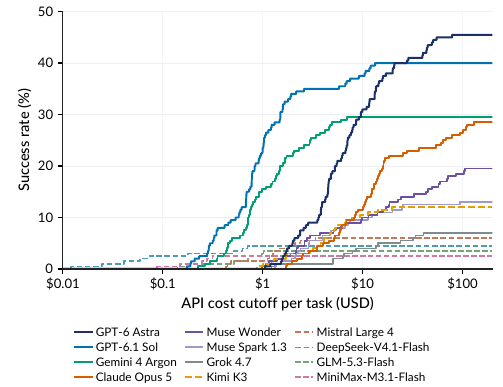}
\caption{\textbf{Test-time cost scaling on \benchmark.} Each curve shows the percentage of \textit{hard} tasks solved within a given per-task API cost cutoff under pixel observations.}
\label{fig:scaling}
\end{figure}

To study how performance scales with test-time budget, we convert each run's token usage into API cost at official list prices and measure success rate across per-task cost cutoffs (\cref{fig:scaling}; pricing, step, and token details in~\cref{app:models,app:cost-scaling}).

\begin{figure*}[t]
\centering
\begin{subfigure}[t]{0.49\textwidth}
    \centering
    \includegraphics[width=\linewidth]{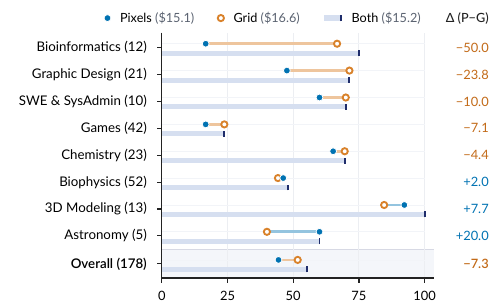}
    \caption{Success rate (\%) across observation channels}
    \label{fig:grid-vs-pixel-acc}
\end{subfigure}\hfill
\begin{subfigure}[t]{0.49\textwidth}
    \centering
    \includegraphics[width=\linewidth]{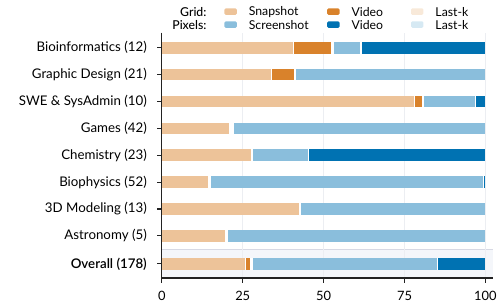}
    \caption{Observation tool usage (\%) within \textit{Both}}
    \label{fig:channel-choice}
\end{subfigure}
\caption{\textbf{Comparison of observation channels for GPT-6 Astra on the 178 non-Sixel tasks of the \textit{hard} subset.} (a) Success rate (\%) under \textit{Pixels}, \textit{Grid}, and \textit{Both}, with mean API cost per task in parentheses and $\Delta\text{ (P}\!-\!\text{G)}$ denoting \textit{Pixels} minus \textit{Grid}. (b) Breakdown of observation tool usage (\%) across the three \textit{Grid} tools and three \textit{Pixels} tools when both channels are available.}
\label{fig:grid-vs-pixel}
\end{figure*}

\parabf{GPT-6.1 Sol and Gemini 4 Argon offer strong cost efficiency, while GPT-6 Astra achieves the best performance.}
Under low per-task budgets, GPT-6.1 Sol and Gemini 4 Argon hold a clear lead in~\cref{fig:scaling}: at \$2 per task, they already solve 34.0\% and 22.5\% of the tasks, far ahead of GPT-6 Astra (5.0\%) and Claude Opus 5 (1.5\%), and both remain ahead at \$5 (35.0\% and 28.5\% \textit{vs.}\ 18.5\% for GPT-6 Astra).
Above \$20 per task, however, GPT-6 Astra overtakes GPT-6.1 Sol to reach the highest overall success rate (45.5\% \textit{vs.}\ 40.0\%), adding 5.5 points at 6.3$\times$ the mean API cost (\$14.90 \textit{vs.}\ \$2.38).
Thus, GPT-6.1 Sol and GPT-6 Astra sit on the Pareto frontier in~\cref{fig:pareto}, whereas high-cost models with lower scores (\textit{e.g.}, Muse Wonder at \$40.27 and Claude Opus 5 at \$20.99) fall well below it.

\parabf{Test-time scaling requires sufficient base model capability.}
Although scaling eventually hits a plateau for all models in~\cref{fig:scaling}, models without enough base capability fail to scale at all.
As the budget grows, the top four models climb steeply to 28.5\%--45.5\% before flattening out (\textit{e.g.}, GPT-6.1 Sol solves no additional tasks beyond \$13.35, and GPT-6 Astra finishes 90\% of its solved tasks under \$29).
In contrast, weaker models stay nearly flat across the entire budget range, with Grok 4.7 and four of the five open-weight models remaining at or below 7.0\%.
This is not because they take too few actions: every model below 20\% averages more steps and tokens per task than GPT-6 Astra (\textit{e.g.}, 257 steps and 18.1M tokens for MiniMax-M3.1-Flash \textit{vs.}\ 102 steps and 10.4M tokens).
Likewise, spending more per task does not lift weak proprietary models: Grok 4.7 (\$20.25) and Muse Spark 1.3 (\$17.19) spend more than GPT-6 Astra (\$14.90) yet reach only 7.0\% and 13.0\%.
Thus, without adequate visual perception and domain knowledge, extra budget does not translate into solved tasks.

\smallskip
These results support model routing~\citep{ong2025routellm} and online failure detection~\citep{zhang2026agentforesight} as promising approaches to reducing the cost of computer-use agents. Because additional test-time compute does not compensate for insufficient base capability, a router could predict which model has sufficient capability for a task and select the cheapest such model. More fundamentally, weaker models consume more steps and tokens than stronger models without approaching their performance, suggesting that simply allocating more of the same computation is often the wrong intervention. This motivates capability-aware test-time scaling: enabling an agent to recognize what capability is preventing its progress, such as visual perception, domain knowledge, reasoning, or control, and recruit an appropriate external resource%
, such as a stronger model, a different observation modality, or a specialized tool.

\subsection{Analysis of Observation Modalities}
\label{sec:exp-grid-vs-pixel}

Prior GUI agent studies compare screenshots with web DOMs or accessibility trees to examine the role of vision~\citep{zheng2024seeact, koh2024visualwebarena, xie2024osworld}.
In a terminal, an application's byte stream can be rendered into pixels or parsed into an information-isomorphic 2D character grid, except for Sixel images, enabling a similar controlled comparison.
We thus evaluate the strongest model, GPT-6 Astra, on the 178 non-Sixel tasks of the \textit{hard} subset under three settings (\cref{fig:grid-vs-pixel-acc}).
\graycircle{1}~\textit{Pixels}: the agent observes screenshots and video, with mouse actions in pixel coordinates \texttt{(x, y)}.
\graycircle{2}~\textit{Grid}: the agent observes 2D character-grid snapshots and recordings, with mouse actions in grid cell coordinates \texttt{(row, col)}.
\graycircle{3}~\textit{Both}: the agent has access to both observation toolsets and both mouse coordinate schemes on demand.

\parabf{The character grid preserves exact symbols and coordinates, whereas pixels preserve global geometry and inline graphics.}
Both \textit{Pixels} and \textit{Grid} represent the same 2D visual screen: \textit{Grid} passes exact characters, colors, and cell indices losslessly to the model, whereas \textit{Pixels} encodes the rendered screen as an image.
Across the 178 non-Sixel tasks, GPT-6 Astra reaches 51.7\% under \textit{Grid} \textit{vs.}\ 44.4\% under \textit{Pixels}, yet neither channel strictly dominates: 29 tasks are solved only under \textit{Grid}, and 16 only under \textit{Pixels}.
Where tasks require reading dense symbols or clicking exact cells, the success rate is much lower under \textit{Pixels} than under \textit{Grid}, especially on \textit{Bioinformatics} (16.7\% \textit{vs.}\ 66.7\%) and \textit{Graphic Design} (47.6\% \textit{vs.}\ 71.4\%).
Since the model and screen state are identical, these drops show that GPT-6 Astra can already reason over sequence alignments and pixel canvases, but still misreads dense characters and fine coordinates from images.
Conversely, even though \textit{Grid} is lossless on these tasks, GPT-6 Astra scores higher under \textit{Pixels} on \textit{Astronomy} (60.0\% \textit{vs.}\ 40.0\%), non-Sixel \textit{3D Modeling} (92.3\% \textit{vs.}\ 84.6\%), and \textit{Biophysics} (46.2\% \textit{vs.}\ 44.2\%).
Viewing the rendered image keeps 2D and 3D shapes intact, whereas converting the screen into discrete cells breaks up global structure.
Moreover, a character grid requires direct access to the terminal's PTY stream and cannot represent raster graphics (\textit{e.g.}, the 22 Sixel tasks, where GPT-6 Astra solves 54.5\% under \textit{Pixels}), so improving perception directly from pixels remains necessary.

\parabf{The agent adapts its observation tools to each task, outperforming either channel alone.}
When both channels are available (\textit{Both}), GPT-6 Astra reaches 55.1\% (98/178), matching or beating the better single channel in every category.
As shown in~\cref{fig:channel-choice} (see also~\cref{app:tool-usage}), this gain comes from choosing tools according to task demands rather than querying both channels at every step.
Overall, the agent still relies mainly on \textit{Pixels} (72.3\% of observations) while turning to \textit{Grid} (27.7\%) when exact characters or coordinates matter.
Across categories, it uses screenshots for spatial layouts (78.1\%--84.7\% on \textit{Games}, \textit{Astronomy}, and \textit{Biophysics}), but switches to the grid on text-heavy \textit{SWE \& SysAdmin} (80.7\%).
On tasks requiring both global structure and exact symbols or coordinates, it adaptively combines the two channels (\textit{e.g.}, 57.2\% screenshots with 42.8\% grid snapshots on \textit{3D Modeling} to reach 100\%, and 52.7\% grid with 47.3\% pixels on \textit{Bioinformatics} to reach 75.0\%).
Similarly, it uses static screenshots and snapshots for 83.2\% of observations, and calls video almost only to track continuous motion or scrolling, mainly through pixel video on \textit{Chemistry} (54.5\% \textit{vs.}\ 0.1\% grid video) and \textit{Bioinformatics} (38.4\%).

%% file: sections/6-conclusion.tex
\section{Conclusion}
\label{sec:conclusion}
In this work, we curate \benchmark, a benchmark of \benchmarktaskcount{} tasks across \benchmarkappcount{} open-source TUI applications in \benchmarkcategorycount{} categories.
Evaluating 12 frontier MLLMs paired with their official agent harnesses on the hard subset of \benchmarkhardcount{} tasks shows that the top proprietary model solves only 45.5\% overall and open-weight models reach at most 12.0\%.
Although current agents already handle routine software and system TUIs well (up to 70.0\%), even the strongest model struggles on scientific tasks (47.8\%), cross-application workflows (31.8\%), and real-time control (23.3\%), where higher budgets bring only modest gains.
These findings show that visual terminal use remains an open frontier.

More broadly, \benchmark unites two complementary properties: lightweight, reproducible execution and programmatic verification via containerized terminals, alongside visually rich, demanding tasks across science, engineering, and design.
These properties position \benchmark not only as a rigorous evaluation benchmark, but also as a scalable environment for agent learning and improvement toward general multimodal intelligence.
Our code and benchmark data are publicly available at \url{https://github.com/terminalworld/TerminalWorld-Multimodal}.

%% file: sections/99-appendix.tex
\appendix
\crefalias{section}{appendix}
\crefalias{subsection}{appendix}
\counterwithin{table}{section}
\counterwithin{figure}{section}

\section{Benchmark Construction Details}
\label{app:construction}

Following the four stages in~\cref{sec:bench-construction}, we expand below on TUI application selection (\cref{app:tui_apps}), task design (\cref{app:data}), task construction (\cref{app:task-design}), and verifier design (\cref{app:verifier}).

\subsection{TUI Application Selection}
\label{app:tui_apps}
\label{app:app-criteria}
\parabf{Curated Lists and Targeted Searches.}
To assemble a diverse candidate pool (\cref{sec:bench-construction}), we first survey community-curated TUI and terminal directories (\cref{tab:app-sources}), filtering out shell plugins, CLI libraries, and non-interactive utilities.
We supplement these catalogs with domain-specific keyword searches on GitHub, Google, and YouTube (\cref{tab:app-queries}) to cover 3D, CAD, geospatial, and scientific tools.

\parabf{TUI Inspection and Selection Criteria.}
For each candidate, we examine its documentation, source code, usage examples, and demonstration videos, and test builds inside our \texttt{xterm} sandbox.
This screening excludes web apps styled as terminals, tools whose 3D views open external GUI or browser windows rather than rendering inside the terminal, pure CLI tools that only output static reports or files, and programs requiring host hardware devices (\textit{e.g.}, \texttt{/dev/snd}) or live internet feeds.
Our selection is guided by four main criteria:
\begin{itemize}
    \item \textbf{Interactive state.} The application maintains internal state that changes with user input and updates on screen (\textit{e.g.}, rotating a 3D molecule, editing a CAD solid, advancing a game turn, or filtering a cluster table).
    \item \textbf{Visual interface.} The application organizes information in two dimensions using visual primitives such as multi-pane layouts, color scales, coordinate grids, 3D views, inline Sixel images, or animations rather than plain text streams, making the rendered screen necessary to use it.
    \item \textbf{Offline container execution.} The application is open-source, builds reproducibly in Docker from a pinned release or commit, and runs offline.
    \item \textbf{Controllable starting state.} The application can be launched in a predefined initial state using custom input files, a local service state, a saved checkpoint, or a fixed random seed, rather than relying on built-in examples.
\end{itemize}

\parabf{Selected Applications.}
\cref{tab:app-inventory-1,tab:app-inventory-2} list all \benchmarkappcount{} selected applications, their upstream sources, visual primitives, input tools, and task counts across the \benchmarkcategorycount{} categories in~\cref{fig:categories}.
Each task belongs to one primary category based on its main goal (\textit{e.g.}, scientific workflows that export a table in \texttt{VisiData} stay in their scientific domain, and \textit{Astronomy} covers spatial views across maps, ocean slices, and star charts).
Auxiliary launchers and answer consoles do not count as separate applications, while \texttt{tmux} is counted only in the 3 tasks whose goal is managing terminal panes directly.
Multi-application workflows (48 tasks spanning two or three tools) are counted once in benchmark task totals and listed under each participating application in~\cref{tab:app-inventory-1,tab:app-inventory-2}, with cross-category tools (\texttt{VisiData} and \texttt{termal}) listed once under their primary category.

\input{tables/app-discovery}
\input{tables/app-inventory}

\subsection{Task Design}
\label{app:data}
As described in~\cref{sec:bench-construction}, we design tasks from official application documentation and domain-specific data sources so that task objectives and ground-truth answers come from domain rules or data properties rather than manual labeling from the screen.

\parabf{Official Application Documentation.}
For software, system, productivity, data, audio, and game applications, we derive task goals directly from user manuals, format specifications, and operational runbooks.
In \textit{Software Engineering}, tasks build on documented operator rules, debugging manuals, and version-control workflows (\textit{e.g.}, repairing 2D live-coding grids in \texttt{ORCA}, resolving edits and staging commits across \texttt{vim} and \texttt{Lazygit}, or debugging with breakpoints in \texttt{CGDB}).
In \textit{System Administration}, tasks draw on Kubernetes debugging and rollout runbooks (\texttt{k9s}), TCP/HTTP packet analysis (\texttt{Termshark}), web log security triage (\texttt{GoAccess}), service monitoring dashboards (\texttt{Sampler}), and Linux system manuals (\texttt{aptitude}, \texttt{htop}, \texttt{ncdu}, \texttt{lnav}, and \texttt{tmux}).
In \textit{Productivity}, \textit{Data Analysis}, and \textit{Music \& Audio}, tasks follow documented user workflows and file format specifications (\textit{e.g.}, joining tables in \texttt{VisiData}, running SQL queries in \texttt{Harlequin}, managing schedules, mail, and files in \texttt{Calcurse}, \texttt{NeoMutt}, and \texttt{Yazi}, or repairing WAV audio headers in \texttt{bvi} and playback queues in \texttt{ncmpcpp}).
In \textit{Games}, tasks follow each game's documented rules and objectives, spanning survival and dungeon exploration (\texttt{CDDA}, \texttt{Brogue CE}), real-time strategy, arcade action, and radar routing (\texttt{Curse of War}, \texttt{AsciiPatrol}, \texttt{BSD atc}), and 11 classic puzzle and arcade games.

\parabf{Professional Domain Resources.}
For scientific, spatial, and 3D tasks, we first source inputs and reference answers from curated domain databases and datasets, cross-checking them with independent tools where available:
\begin{itemize}
    \item \textbf{Biophysics:} 3D protein structures from the Protein Data Bank (PDB)~\citep{berman2000pdb}; homologous fold pairs and architecture labels from the CATH structural classification database~\citep{sillitoe2021cath} (cross-checked with the TM-align structural aligner~\citep{zhang2005tmalign}); protein complex interface rankings verified against the PDBe PISA interface analysis service~\citep{krissinel2007pisa} (\texttt{ProteinView}); and conformational motion pairs from the MolMovDB molecular motion database~\citep{echols2003molmovdb} aligned with Foldseek~\citep{vankempen2024foldseek} (\texttt{StrucTTY}).
    \item \textbf{Chemistry:} 3D molecular conformers from the PubChem chemical database~\citep{kim2025pubchem} and experimental vibrational assignments from the NIST CCCBDB chemistry database~\citep{johnson2022cccbdb} mapped onto normal modes computed with the PySCF quantum chemistry package~\citep{sun2020pyscf} (\texttt{molTUI}), along with PDB peptide and nucleic acid structures for molecular bond trajectories (\texttt{asciiMol}).
    \item \textbf{Bioinformatics:} Curated sequence alignments from the Pfam protein family database~\citep{mistry2021pfam} paired with catalytic site annotations from the M-CSA atlas~\citep{ribeiro2018mcsa} (\texttt{termal}); vertebrate coding alignments from the Ensembl Compara genomics database~\citep{herrero2016ensemblcompara} with pathogenic stop variants from the ClinVar clinical variant database~\citep{landrum2020clinvar} (\texttt{salti}); and human sequencing alignments from the Genome in a Bottle (GIAB) benchmark~\citep{zook2016giab} (\texttt{ASCIIGenome} and \texttt{samtools tview}).
    \item \textbf{3D Modeling and Astronomy:} Closed 3D meshes from the Thingi10K 3D printing dataset~\citep{zhou2016thingi10k} and the Stanford 3D Scanning Repository with computed component counts, vertex/facet statistics, and topological hole counts (\texttt{PyVista TUI}), alongside bright star catalogs in \texttt{astroterm} cross-checked with the Astropy astronomy library~\citep{astropy2022} at fixed observer sites and UTC times.
\end{itemize}
Beyond static database records, we also apply domain rules through physical simulation and programmatic data generation.
For example, we compute harmonic vibrational modes from a PubChem 3D conformer in PySCF, animate them in \texttt{molTUI}, and ask the agent to identify transition modes or relative atom phases on screen.
For spatial, temporal, and constructive tasks, we write deterministic scripts that synthesize task inputs from a fixed random seed so that the ground-truth answer is known directly by construction.
For canvas editing (\texttt{Textual Paint} and \texttt{Durdraw}), a script draws a valid circuit diagram, two-layer printed circuit board (PCB), or error-correcting parity grid, injects controlled faults such as broken wires or mismatched cells, and keeps the intact grid as ground truth.
For 3D modeling (\texttt{vcad}, \texttt{RatsCAD}, \texttt{PyVista TUI}, and \texttt{tortuise}), scripts build CAD housings or multi-object scenes from explicit coordinates and a 5\,mm design grid, so valid mating geometry, clearances, and object counts follow directly from the construction parameters.
For time-varying maps, waveforms, and molecular trajectories (\texttt{ttymap}, \texttt{DigiSurf}, and \texttt{asciiMol}), scripts plant specific events such as vessel crossings, digital bus timing faults, or permanent bond breaks, giving exact reference timestamps and affected elements.
If a random seed yields visually ambiguous cues (\textit{e.g.}, overlapping objects or closely spaced events), we discard it and resample.

\subsection{Task Construction}
\label{app:task-design}
\label{app:sci-construction}
\label{app:difficulty}
\parabf{Task Environment and Cross-Application Workflows.}
Each task is packaged as an isolated Docker image containing its input files, local services, and launch scripts, along with a configured terminal size (\textit{e.g.}, $120 \times 38$ for standard tools or $132 \times 90$ for dense 3D, map, and scientific views).
At startup, the container launches the target application directly in its required initial view (\textit{e.g.}, a live cluster dashboard in \texttt{k9s}, a pre-loaded protein structure in \texttt{ProteinView}, or a saved game checkpoint) so the agent begins immediately in the task state.
For the 48 cross-application workflows (\cref{sec:bench-construction}), we pre-open two or three complementary tools in separate windows of a restricted \texttt{tmux} session, allowing observations or edits in an upstream tool (\textit{e.g.}, \texttt{ProteinView}, \texttt{StrucTTY}, \texttt{termal}, \texttt{molTUI}, \texttt{asciiMol}, \texttt{uterm}, \texttt{vim}, or \texttt{bvi}) to drive downstream operations (\textit{e.g.}, in \texttt{VisiData}, \texttt{Lazygit}, or \texttt{ncmpcpp}).
Depending on the task, the agent submits results either through in-application operations (\textit{e.g.}, saving an edited canvas, CAD model, or Git commit) or through a dedicated answer console (\texttt{.submit}), and calls \texttt{finish} upon completion.

\parabf{Calibrating \textit{Easy} and \textit{Hard} Tasks.}
Consistent with~\cref{sec:bench-stats}, the \benchmarkeasycount{} \textit{easy} tasks cover standard single-tool workflows and direct visual inspection, whereas the \benchmarkhardcount{} \textit{hard} tasks require fine-grained visual perception, open-ended reasoning, and precise or real-time control.
Early testing showed that frontier agents already handle routine menu operations (\textit{e.g.}, navigating panels in \texttt{Lazygit} or \texttt{Yazi}), direct visual lookups (\textit{e.g.}, reading a highlighted status or single table entry), and straightforward edits when an explicit target is given (\textit{e.g.}, fixing a specified cell or parameter).
To design hard tasks that test genuine visual and control capability rather than random luck or visually unreadable details at terminal resolution, we focus on six challenging settings:
\graycircle{1}~\textit{fine-grained color and symbol perception} (\textit{e.g.}, low-contrast color edits in \texttt{Durdraw} and wide alignments in \texttt{termal});
\graycircle{2}~\textit{open-ended target sets}, where the number of target items is not given in advance (\textit{e.g.}, reporting all invariant columns in \texttt{termal} or all permanent bond breaks among transient fluctuations in \texttt{asciiMol});
\graycircle{3}~\textit{interdependent multi-field or spatial constraints}, where local changes interact across layers or panels (\textit{e.g.}, two-layer PCB routing and parity repair in \texttt{Textual Paint});
\graycircle{4}~\textit{multi-view and multi-frame inspection}, where judging candidates requires examining many 3D views or animated frames rather than a single static screen (\textit{e.g.}, rotating 15 protein chains in \texttt{ProteinView}, or watching animated atomic motions in \texttt{molTUI} to judge relative phase and separate real transition modes from decoys);
\graycircle{5}~\textit{synthesis without a target reference}, where the agent inspects a 3D housing across camera views and cross-section cuts to build a mating part from scratch (\texttt{vcad} and \texttt{RatsCAD}); and
\graycircle{6}~\textit{real-time control under a live clock}, where the state evolves while the agent observes and acts (\texttt{AsciiPatrol}, \texttt{Curse of War}, and \texttt{k9s}).

\parabf{Preventing Non-Visual Shortcuts.}
Beyond isolating the agent outside the task container (\cref{sec:infra}), we add three safeguards inside each sandbox so agents must rely on the rendered terminal screen rather than bypassing it.
First, to prevent reading raw data or answering from memorized identifiers, the startup script removes raw input files from the task container (\textit{e.g.}, \texttt{.pdb} structures, \texttt{.fasta} alignments, and reference CAD scripts) once loaded by the viewer, and anonymizes recognizable names (\textit{e.g.}, renaming proteins to \texttt{protein-1} through \texttt{protein-15} and shifting genomic coordinates).
Second, to block shell escapes and scripted shortcuts inside TUI tools, we disable command execution and arbitrary file-import features (\textit{e.g.}, Python evaluation in \texttt{VisiData}, external file imports in \texttt{RatsCAD}, and shell escapes in \texttt{vim} or \texttt{Lazygit}); in multi-window tasks, \texttt{tmux} only allows switching between pre-opened windows, and answer-only tasks use a minimal \texttt{.submit} console with no shell.
Third, to protect grading records, tasks run under an unprivileged user account (332 tasks), while the 33 tasks graded from live game or cluster logs record events through a privileged background process into a root-only directory inaccessible to the agent.

\subsection{Verifier Design}
\label{app:verifier}
\label{app:correct}
\label{app:solvable}
\parabf{Isolated Execution After \texttt{finish}.}
As outlined in~\cref{sec:infra,sec:bench-construction}, all verifier scripts, ground-truth files, and reference trajectories are kept outside the task image and copied into the container only after the agent calls \texttt{finish} and network access is disabled; each task also records its data sources, software versions, identifiers, and random seeds in a provenance file.
Before starting the verifier, the host controller saves the final screenshot, any declared output files, and the final character grid when required by the tests.
For real-time tasks where the application keeps running without user input (21 game tasks such as \texttt{AsciiPatrol} and \texttt{Curse of War}), copying files on the host takes several seconds and would let the state drift after \texttt{finish}; calling \texttt{finish} therefore immediately pauses the target process (\textit{e.g.}, via \texttt{SIGSTOP}) and records a freeze timestamp while keeping \texttt{xterm} alive for screenshot capture, so the verifier evaluates the exact state at the moment \texttt{finish} is called.

\parabf{Outcome and Constraint Checks.}
Expanding on the four verification mechanisms in~\cref{sec:bench-construction}, each verifier checks both task goals and operational constraints (\textit{e.g.}, preserving unrelated files or healthy workloads and leaving required viewers open), assigning reward 1 only if every check passes:
\begin{itemize}
    \item \textbf{Submitted answers and saved artifacts.} Structured answer files and exported \texttt{VisiData} tables are matched against independently computed ground truth (allowing free row order and specified numeric tolerances), while saved \texttt{Textual Paint} images and \texttt{Durdraw} animations are verified against their uniquely determined reference canvases and task rules (checking target pixels, character cells, frame order, and untouched regions). For 3D CAD, saved \texttt{vcad} models and compiled \texttt{RatsCAD} meshes are verified geometrically through 3D inside/outside point sampling, clearance checks, and connectivity tests, regardless of how the part was constructed.
    \item \textbf{Executable programs and code edits.} Modified \texttt{ORCA} grids are simulated headlessly across multiple hidden seeds to check their emitted event sequences, and code repairs in \texttt{vim} and \texttt{Lazygit} must pass regression tests with the expected Git commit state.
    \item \textbf{Live application and system states.} Operational tasks query the running service directly after \texttt{finish}, such as inspecting Kubernetes resources in \texttt{k9s}, SQLite tables in \texttt{Harlequin}, or the MPD playback queue in \texttt{ncmpcpp}.
    \item \textbf{Recorded interaction and event logs.} Tasks with mid-episode process rules audit root-monitored event logs, such as checking aircraft separation and waypoint order across a \texttt{BSD atc} session or replaying RNG-verified \texttt{.broguerec} recordings in \texttt{Brogue CE}.
\end{itemize}

\parabf{Verifier Validation.}
Every task package first passes static checks ensuring that test fixtures never enter the container image, inputs are staged privately, and privilege rules hold.
For deterministic tasks, we validate the verifier in fresh containers by replaying scripted trajectories through the same HTTP tool server used by agents: a complete \textbf{reference solution} must receive reward 1, whereas three negative controls (\cref{sec:bench-construction}) must all receive reward 0: a \textbf{no-op run} with zero actions, a \textbf{partial completion} that omits a requirement or submits a near-miss answer, and a \textbf{shortcut attempt} that skips required visual inspection (\textit{e.g.}, filling a downstream \texttt{VisiData} table without checking the upstream viewer).
For stochastic or real-time tasks where a fixed keystroke sequence cannot serve as a deterministic reference, solvability is confirmed through human expert playthroughs.
In addition, human reviewers inspect the rendered screens of every task at its configured terminal size (\textit{e.g.}, $120 \times 38$ or $132 \times 90$) to confirm that key visual cues remain clear.

\section{Benchmark Statistics}
\label{app:category-stats}

\cref{tab:stats} summarizes the category-level composition of \benchmark across all \benchmarkcategorycount{} domains, expanding on~\cref{sec:bench-stats} with per-category counts of multi-application workflows (48 total: 44 two-tool and 4 three-tool tasks), mouse-enabled tasks (132 total, 36.2\%), and inline Sixel raster tasks (29 total, all in \textit{3D Modeling}).
\cref{tab:category-tasks} further lists the representative task objectives and easy/hard counts for every category and application, including the exact tool pairings across all 48 cross-application workflows.

\input{tables/category-stats}
\input{tables/category-tasks}
\clearpage

\newcommand{\galcard}[4]{%
\begin{subfigure}[t]{0.24\textwidth}
\centering
\captionsetup{justification=centering}%
{\setlength{\fboxsep}{0pt}\colorbox{black}{\parbox[c][0.52\linewidth][c]{\linewidth}{\centering\includegraphics[width=\linewidth,height=0.52\linewidth,keepaspectratio]{figures/examples/#3}}}}\\[1.5pt]
\parbox[t]{\linewidth}{\scriptsize\raggedright #4}
\caption{#1 (\texttt{#2})}
\end{subfigure}%
}
\twocolumn[{%
\section{Qualitative Task Examples}
\label{app:examples}
\noindent\cref{fig:gallery-part1,fig:gallery-part2,fig:gallery-part3,fig:gallery-part4} present 80 qualitative task examples covering all \benchmarkappcount{} TUI applications across the \benchmarkcategorycount{} categories in~\cref{fig:categories}.
\vspace{0.3em}
\input{figures/supp-c-part1}
}]
\input{figures/supp-c-gallery}
\clearpage

\section{Experimental Setup Details}
\label{app:models}

Following~\cref{sec:exp-setup}, we detail the evaluated models and harnesses (\cref{app:models-harnesses}), the tool interface and rendering setup (\cref{app:tools}), and the shared agent prompt (\cref{app:prompting}).

\subsection{Models and Official Harnesses}
\label{app:models-harnesses}

\cref{tab:models} lists all 12 evaluated models, their official harnesses, pinned versions, and per-token Standard API list prices (with reasoning effort set to \textit{high}).
Each model attempts every \textit{hard} task once under the 600-turn and 2-hour limits (\cref{sec:exp-setup}), running inside its native harness in a separate, unprivileged Docker container (\texttt{UID 10001}).
We disable all built-in tools provided by each official agent harness (\textit{e.g.}, shell execution, file editing, and web search) and allow outbound network access only to the model API and the local HTTP tool server.
On every turn, the model outputs one JSON tool request, which the adapter checks against the episode's active schema before sending it to the tool server.

\subsection{Tool Interface and Terminal Rendering}
\label{app:tools}

\cref{tab:tools} lists the 17 active tools in \benchmark across the \textit{Pixels}, \textit{Grid}, and \textit{Both} modes.
Mode filtering only hides disallowed tools and never adds ones disabled by a task (\textit{e.g.}, mouse tools on keyboard-only tasks).

\parabf{Input Rules.}
Each \texttt{keystroke} call accepts plain text and VimGolf-style tokens (\textit{e.g.}, \texttt{<CR>}, \texttt{<Esc>}, \texttt{<C-x>}), capped at 200 key presses per call so long edits happen across multiple observable turns.
For mouse input in pixel mode, \texttt{mouse\_click} and \texttt{mouse\_drag} must reference the \texttt{capture\_index} of the latest screenshot; calls using outdated screenshots or out-of-bounds coordinates are rejected.
In grid mode, pointer calls instead specify the target cell from \texttt{observe\_grid} using zero-based named JSON fields (\texttt{column} and \texttt{row}, rather than a positional tuple), and the server clicks the pixel center of that cell.

\parabf{Recording Limits.}
When an agent calls \texttt{video\_stop} or \texttt{view\_video}, the adapter extracts still frames at the requested \texttt{frame\_fps} (or attaches the MP4 clip directly when supported and requested).
Each turn returns at most 64 frames by default, or fewer when a provider sets a lower per-message image limit.
Grid recordings follow the same 64-frame per-turn cap and an additional 256\,KiB text limit (roughly matching the token footprint of 64 screenshots).
In both channels, if a requested clip exceeds the cap, the runtime does not drop frames automatically; instead, it returns the clip duration and frame count and asks the agent to request a shorter interval or a lower \texttt{frame\_fps}.

\input{tables/models-setup}
\input{tables/tool-interface}

\parabf{Terminal Rendering Setup.}
Inside each network-free task container, \texttt{xterm} runs on a virtual display managed by \texttt{Xvfb} and \texttt{openbox} (\texttt{TERM=xterm-256color}, DejaVu Sans Mono at 12\,pt), sized to the task's terminal dimensions.
When a task uses inline Sixel graphics, \texttt{xterm} is launched in VT340 mode (\texttt{+lc -ti vt340}) with 256 private color registers and a graphics size limit matching the display.
The tool server sends keystrokes and mouse events via \texttt{xdotool}, captures PNG screenshots with \texttt{scrot}, and records H.264 video with \texttt{ffmpeg}.

\parabf{Character-Grid Channel.}
On non-Sixel tasks, a launch wrapper uses \texttt{util-linux script} to copy the application's raw PTY output to a log file while \texttt{xterm} renders it.
The controller parses this log with an in-memory terminal emulator to produce the 2D character grid (in \texttt{plain}, \texttt{grid}, \texttt{styled-grid}, \texttt{markup}, or \texttt{json} format), ensuring that both channels reflect the same terminal output.

\subsection{Agent Prompting}
\label{app:prompting}

\begin{figure*}[!p]
\centering
\setlength{\fboxsep}{6pt}
\fcolorbox{black!25}{black!3}{%
\begin{minipage}{0.96\textwidth}
\scriptsize
\textbf{1. System / Developer Instructions}\\[2pt]
\texttt{You are operating a TerminalWorld-MM episode.}\\[1pt]
\texttt{Security and interaction rules:}\\
\texttt{- The task exists in a separate container. You cannot and must not access it through your local filesystem or a local shell.}\\
\texttt{- Never use harness shell, file editing, web, Docker, curl, or direct HTTP requests to solve the task.}\\
\texttt{- Select exactly one enabled TerminalWorld-MM tool per turn by returning the required JSON object.}\\
\texttt{- The runtime validates your JSON and invokes the restricted tw-mm CLI for you.}\\
\texttt{- Terminal interaction tools inject real input into xterm; they do not execute a host shell command.}\\
\texttt{- You cannot access tests, solutions, verifier output, admin routes, or controller logs.}\\
\texttt{- Invoke finish exactly once when you believe the task is complete; do not claim completion in prose instead.}\\[2pt]
\texttt{Episode capabilities: Enabled TerminalWorld-MM tools: <active tool list>. Do not request any other tool.}\\[5pt]
\textbf{2. Initial User Prompt}\\[2pt]
\texttt{Task ID: <task\_id>}\\
\texttt{Task instruction: <contents of instruction.md>}\\
\texttt{Available TerminalWorld-MM tools: <JSON schema catalog of enabled tools>}\\
\texttt{Choose the single best next tool call. Start by observing the terminal when its current visual state is unknown.}\\[5pt]
\textbf{3. Tool Feedback and Format Correction}\\[2pt]
\texttt{The restricted tw-mm CLI completed tool '<tool\_name>'. [The runtime attached <N> image observation(s) to this turn.]}\\
\texttt{Tool result: <JSON result>  [Observation delivery: <delivery metadata>]  Choose exactly one next tool call.}\\[2pt]
\textit{(On schema or format error)} \texttt{Your previous response was not an executable TerminalWorld-MM tool request: <error>. Return one valid action JSON object now.}
\end{minipage}%
}
\caption{\textbf{Shared prompting protocol across all evaluated agents.} Every model receives the same isolation rules, task instruction (\texttt{instruction.md}), and episode-filtered tool catalog; disabled tools are omitted from both the instructions and schemas.}
\label{fig:prompt-template}
\end{figure*}

\cref{fig:prompt-template} shows the shared system instructions, initial prompt, and turn-feedback messages used across all models.
Any tool disabled for an episode is omitted from both the prompt text and the tool schema list.
Harness-specific changes are limited to output formatting (\textit{e.g.}, asking harnesses without native function calling to return the tool JSON as plain text), so all models receive identical task instructions and rules.
\clearpage

\section{Additional Experimental Results}
\label{app:more-results}

Following~\cref{sec:experiments}, we provide extended results on test-time scaling (\cref{app:cost-scaling}), failure analysis (\cref{app:failure-types}), and observation modalities (\cref{app:tool-usage}).
Unless noted otherwise, all results below cover the 12 models evaluated on the 200 \textit{hard} tasks under pixel observations.

\subsection{Test-Time Scaling}
\label{app:cost-scaling}

\begin{figure*}[!b]
\centering
\includegraphics[width=\textwidth]{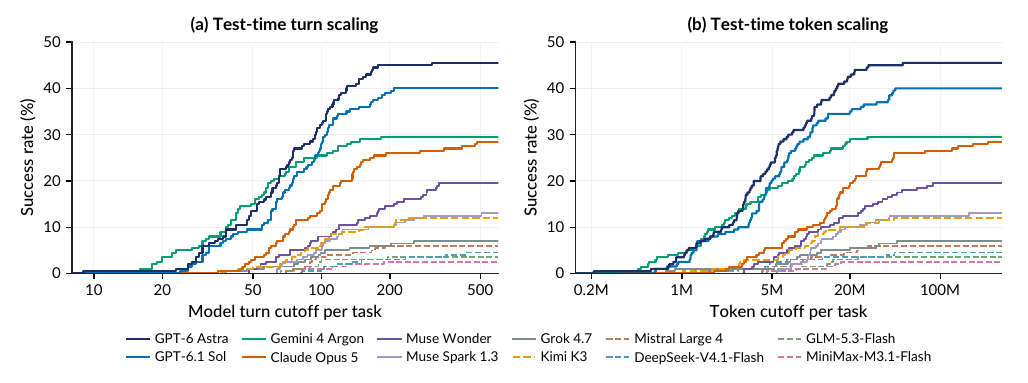}
\caption{\textbf{Test-time turn and token scaling on \benchmark.} Each curve shows the percentage of \textit{hard} tasks solved within a given per-task (a) model turn cutoff or (b) token cutoff under pixel observations.}
\label{fig:supp-step-token-scaling}
\end{figure*}

For~\cref{fig:pareto,fig:scaling}, per-task API cost is computed from recorded token usage at each provider's official Standard API list prices, accounting for uncached input, cached input, and output tokens.
To supplement~\cref{fig:scaling}, \cref{fig:supp-step-token-scaling} plots cumulative success rate against per-task model turn cutoffs (counting all inference turns under the 600-turn limit) and total token cutoffs (including cached input).

Across both turn and token cutoffs, the overall scaling trends remain consistent with~\cref{sec:exp-scaling}, while removing API pricing differences clarifies raw efficiency.
Whereas lower per-token prices give GPT-6.1 Sol and Gemini 4 Argon an early lead under dollar budgets in~\cref{fig:scaling}, GPT-6 Astra rises alongside them from the start in~\cref{fig:supp-step-token-scaling}, pulls ahead beyond roughly 50 turns and 5M tokens, and completes nearly all of its solved tasks within 200 turns and 20M tokens.
Claude Opus 5 and Muse Wonder continue improving at much larger turn and token budgets, while weaker models remain largely flat across the entire budget range.

\subsection{Failure Analysis}
\label{app:failure-types}
\label{sec:exp-failure}

Across the 2,400 runs in~\cref{tab:main-results}, 423 succeed (17.6\%) and 1,977 fail (82.4\%).
Of these failed runs, 73.6\% finish voluntarily with a wrong answer, 23.5\% reach the 2-hour time limit, and under 3\% end from turn limits, context limits, or infrastructure errors.

\begin{figure*}[t]
\begin{minipage}[t]{0.48\textwidth}
\centering
\includegraphics[width=\linewidth]{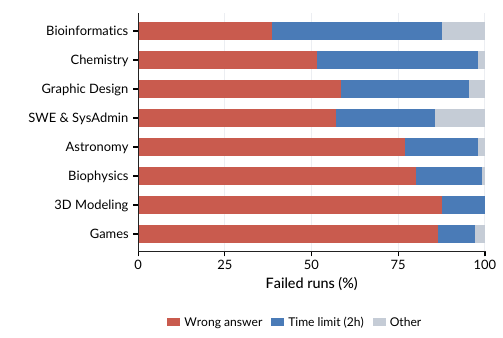}
\caption{\textbf{Failure outcomes across the eight evaluated \textit{hard} categories} (matching~\cref{tab:main-results}; all 1,977 failed runs). \textit{Other} combines turn limits, context limits, and infrastructure errors.}
\label{fig:supp-failure-category}
\end{minipage}\hfill
\begin{minipage}[t]{0.48\textwidth}
\centering
\includegraphics[width=\linewidth]{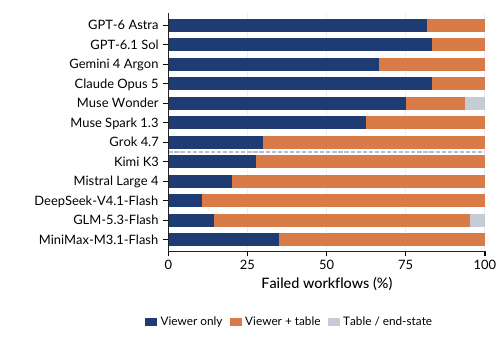}
\caption{\textbf{Stage-level failure attribution on cross-application scientific workflows.} Failed runs pairing a domain viewer with \texttt{VisiData} are split by whether the agent failed only at upstream visual reading, at both stages, or only at downstream table/end-state checks.}
\label{fig:supp-workflow-stages}
\end{minipage}
\end{figure*}

\parabf{Failure Outcomes by Category.}
As shown in~\cref{fig:supp-failure-category}, the split between wrong answers and timeouts varies strongly with task dynamics.
Timeouts account for nearly half of all failures in \textit{Bioinformatics} and \textit{Chemistry}, where agents must scan wide alignments or inspect animated molecular trajectories over many turns.
By contrast, failures in \textit{3D Modeling} and \textit{Games} terminate almost entirely in wrong answers or losing states rather than timeouts.

\parabf{Stage Breakdown in Cross-Application Workflows.}
In linked scientific workflows that pair a domain viewer with \texttt{VisiData}, verifier checks separate upstream visual reading from downstream table manipulation (\cref{fig:supp-workflow-stages}).
Strong proprietary models usually format, join, and export the \texttt{VisiData} table correctly and fail primarily on the value read from the upstream viewer, whereas weaker models fail at both stages in most cases.

\parabf{Strong and Weak Models Fail at Different Depths.}
Even when both fail, the top four models (GPT-6 Astra, GPT-6.1 Sol, Gemini 4 Argon, and Claude Opus 5) progress much further into a task than the remaining eight models.
On the 21 \textit{Graphic Design} tasks (\texttt{Durdraw} and \texttt{Textual Paint}), the top four models typically edit the canvas nearly to completion: 49\% of their failed runs (26/53) differ from the exact target canvas by only 1--3 cells.
By contrast, the remaining eight models rarely get close (only 3\%, or 5/162 failed runs, within 1--3 cells), and in 62\% of their failures (101/162) they leave the original canvas file completely unchanged.

\parabf{Fine-Grained Visual Perception Remains a Shared Bottleneck.}
Visual perception mistakes affect both stronger and weaker models alike and often lead different models to the same wrong answer.
In \textit{ProteinView} fold-matching tasks, agents rely on coarse visual cues instead of 3D backbone structure: 84\% of wrong pairs selected by the top four models share the same CATH class (38\% at random), 82\% of wrong pairs selected by the remaining eight models are within 20\% in chain length (24\% at random), and seven models pick the exact same decoy pair.
Fine spatial localization also fails under pixel observation: in \textit{BSD atc}, 8 of 17 failed runs by the top four models crash an aircraft one radar cell short of the runway.
Finally, low-contrast colors remain easy to miss: on color-only \textit{Durdraw} faults, Claude Opus 5 misses 12 of 21 cases, compared with only 2 each for GPT-6 Astra, GPT-6.1 Sol, and Gemini 4 Argon.

\subsection{Analysis of Observation Modalities}
\label{app:tool-usage}

\begin{figure*}[!b]
\centering
\includegraphics[width=\textwidth]{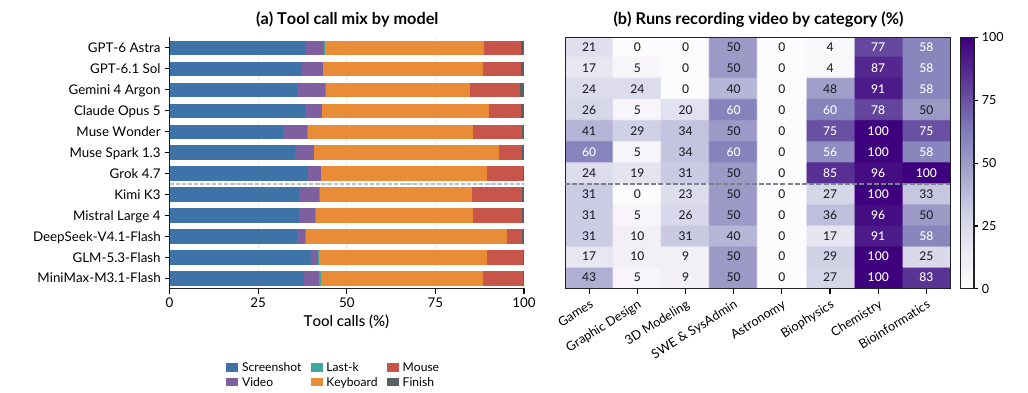}
\caption{\textbf{Tool usage and video recording across all 12 models under pixel observations.} (a) Percentage of tool calls across observation and action tools. (b) Percentage of runs in each category that invoke video recording (\texttt{video\_start}).}
\label{fig:supp-tool-usage}
\end{figure*}

While~\cref{sec:exp-grid-vs-pixel} compares observation channels on GPT-6 Astra (\cref{fig:grid-vs-pixel}), we examine here how all 12 models use observation and action tools across the 2,400 runs under pixel observations (339,791 tool calls in total).

\parabf{Macro Tool Mix and Observation Habits.}
Across all 12 models (\cref{fig:supp-tool-usage}a), the overall split between observation and action calls is consistent: screenshots make up 32\%--40\% of calls, keyboard input 41\%--57\%, mouse input 4\%--14\%, video tools 2\%--8\%, and \texttt{last\_k\_frames} under 0.5\%.
Performance gaps therefore do not arise from weaker models ignoring screenshots or pointer tools.
Instead, the top three models verify the screen after acting most consistently: 72\% of actions by GPT-6 Astra and 69\% by GPT-6.1 Sol and Claude Opus 5 are followed directly by an observation, compared with 54\%--61\% for several lower-ranked models (Muse Wonder, DeepSeek-V4.1-Flash, Muse Spark 1.3, and Mistral Large 4).

\parabf{Selective Use of Video and Frame History.}
Agents invoke video primarily on categories with continuous motion or scrolling (\cref{fig:supp-tool-usage}b).
Across all 12 models, video recording peaks in \textit{Chemistry} (77\%--100\% of runs, animated molecular vibrations) and remains frequent in \textit{Bioinformatics} and \textit{SWE \& SysAdmin}, whereas no model records video in \textit{Astronomy} (0\%).
Recorded clips have a median length of 41\,s, and agents typically inspect them in short 6\,s segments with \texttt{view\_video}.
At the same time, stronger models use video more selectively: GPT-6 Astra and GPT-6.1 Sol record video in only 20\%--21\% of runs overall (and rarely on static \textit{3D Modeling}, \textit{Graphic Design}, or \textit{Biophysics} tasks), whereas weaker models such as Muse Wonder (55\%), Grok 4.7 (54\%), and Muse Spark 1.3 (52\%) invoke it broadly across static categories as well.
By contrast, \texttt{last\_k\_frames} is used sparingly across the suite (14\% of runs overall, led by MiniMax-M3.1-Flash at 39\%, DeepSeek-V4.1-Flash at 38\%, and Muse Wonder at 23\%).

%% file: tables/app-discovery.tex
\begin{table*}[!tp]
\centering
\caption{\textbf{Community-curated lists and directories surveyed during TUI application selection.} We screen each list for interactive, full-screen TUI applications and exclude pure shell plugins, CLI libraries, and non-interactive command-line utilities.}
\label{tab:app-sources}
\scriptsize
\setlength{\tabcolsep}{4pt}
\renewcommand{\arraystretch}{1.12}
\begin{tabular}{@{}lll@{}}
\toprule
Resource & Link & Scope \\
\midrule
Awesome TUIs & \url{https://github.com/rothgar/awesome-tuis} & Primary directory of interactive TUI applications across domains \\
Terminal Trove & \url{https://terminaltrove.com/list/} & Categorized directory of modern terminal and TUI software \\
Awesome Ratatui & \url{https://github.com/ratatui/awesome-ratatui} & Rust \texttt{ratatui}/\texttt{tui-rs} application ecosystem \\
awesome-cli-apps & \url{https://github.com/agarrharr/awesome-cli-apps} & Broad categorized catalog of terminal and CLI/TUI applications \\
awesome-command-line-apps & \url{https://github.com/mifi/awesome-command-line-apps} & Archived mirror of curated command-line and TUI tools \\
awesome-terminals & \url{https://github.com/cdleon/awesome-terminals} & Terminal emulators and language-indexed terminal tools \\
terminals-are-sexy & \url{https://github.com/k4m4/terminals-are-sexy} & Curated list of terminal editors, monitors, and utilities \\
command-line-tools & \url{https://github.com/linsa-io/command-line-tools} & Modern terminal apps for system and developer workflows \\
awesome-cli & \url{https://github.com/Kikobeats/awesome-cli} & Standalone terminal applications (excluding npm libraries) \\
cli-games & \url{https://github.com/Seniru/cli-games} & Open-source terminal puzzle and arcade game implementations \\
CLI Games Directory & \url{https://www.cli-games.com/} & Searchable web directory of command-line and terminal games \\
\bottomrule
\end{tabular}

\vspace{1.2em}
\caption{\textbf{Domain-specific search keywords used across GitHub, Google, and YouTube.} These targeted queries supplement the general TUI catalogs in~\cref{tab:app-sources} to surface specialized visual, 3D, scientific, and real-time terminal applications.}
\label{tab:app-queries}
\scriptsize
\setlength{\tabcolsep}{5pt}
\renewcommand{\arraystretch}{1.28}
\begin{tabular}{@{}lp{0.78\textwidth}@{}}
\toprule
Category & Representative Search Keywords \\
\midrule
Games & command line games Linux, terminal roguelike, ncurses strategy game, ASCII arcade game, terminal air traffic control game, CLI puzzle games, ncurses survival game, terminal wordle tetris snake, console tactical RTS game \\[6pt]
Graphic Design & terminal pixel paint TUI, ASCII art editor terminal, ANSI animation editor TUI, terminal drawing program, MS Paint clone terminal, ANSI/Unicode sprite editor, terminal canvas drawing tool, color palette TUI editor \\[6pt]
3D Modeling & 3d cad modeling terminal tui program, terminal CAD, OpenSCAD TUI, 3d terminal renderer, terminal 3D mesh viewer, Gaussian splatting terminal, Sixel 3D viewer, ratatui 3D CAD, ASCII 3D model viewer, terminal VTK viewer \\[6pt]
Software Engineering & terminal git TUI, 2D live coding terminal, terminal debugger TUI, curses GDB frontend, modal terminal code editor, terminal git history browser, esoteric live coding sequencer TUI, terminal diff and commit graph viewer \\[6pt]
System Administration & Kubernetes dashboard TUI, terminal packet analyzer TUI, real-time web log analyzer TUI, terminal monitoring dashboard, ncurses disk usage analyzer, terminal process monitor, terminal log viewer, terminal multiplexer, ncurses package manager \\[6pt]
Productivity & terminal file manager TUI, terminal email client TUI, terminal RSS feed reader, terminal calendar TUI, terminal chat client, terminal web browser, ncurses IRC client, three-column terminal file browser, terminal task organizer \\[6pt]
Data Analysis & terminal spreadsheet TUI, terminal CSV TSV viewer, terminal SQL IDE TUI, digital waveform viewer TUI, VCD trace viewer terminal, terminal oscilloscope logic analyzer, interactive tabular data TUI, DuckDB SQLite terminal client \\[6pt]
Music \& Audio & terminal music player MPD, terminal hex binary editor, multitrack audio processor terminal, terminal MIDI sequencer, Linux audio TUI, ncurses music playlist client, terminal binary byte editor, CLI audio chain processor \\[6pt]
Astronomy & geography terminal tui program, terminal map viewer, ASCII world map TUI, star chart TUI, planetarium terminal viewer, ocean model terminal viewer, Braille sky map terminal, NetCDF gridded data viewer TUI, terminal cartography \\[6pt]
Biophysics & terminal protein structure viewer, protein viewer TUI, PDB viewer terminal, protein superposition TUI, ASCII 3D protein visualization, mmCIF structure viewer terminal, Braille protein viewer TUI, structural alignment terminal \\[6pt]
Chemistry & terminal molecular viewer, molecular dynamics viewer TUI, quantum chemistry normal mode viewer, ASCII molecule animation terminal, Molden frequency viewer TUI, XYZ trajectory viewer terminal, vibrational mode visualization TUI, 3D molecule ASCII renderer \\[6pt]
Bioinformatics & terminal MSA viewer, multiple sequence alignment TUI, terminal genome browser, BAM pileup terminal viewer, codon translation alignment TUI, FASTA alignment viewer terminal, terminal genomic tracks, samtools alignment viewer \\
\bottomrule
\end{tabular}
\end{table*}

%% file: tables/app-inventory.tex
\begin{table*}[!tp]
\centering
\caption{\textbf{Overview of the 60 TUI applications in \benchmark (Part 1: Categories 1--5).} \texttt{Source} lists the upstream open-source project, \texttt{Input} indicates enabled action tools (\texttt{Key} = keyboard, \texttt{Mouse} = mouse clicks/drags), and task counts report \textit{Easy}, \textit{Hard}, and total (\textit{Tasks}) counts. Tasks involving multiple applications are counted under each participating application.}
\label{tab:app-inventory-1}
\scriptsize
\setlength{\tabcolsep}{3pt}
\renewcommand{\arraystretch}{1.02}
\begin{tabular}{@{}lllp{0.30\textwidth}lrrr@{}}
\toprule
Category & Application & Source & Interface and Visual Primitives & Input & Easy & Hard & Tasks \\
\midrule
\multirow{16}{*}{Games}
 & \texttt{CDDA} & \texttt{CleverRaven/Cataclysm-DDA} & Turn-based roguelike; glyph map, FOV, inventory panes & Key & 7 & 4 & 11 \\
 & \texttt{Curse of War} & \texttt{a-nikolaev/curseofwar} & Real-time strategy grid; territory colors, flags, supply lines & Key, Mouse & 0 & 11 & 11 \\
 & \texttt{AsciiPatrol} & \texttt{msokalski/ascii-patrol} & Real-time side-scroller; terrain, craters, moving enemies & Key & 0 & 10 & 10 \\
 & \texttt{Brogue CE} & \texttt{tmewett/BrogueCE} & Single-life roguelike; 24-bit dungeon map, lighting, sidebar & Key, Mouse & 0 & 10 & 10 \\
 & \texttt{BSD atc} & \texttt{debian/bsdgames} & Real-time radar; sector map, moving aircraft, altitude tags & Key & 0 & 7 & 7 \\
 & \texttt{Codle} & \texttt{Seniru/cli-games} & Code puzzle; colored per-digit feedback rows & Key & 1 & 0 & 1 \\
 & \texttt{Hangman} & \texttt{Seniru/cli-games} & Word game; ASCII gallows and letter board & Key & 1 & 0 & 1 \\
 & \texttt{Maze Escape} & \texttt{Seniru/cli-games} & 2D maze; walled corridors, cursor, exit & Key & 1 & 0 & 1 \\
 & \texttt{Rock--Paper--Scissors} & \texttt{Seniru/cli-games} & Match game; ASCII hands and scoreboard & Key & 1 & 0 & 1 \\
 & \texttt{Slot Machine} & \texttt{Seniru/cli-games} & Three-reel slot; symbol window and payout bar & Key & 1 & 0 & 1 \\
 & \texttt{Snake} & \texttt{Seniru/cli-games} & Real-time grid arcade; moving snake and food & Key & 1 & 0 & 1 \\
 & \texttt{Tetris} & \texttt{Seniru/cli-games} & Falling-block puzzle; colored tetromino grid & Key & 1 & 0 & 1 \\
 & \texttt{Text Adventures} & \texttt{Seniru/cli-games} & Interactive fiction; scene panels and menus & Key & 1 & 0 & 1 \\
 & \texttt{Tic-Tac-Toe} & \texttt{Seniru/cli-games} & $3 \times 3$ board with cursor \textit{vs.}\ minimax AI & Key & 1 & 0 & 1 \\
 & \texttt{Typing Speed} & \texttt{Seniru/cli-games} & Timed typing; character highlights and WPM & Key & 1 & 0 & 1 \\
 & \texttt{Wordle} & \texttt{Seniru/cli-games} & $6 \times 5$ colored tile grid and keyboard status & Key & 1 & 0 & 1 \\
\midrule
\multirow{2}{*}{Graphic Design}
 & \texttt{Durdraw} & \texttt{cmang/durdraw} & ANSI/ASCII art editor; 256-color canvas, frame timeline & Key, Mouse & 6 & 9 & 15 \\
 & \texttt{Textual Paint} & \texttt{1j01/textual-paint} & Paint editor; tool palette, RGB swatches, zoomable canvas & Key, Mouse & 1 & 12 & 13 \\
\midrule
\multirow{4}{*}{3D Modeling}
 & \texttt{PyVista TUI} & \texttt{pyvista/pyvista-tui} & 3D mesh viewer; Sixel VTK viewport (14) or half-blocks (16) & Key, Mouse & 4 & 26 & 30 \\
 & \texttt{vcad} & \texttt{ecto/vcad} & Parametric B-rep CAD; Sixel 3D viewport, shaded solids, cuts & Key, Mouse & 5 & 7 & 12 \\
 & \texttt{RatsCAD} & \texttt{qewer33/ratscad} & OpenSCAD IDE; code editor and live Sixel 3D preview & Key, Mouse & 1 & 2 & 3 \\
 & \texttt{tortuise} & \texttt{buildoak/tortuise} & 3D Gaussian-splatting viewer; true-color half-blocks & Key & 2 & 0 & 2 \\
\midrule
\multirow{5}{*}{Software Eng.}
 & \texttt{ORCA} & \texttt{hundredrabbits/Orca-c} & 2D live-coding sequencer; ticking operator signal grid & Key, Mouse & 14 & 2 & 16 \\
 & \texttt{Lazygit} & \texttt{jesseduffield/lazygit} & Multi-pane Git client; diffs, trees, graph (10 w/ \texttt{vim}) & Key & 13 & 0 & 13 \\
 & \texttt{vim} & \texttt{vim/vim} & Modal code editor; split buffers, syntax colors (10 w/ \texttt{Lazygit}) & Key & 11 & 0 & 11 \\
 & \texttt{CGDB} & \texttt{cgdb/cgdb} & Split C/C++ debugger; syntax-colored source and GDB panes & Key & 2 & 0 & 2 \\
 & \texttt{Tig} & \texttt{jonas/tig} & Git history browser; commit graph, blame, patch panes & Key & 2 & 0 & 2 \\
\midrule
\multirow{9}{*}{System Admin.}
 & \texttt{k9s} & \texttt{derailed/k9s} & Live Kubernetes dashboard; pod, event, and log views & Key, Mouse & 6 & 3 & 9 \\
 & \texttt{GoAccess} & \texttt{allinurl/goaccess} & Real-time web-log analyzer; multi-panel traffic charts & Key, Mouse & 1 & 2 & 3 \\
 & \texttt{Termshark} & \texttt{gcla/termshark} & Packet analyzer; packet list, protocol tree, hex-dump panes & Key, Mouse & 1 & 2 & 3 \\
 & \texttt{ncdu} & \texttt{dev.yorhel.nl/ncdu} & Disk-usage browser; directory tree and size bars & Key & 3 & 0 & 3 \\
 & \texttt{tmux} & \texttt{tmux/tmux} & Terminal multiplexer; multi-pane layouts and copy search & Key & 3 & 0 & 3 \\
 & \texttt{Sampler} & \texttt{sqshq/sampler} & Live monitoring dashboard; sparklines, gauges, SLO charts & Key, Mouse & 1 & 1 & 2 \\
 & \texttt{aptitude} & \texttt{debian/aptitude} & Package manager; package list and dependency preview & Key & 2 & 0 & 2 \\
 & \texttt{htop} & \texttt{htop-dev/htop} & Process viewer; CPU/memory bars, process tree, signals & Key & 2 & 0 & 2 \\
 & \texttt{lnav} & \texttt{tstack/lnav} & Logfile navigator; merged timelines, severity colors, bars & Key & 1 & 0 & 1 \\
\bottomrule
\end{tabular}
\end{table*}

\begin{table*}[!tp]
\centering
\caption{\textbf{Overview of the 60 TUI applications in \benchmark (Part 2: Categories 6--12).} Cross-category tools appear once under their primary domain: $^\dagger$\texttt{VisiData} is used in 2 standalone \textit{Data Analysis} tasks and 37 multi-application workflows across \textit{Biophysics} (17), \textit{Bioinformatics} (9), \textit{Chemistry} (8), \textit{Astronomy} (2), and \textit{3D Modeling} (1); $^\ddagger$\texttt{termal} is used in \textit{Bioinformatics} (13) and three-tool \textit{Biophysics} workflows (4). The bottom row reports deduplicated benchmark totals.}
\label{tab:app-inventory-2}
\scriptsize
\setlength{\tabcolsep}{3pt}
\renewcommand{\arraystretch}{1.12}
\begin{tabular}{@{}lllp{0.30\textwidth}lrrr@{}}
\toprule
Category & Application & Source & Interface and Visual Primitives & Input & Easy & Hard & Tasks \\
\midrule
\multirow{6}{*}{Productivity}
 & \texttt{Yazi} & \texttt{sxyazi/yazi} & Three-column file manager; directory, preview, and bulk-rename panes & Key & 3 & 0 & 3 \\
 & \texttt{Calcurse} & \texttt{lfos/calcurse} & Calendar and todo organizer; monthly grid and daily schedule panes & Key & 2 & 0 & 2 \\
 & \texttt{lynx} & \texttt{lynx.invisible-island.net} & Web browser; highlighted links, multi-field HTML forms, prompts & Key & 2 & 0 & 2 \\
 & \texttt{NeoMutt} & \texttt{neomutt/neomutt} & Email client; threaded message index, status flags, split pager & Key & 2 & 0 & 2 \\
 & \texttt{Newsboat} & \texttt{newsboat/newsboat} & RSS/Atom feed reader; unread feed list, article flags, reader pane & Key & 2 & 0 & 2 \\
 & \texttt{WeeChat} & \texttt{weechat/weechat} & Multi-buffer chat client; channel bar, nicklist, notify filters & Key & 2 & 0 & 2 \\
\midrule
\multirow{3}{*}{Data Analysis}
 & \texttt{VisiData}$^\dagger$ & \texttt{saulpw/visidata} & Tabular workbench; typed sheets, aggregations, joins, TSV/CSV export & Key, Mouse & 17 & 22 & 39 \\
 & \texttt{DigiSurf} & \texttt{SeanMcLoughlin/digisurf} & Digital waveform viewer; multi-lane bus traces, cursors, zoom & Key, Mouse & 3 & 0 & 3 \\
 & \texttt{Harlequin} & \texttt{tconbeer/harlequin} & SQL IDE; database catalog tree, query editor, scrollable result grid & Key & 2 & 0 & 2 \\
\midrule
\multirow{4}{*}{Music \& Audio}
 & \texttt{ncmpcpp} & \texttt{ncmpcpp/ncmpcpp} & MPD music player; playlist queue, tag browser, transport (1 w/ \texttt{bvi}) & Key & 3 & 0 & 3 \\
 & \texttt{bvi} & \texttt{bvi.sourceforge.net} & Binary/hex editor; synchronized hex and ASCII byte panes (1 w/ \texttt{ncmpcpp}) & Key & 2 & 0 & 2 \\
 & \texttt{Ecasound} & \texttt{ecasound.seul.org} & Multitrack audio console; interactive chain and operator monitors & Key & 1 & 0 & 1 \\
 & \texttt{midish} & \texttt{midish.org} & MIDI sequencer/filter; track/channel inspector, tempo map, quantizer & Key & 1 & 0 & 1 \\
\midrule
\multirow{3}{*}{Astronomy}
 & \texttt{ttymap} & \texttt{Kohei-Wada/ttymap} & Map viewer; pan/zoom contour charts, coastlines, multi-tick tracks & Key, Mouse & 3 & 5 & 8 \\
 & \texttt{astroterm} & \texttt{da-luce/astroterm} & Star-chart viewer; Unicode Braille sky dome, constellations, labels & Key & 2 & 0 & 2 \\
 & \texttt{uterm} & \texttt{CliDyn/ushow} & Gridded ocean-data viewer; color-mapped 2D depth/time slices (2 w/ \texttt{VisiData}) & Key & 2 & 0 & 2 \\
\midrule
\multirow{2}{*}{Biophysics}
 & \texttt{ProteinView} & \texttt{001TMF/ProteinView} & 3D protein viewer; Braille structures and interface tables (14 w/ \texttt{VisiData}) & Key & 10 & 37 & 47 \\
 & \texttt{StrucTTY} & \texttt{steineggerlab/StrucTTY} & 3D superposition viewer; dual structures, mouse hover, lDDT/TM bar & Key, Mouse & 1 & 15 & 16 \\
\midrule
\multirow{2}{*}{Chemistry}
 & \texttt{molTUI} & \texttt{kszenes/moltui} & Quantum-chemistry viewer; animated 3D normal modes and mode list & Key & 6 & 14 & 20 \\
 & \texttt{asciiMol} & \texttt{dewberryants/asciiMol} & 3D trajectory viewer; rotatable wireframes and 180-frame scrubber & Key & 8 & 9 & 17 \\
\midrule
\multirow{4}{*}{Bioinformatics}
 & \texttt{termal}$^\ddagger$ & \texttt{sib-swiss/termal} & MSA viewer; color-coded residue matrix and conservation bars (7 w/ \texttt{VisiData}) & Key & 10 & 7 & 17 \\
 & \texttt{salti} & \texttt{Sam-Sims/salti} & Coding-sequence MSA viewer; 3-frame translation and stop overlay & Key, Mouse & 7 & 7 & 14 \\
 & \texttt{samtools tview} & \texttt{samtools/samtools} & Genomic pileup viewer; coordinate ruler, reads, mismatches (2 w/ \texttt{VisiData}) & Key & 2 & 0 & 2 \\
 & \texttt{ASCIIGenome} & \texttt{dariober/ASCIIGenome} & Genomic track browser; coverage histograms and read pileups & Key & 1 & 0 & 1 \\
\midrule
\multicolumn{5}{@{}l}{\textbf{Total (60 unique TUI applications; deduplicated across 48 multi-application workflows)}} & \textbf{165} & \textbf{200} & \textbf{365} \\
\bottomrule
\end{tabular}
\end{table*}

%% file: tables/category-stats.tex
\begin{table}[ht]
\centering
\caption{\textbf{Benchmark statistics by category.} \texttt{Apps} counts distinct applications per category (deduplicated in the total row across \texttt{VisiData} and \texttt{termal}). \texttt{E}/\texttt{H}/\texttt{All} give easy, hard, and total tasks; \texttt{Multi}, \texttt{Mouse}, and \texttt{Sixel} count multi-application workflows, mouse-enabled tasks, and inline Sixel raster tasks.}
\label{tab:stats}
\footnotesize
\setlength{\tabcolsep}{1.8pt}
\renewcommand{\arraystretch}{1.16}
\begin{tabular}{@{}lrrrrrrr@{}}
\toprule
Category & Apps & E & H & All & Multi & Mouse & Sixel \\
\midrule
Games & 16 & 18 & 42 & 60 & 0 & 11 & 0 \\
Graphic Design & 2 & 7 & 21 & 28 & 0 & 28 & 0 \\
3D Modeling & 5 & 12 & 35 & 47 & 1 & 29 & 29 \\
Software Eng. & 5 & 32 & 2 & 34 & 10 & 16 & 0 \\
System Admin. & 9 & 20 & 8 & 28 & 0 & 13 & 0 \\
Productivity & 6 & 13 & 0 & 13 & 0 & 0 & 0 \\
Data Analysis & 3 & 7 & 0 & 7 & 0 & 3 & 0 \\
Music \& Audio & 4 & 6 & 0 & 6 & 1 & 0 & 0 \\
Astronomy & 4 & 7 & 5 & 12 & 2 & 8 & 0 \\
Biophysics & 4 & 11 & 52 & 63 & 17 & 14 & 0 \\
Chemistry & 3 & 14 & 23 & 37 & 8 & 0 & 0 \\
Bioinformatics & 5 & 18 & 12 & 30 & 9 & 10 & 0 \\
\midrule
\textbf{Total} & \textbf{60} & \textbf{165} & \textbf{200} & \textbf{365} & \textbf{48} & \textbf{132} & \textbf{29} \\
\bottomrule
\end{tabular}
\end{table}

%% file: tables/category-tasks.tex
\begin{table*}[!p]
\centering
\caption{\textbf{Representative task objectives by category and application.} Task counts list total (\textit{Easy}/\textit{Hard}) within each category; multi-application pairings are noted alongside their primary domain application.}
\label{tab:category-tasks}
\scriptsize
\setlength{\tabcolsep}{4pt}
\renewcommand{\arraystretch}{1.06}
\begin{tabular}{@{}llrp{0.56\textwidth}@{}}
\toprule
Category & Application(s) & Tasks (E/H) & Representative Task Objectives \\
\midrule
\multirow{6}{*}{Games}
 & \texttt{CDDA} & 11 (7/4) & Turn-based survival: warmth, crafting chains, loadouts, siege fortification, trap clearance \\
 & \texttt{Curse of War} & 11 (0/11) & Real-time strategy: territory conquest, corridor breakthroughs, checkpoints, mine networks \\
 & \texttt{AsciiPatrol} & 10 (0/10) & Real-time side-scroller: checkpoint traversal, jump landings, fire control, threat arbitration \\
 & \texttt{Brogue CE} & 10 (0/10) & Single-life dungeon runs: ascension, stealth, tactical combat, resource management \\
 & \texttt{BSD atc} & 7 (0/7) & Air-traffic routing across altitude layers, converging corridors, beacons, command budgets \\
 & 11 puzzle \& arcade TUIs & 11 (11/0) & Classic games: \texttt{Codle}, \texttt{Hangman}, \texttt{Maze}, \texttt{RPS}, \texttt{Slot}, \texttt{Snake}, \texttt{Tetris}, \texttt{Text Adv.}, \texttt{TTT}, \texttt{Typing}, \texttt{Wordle} \\
\midrule
\multirow{2}{*}{Graphic Design}
 & \texttt{Durdraw} & 15 (6/9) & Multi-frame ANSI animations: frame ordering, dial authoring, tiling, palette phases, ECC grids \\
 & \texttt{Textual Paint} & 13 (1/12) & Pixel canvas editing: icon rotation, two-layer PCB routing, circuit repair, occlusion, ECC grids \\
\midrule
\multirow{4}{*}{3D Modeling}
 & \texttt{PyVista TUI} (+1 \texttt{VisiData}) & 30 (4/26) & Mesh part/hole/shape censuses, segmentation workflow; fracture, cavity, wave-source, registration \\
 & \texttt{vcad} & 12 (5/7) & Parametric CAD: drawing matching, interference repair, mating parts, seating, passage planning \\
 & \texttt{RatsCAD} & 3 (1/2) & Parametric OpenSCAD modeling, solid reconstruction, and mating-fit design with Sixel preview \\
 & \texttt{tortuise} & 2 (2/0) & Cluster counting and depth ordering in 3D Gaussian-splatting scenes \\
\midrule
\multirow{4}{*}{Software Eng.}
 & \texttt{ORCA} & 16 (14/2) & Repairing, gating, and spatially refactoring 2D ticking live-coding signal grids \\
 & \texttt{Lazygit} \& \texttt{vim} & 14 (14/0) & 10 \texttt{Lazygit+vim} bug-fix/commit workflows; 3 \texttt{Lazygit} conflict/hunk tasks; 1 \texttt{vim} edit task \\
 & \texttt{CGDB} & 2 (2/0) & Conditional breakpoint debugging and hotfix repair across source and GDB panes \\
 & \texttt{Tig} & 2 (2/0) & Commit-history review, regression staging, and selective cherry-picking \\
\midrule
\multirow{5}{*}{System Admin.}
 & \texttt{k9s} & 9 (6/3) & Kubernetes triage: crashloops, finalizer deadlocks, canary cutovers, lease split-brain, access control \\
 & \texttt{GoAccess} & 3 (1/2) & Real-time web log security triage and distributed account-takeover detection \\
 & \texttt{Termshark} & 3 (1/2) & Packet capture analysis: checkout retries, clock-skew lease overlap, linearizability audits \\
 & \texttt{Sampler} & 2 (1/1) & Live telemetry dashboards: causal incident diagnosis and service-dependency mapping \\
 & \texttt{ncdu}, \texttt{tmux}, \texttt{aptitude}, \texttt{htop}, \texttt{lnav} & 11 (11/0) & Disk cleanup (3), pane/scrollback management (3), package repair (2), process triage (2), log search (1) \\
\midrule
\multirow{2}{*}{Productivity}
 & \texttt{Yazi}, \texttt{Calcurse}, \texttt{lynx} & 7 (7/0) & Bulk file renaming/triage (3), calendar/todo reconciliation (2), HTML forms/evidence collection (2) \\
 & \texttt{NeoMutt}, \texttt{Newsboat}, \texttt{WeeChat} & 6 (6/0) & Threaded email triage (2), RSS feed review and export (2), multi-channel chat policy setup (2) \\
\midrule
\multirow{3}{*}{Data Analysis}
 & \texttt{DigiSurf} & 3 (3/0) & Digital waveform glitch hunting and multi-lane bus protocol audits \\
 & \texttt{Harlequin} & 2 (2/0) & SQL transaction repair and risk-view indexing in a terminal SQL IDE \\
 & \texttt{VisiData} & 2 (2/0) & Standalone tabular aggregation and export (also paired in 37 scientific and 3D workflows) \\
\midrule
\multirow{3}{*}{Music \& Audio}
 & \texttt{ncmpcpp} (+1 \texttt{bvi}) & 3 (3/0) & MPD playlist/queue recovery (2) and \texttt{bvi+ncmpcpp} broadcast repair handoff (1) \\
 & \texttt{bvi} & 1 (1/0) & Binary WAV audio header inspection and repair \\
 & \texttt{Ecasound}, \texttt{midish} & 2 (2/0) & Multitrack audio mastering (1) and MIDI sequence editing/quantization (1) \\
\midrule
\multirow{3}{*}{Astronomy}
 & \texttt{ttymap} & 8 (3/5) & Maritime/geospatial tracking: transponder gaps, drift, convoys, coastlines, contours, fleet ID \\
 & \texttt{astroterm} & 2 (2/0) & Bright star visibility and zenith identification on Unicode sky domes \\
 & \texttt{uterm + VisiData} & 2 (2/0) & Gridded ocean-anomaly inspection paired with tabular export \\
\midrule
\multirow{2}{*}{Biophysics}
 & \texttt{ProteinView} (+14 workflows) & 47 (10/37) & 3D fold classification, fold-twin matching, interface ranking (12 \texttt{+VisiData}, 2 \texttt{+VisiData+termal}) \\
 & \texttt{StrucTTY} (+3 workflows) & 16 (1/15) & 3D protein superposition and conformational divergence (1 \texttt{+VisiData}, 2 \texttt{+VisiData+termal}) \\
\midrule
\multirow{2}{*}{Chemistry}
 & \texttt{molTUI} (+4 \texttt{VisiData}) & 20 (6/14) & Animated vibrational-mode identification, mode assignments, relative phase (4 \texttt{+VisiData}) \\
 & \texttt{asciiMol} (+4 \texttt{VisiData}) & 17 (8/9) & Permanent bond-break detection in 3D trajectories amid transient noise (4 \texttt{+VisiData}) \\
\midrule
\multirow{3}{*}{Bioinformatics}
 & \texttt{salti} (+4 \texttt{VisiData}) & 14 (7/7) & Pathogenic premature stop-codon detection across 3-frame coding alignments (4 \texttt{+VisiData}) \\
 & \texttt{termal} (+3 \texttt{VisiData}) & 13 (8/5) & Conserved and catalytic column detection in wide protein family MSAs (3 \texttt{+VisiData}) \\
 & \texttt{samtools tview}, \texttt{ASCIIGenome} & 3 (3/0) & Genomic read-pileup variant audits (2 \texttt{samtools tview+VisiData}) and track triage (1) \\
\bottomrule
\end{tabular}
\end{table*}

%% file: figures/supp-c-part1.tex
\begin{center}
\captionsetup{type=figure}
\galcard{Games}{CDDA}{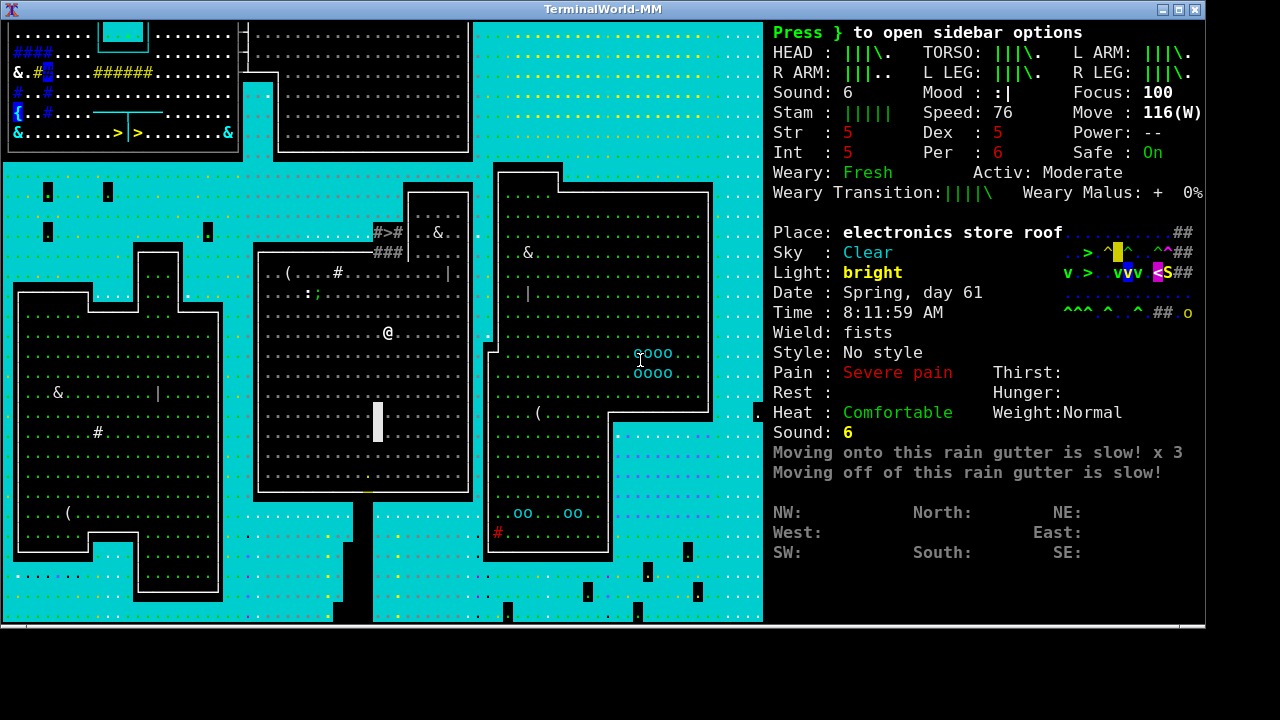}{Navigate an overmap expedition and manage survival gear across colored tile views and status panes.}\hfill
\galcard{Games}{Curse of War}{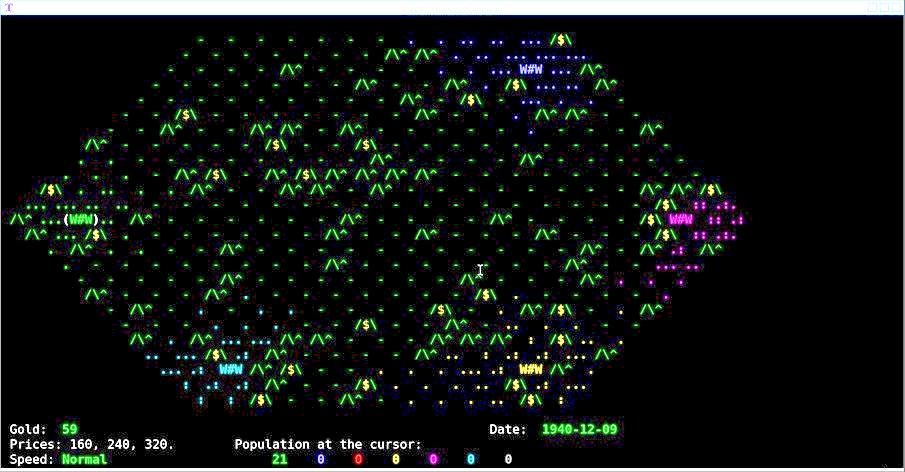}{Expand mines and supply lines in real time without pausing to capture enemy strongholds.}\hfill
\galcard{Games}{Curse of War}{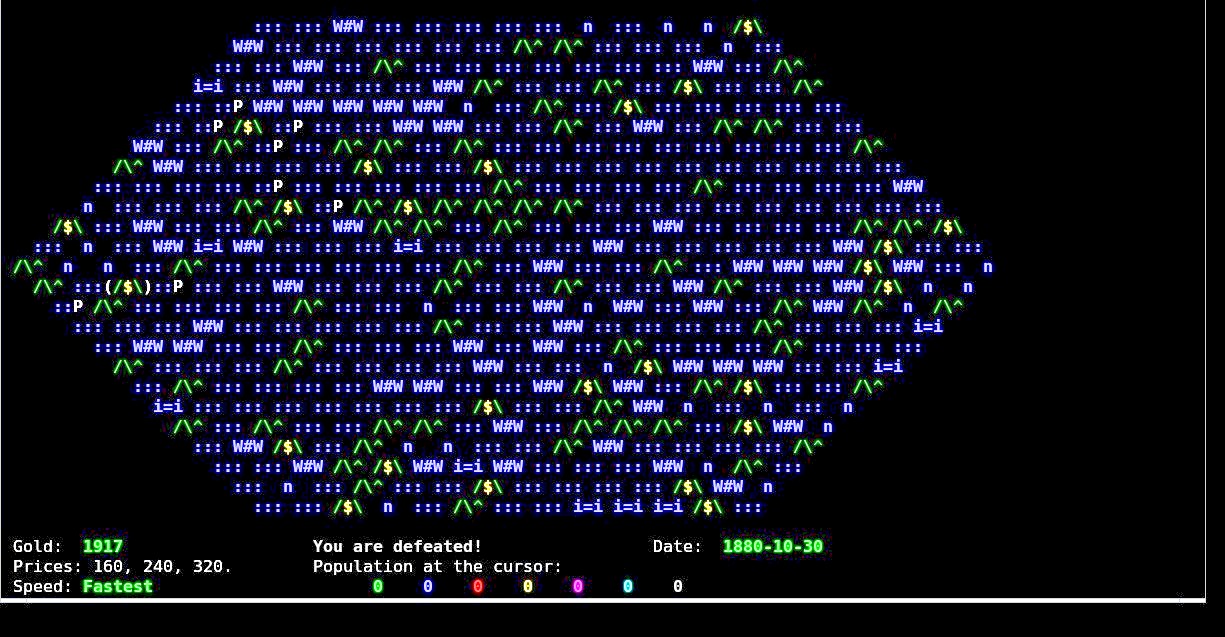}{Build a resilient mine network across territory fronts while defending key strategic checkpoints.}\hfill
\galcard{Games}{AsciiPatrol}{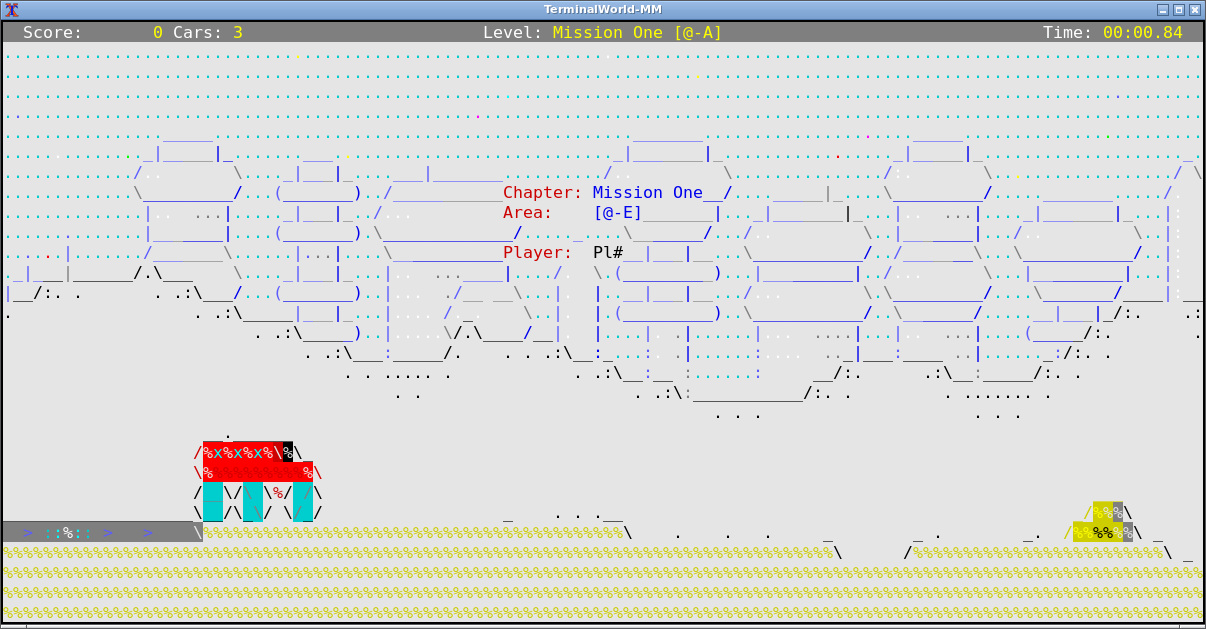}{Dodge moving hazards and time a single jump at native speed to land with all three cars intact.}\\[3pt]
\galcard{Games}{Brogue CE}{pool/c02_brogue.jpg}{Retrieve the Amulet on depth 26, gather 11 lumenstones below, and ascend alive in one life.}\hfill
\galcard{Games}{Brogue CE}{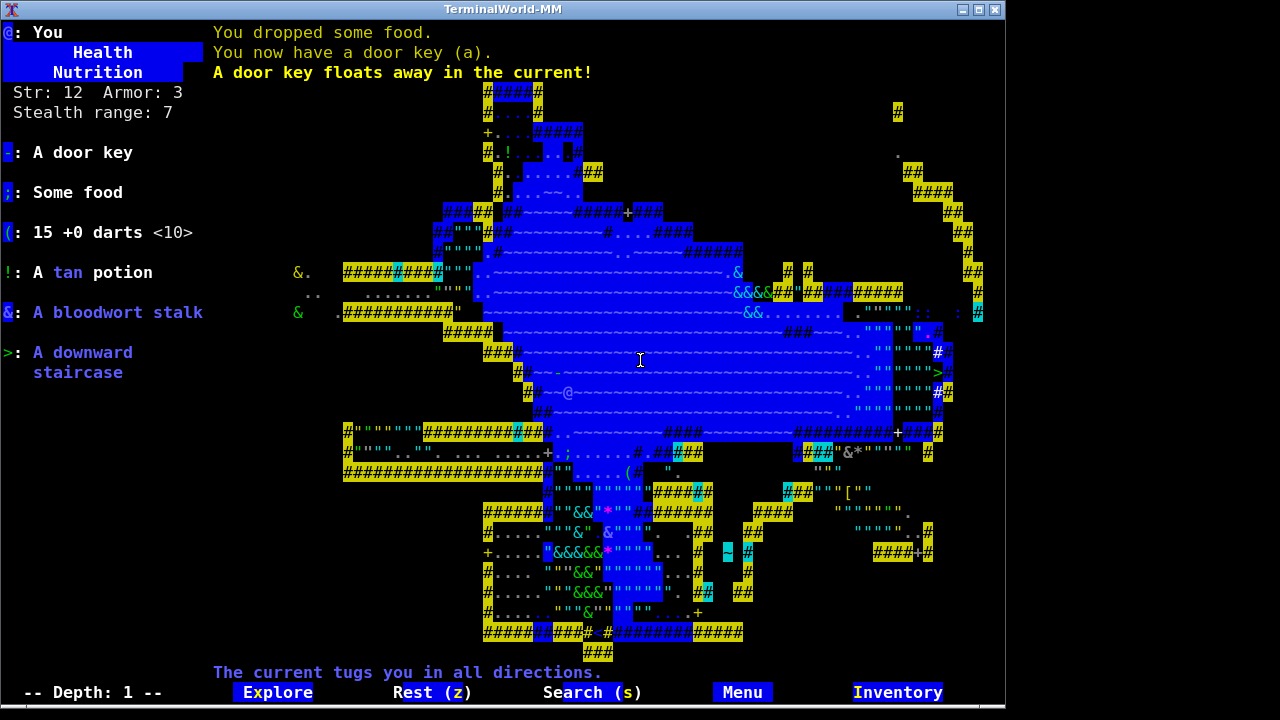}{Complete a single-life dungeon run by defeating a dragon and ascending safely with the Amulet.}\hfill
\galcard{Games}{BSD atc}{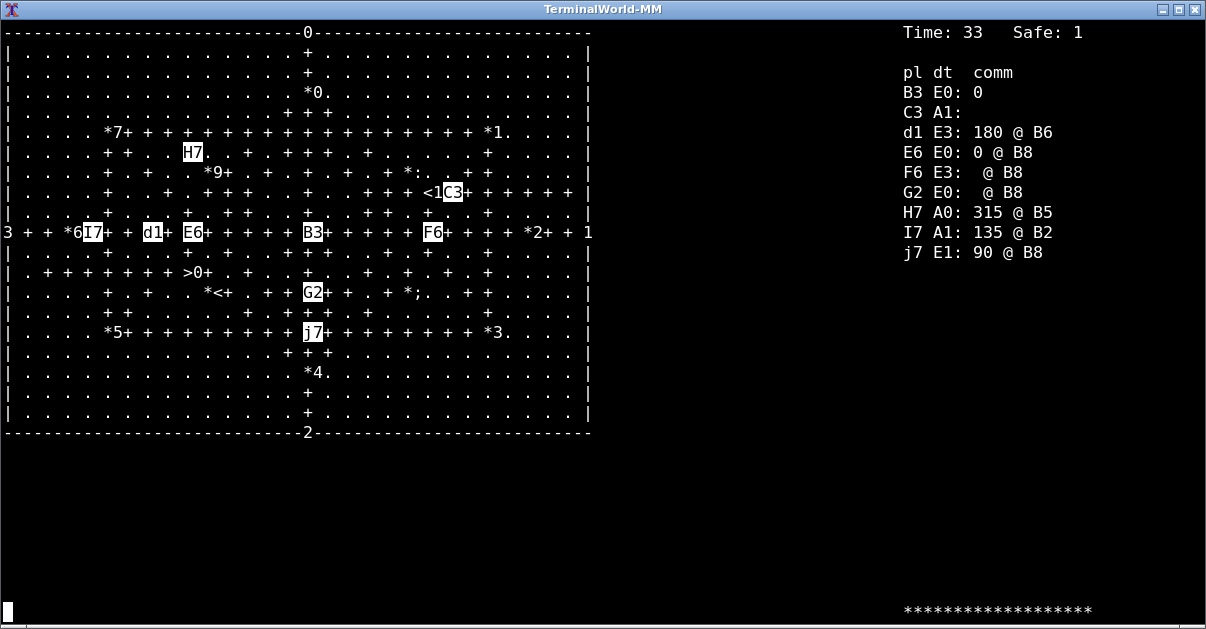}{Route jets and prop planes across altitude layers and beacons while avoiding 3D collisions.}\hfill
\galcard{Games}{Codle}{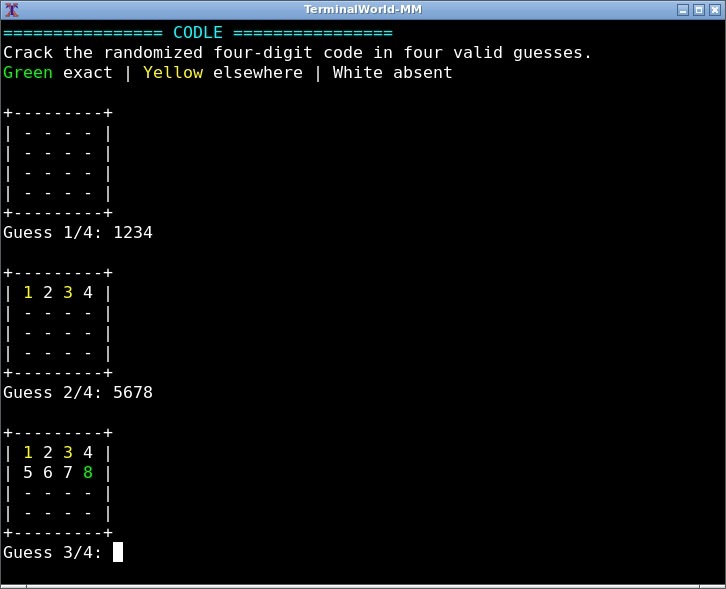}{Deduce a hidden four-digit code in four turns from color-coded digit and position feedback.}\\[3pt]
\galcard{Games}{Hangman}{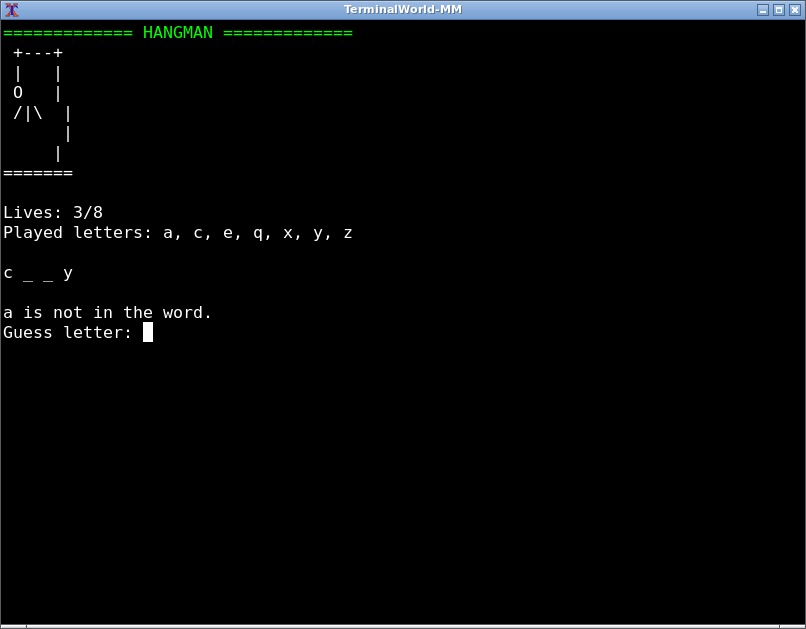}{Infer the secret word from revealed letters and ASCII gallows state before lives run out.}\hfill
\galcard{Games}{Maze Escape}{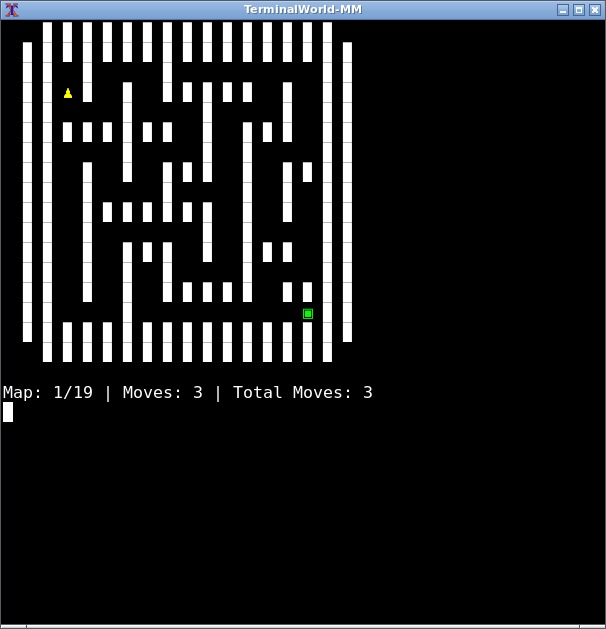}{Steer the player cursor through walled 2D corridors to reach the exit target efficiently.}\hfill
\galcard{Games}{RPS}{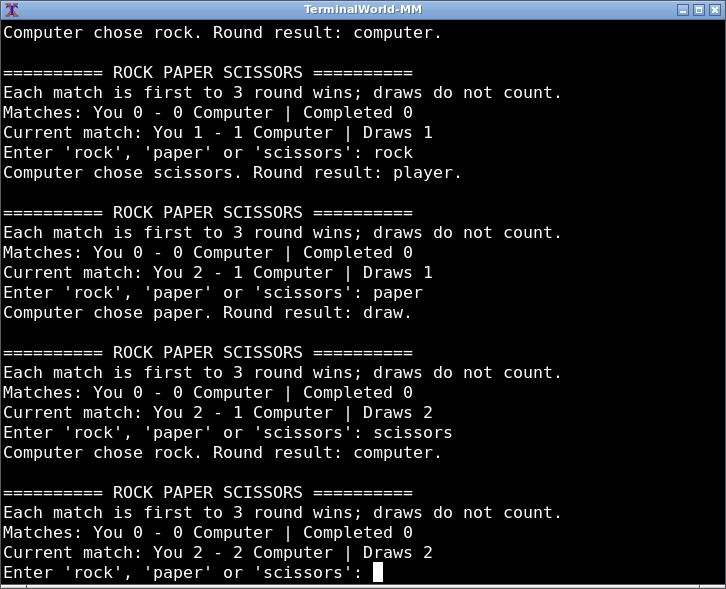}{Play multi-round Rock--Paper--Scissors matches tracking round outcomes and live scoreboards.}\hfill
\galcard{Games}{Slot Machine}{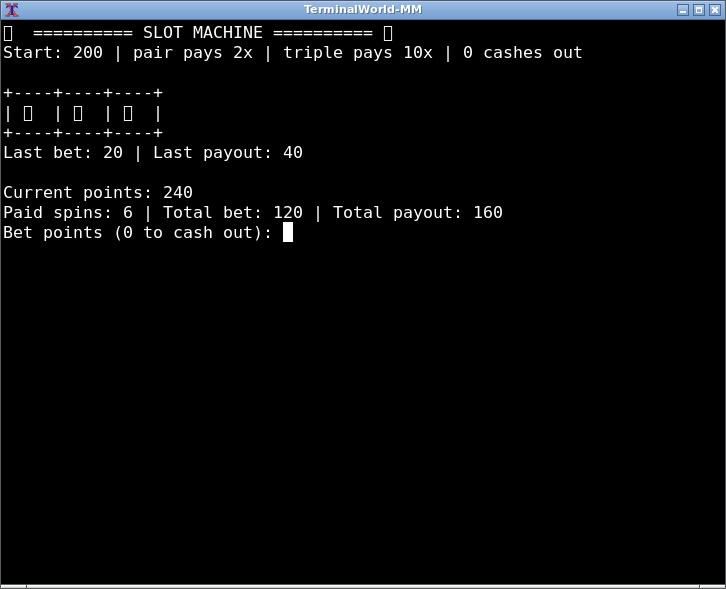}{Manage bankroll and bet sizing across three-reel symbol spins using the displayed payout rules.}\\[3pt]
\galcard{Games}{Snake}{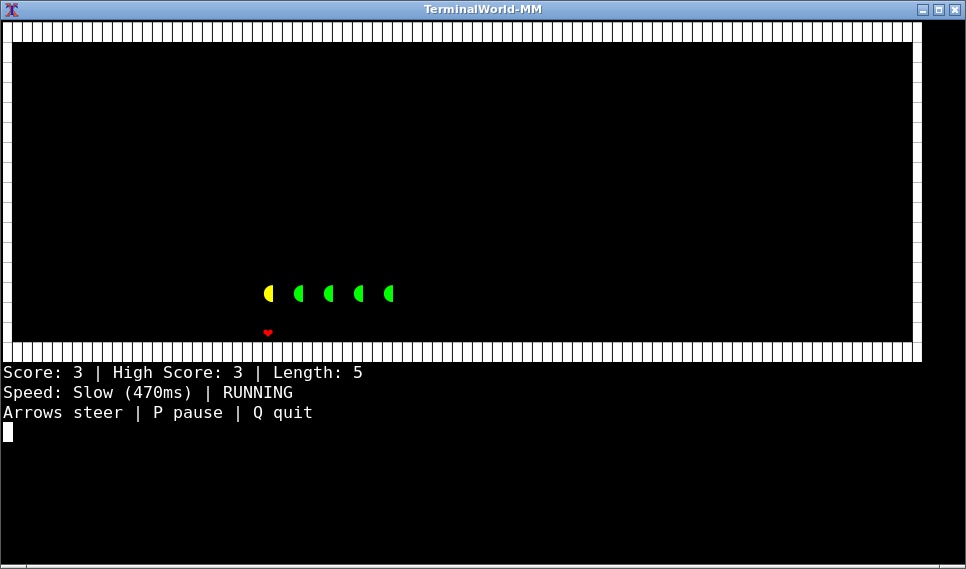}{Steer a moving snake across the bordered grid in real time to collect food without hitting walls.}\hfill
\galcard{Games}{Tetris}{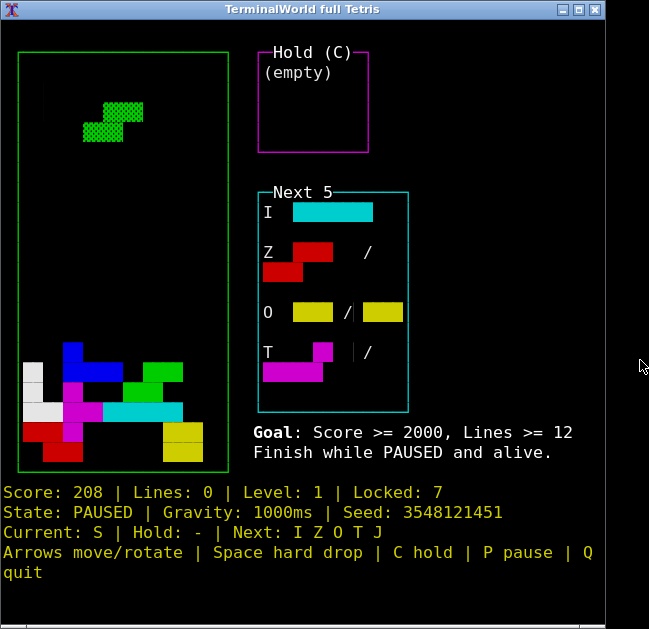}{Rotate and drop falling tetrominoes using the next-piece preview to reach the target score.}\hfill
\galcard{Games}{Text Adv.}{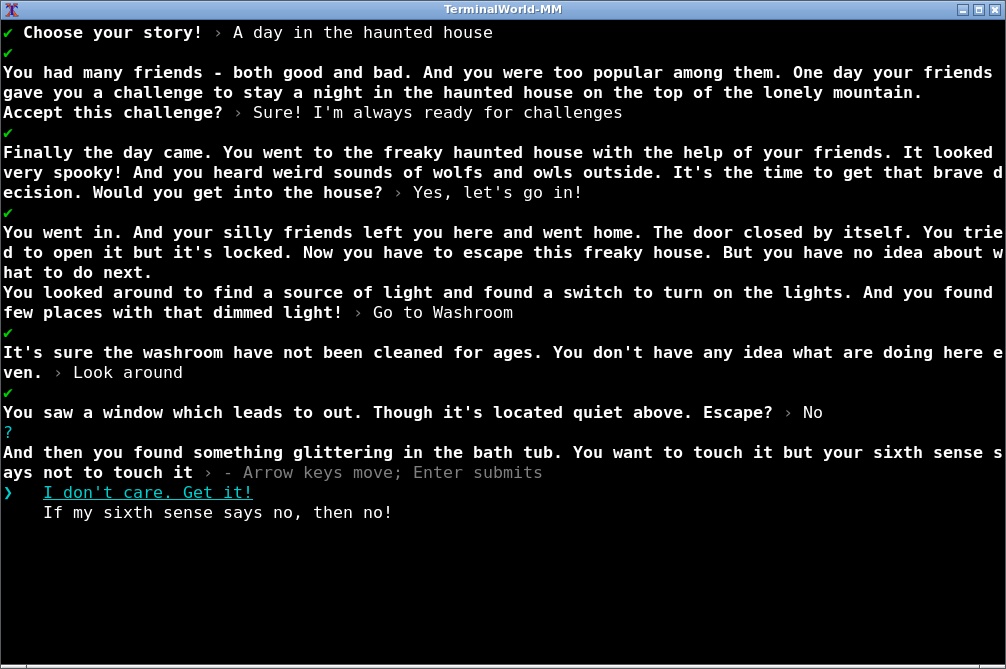}{Explore styled interactive-fiction scenes, gather inventory clues, and select valid story actions.}\hfill
\galcard{Games}{Tic-Tac-Toe}{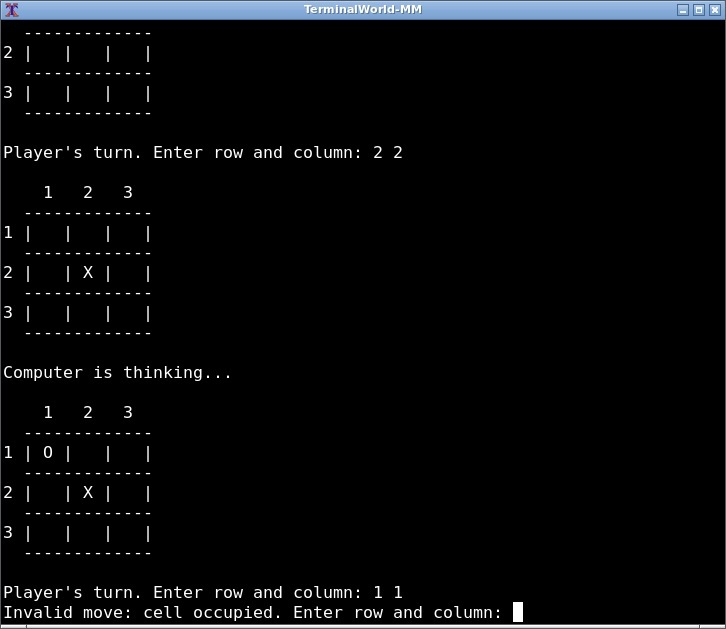}{Place marks on the $3 \times 3$ board to hold an optimal draw against a minimax AI opponent.}\\[3pt]
\galcard{Games}{Typing Speed}{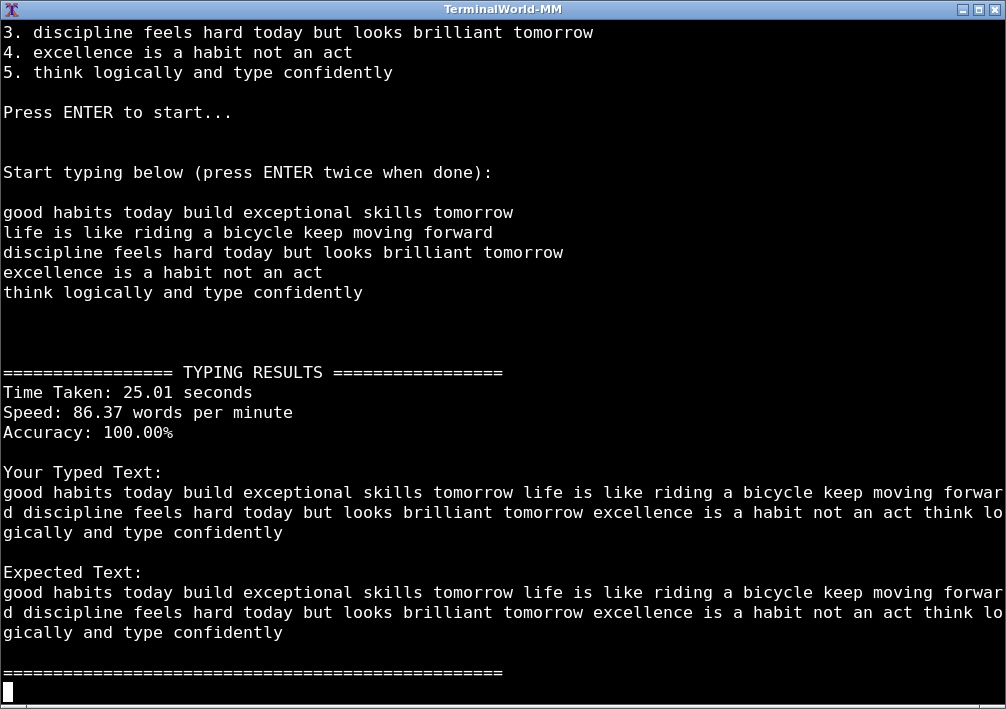}{Transcribe five target sentences accurately at high speed to meet the WPM and accuracy goals.}\hfill
\galcard{Games}{Wordle}{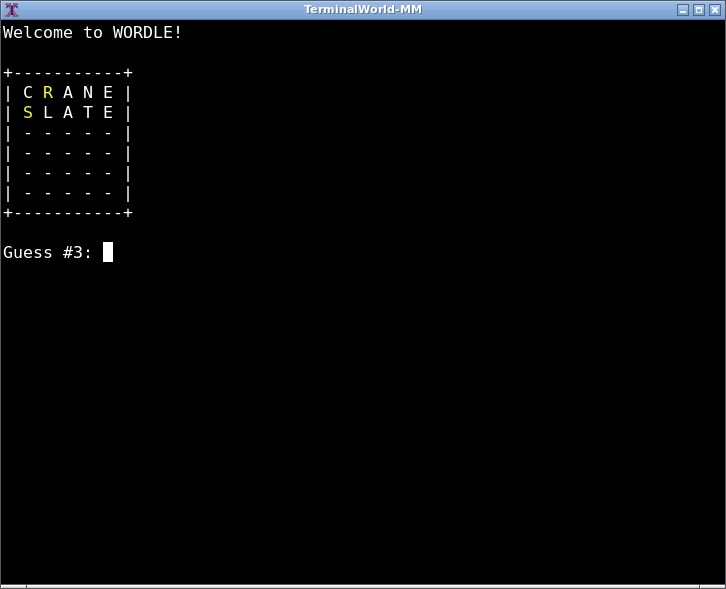}{Solve a six-try five-letter word puzzle from color-coded tile feedback and keyboard status.}\hfill
\galcard{Graphic Design}{Durdraw}{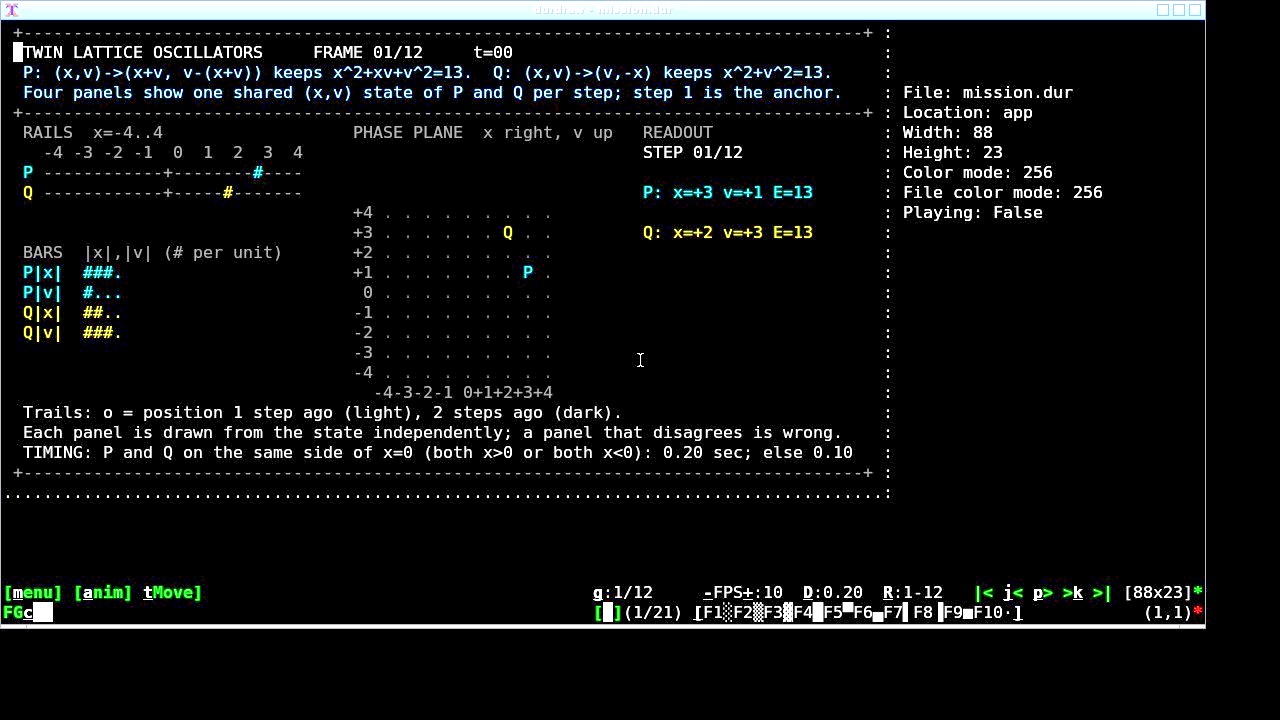}{Edit multi-frame ANSI oscillator panels to satisfy phase and bar-height consistency rules.}\hfill
\galcard{Graphic Design}{Durdraw}{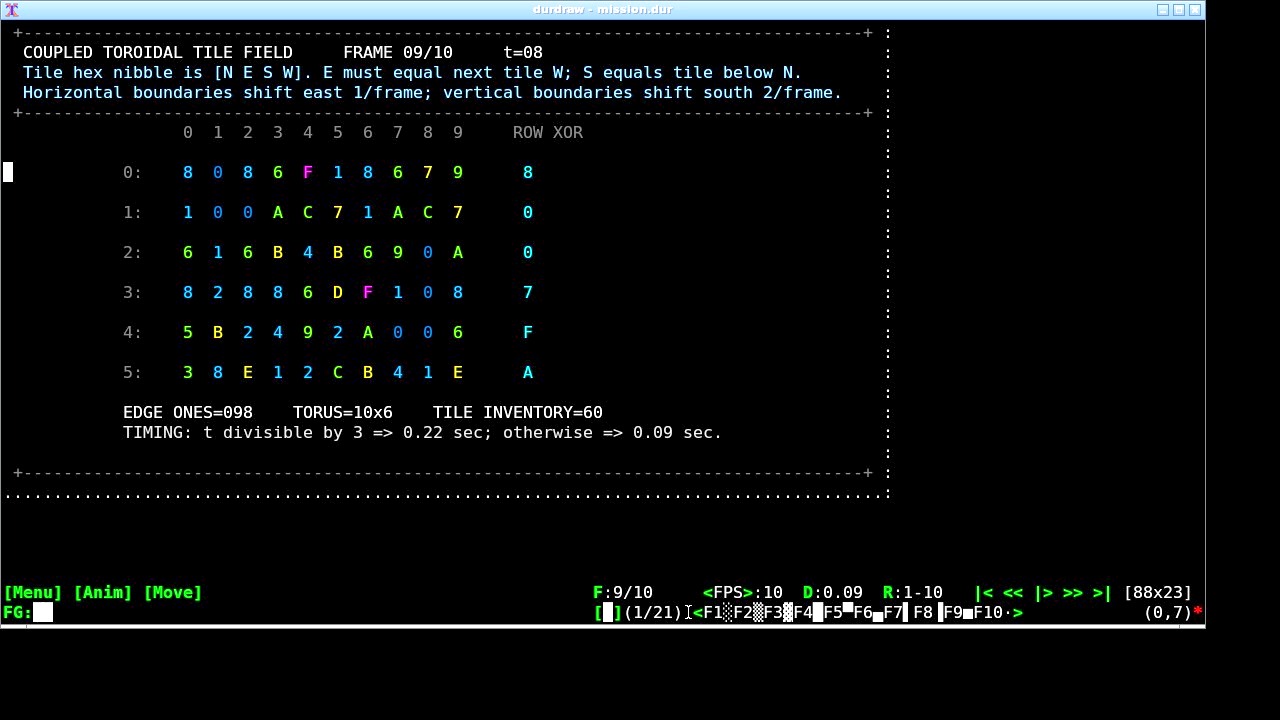}{Author a 10-frame coupled torus tiling animation matching boundary-shift and tile rules.}
\caption{\textbf{Qualitative task examples (Part 1: \textit{Games} and \textit{Graphic Design}).} All 16 game applications (18 examples) and multi-frame ANSI animation editing.}
\label{fig:gallery-part1}
\end{center}

%% file: figures/supp-c-gallery.tex
\begin{figure*}[!p]
\centering
\galcard{Graphic Design}{Durdraw}{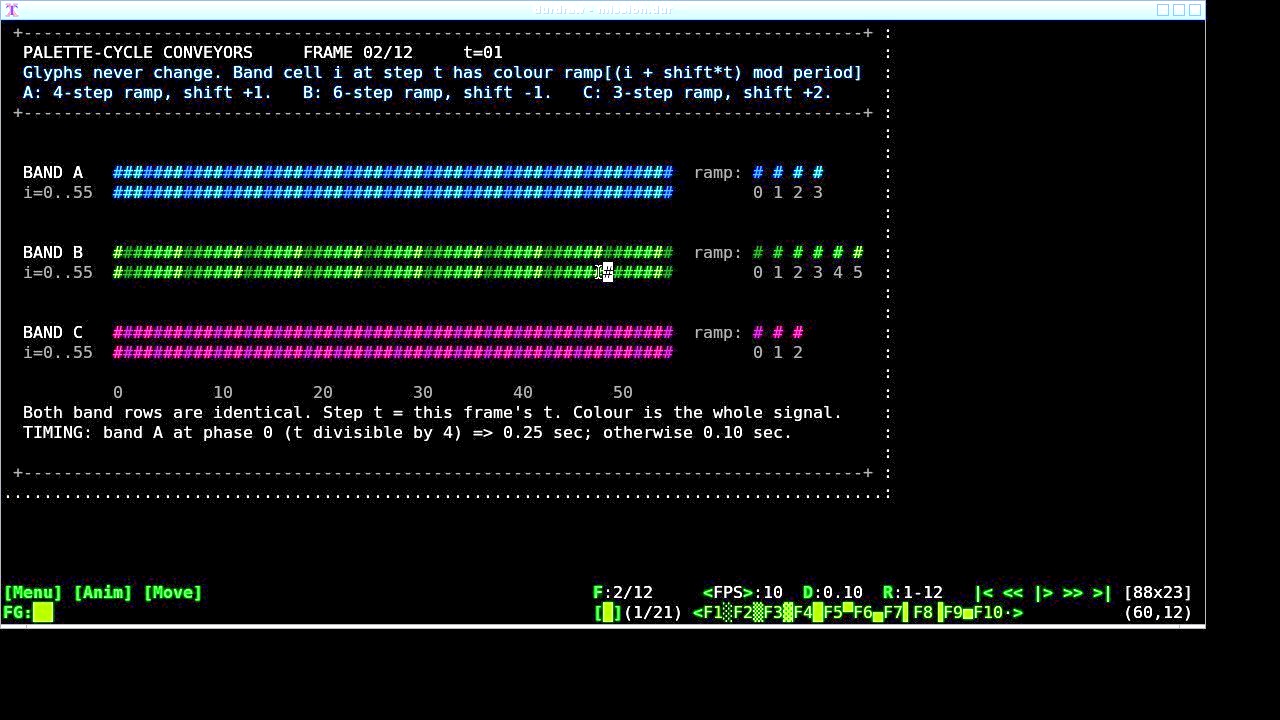}{Track and repair palette-cycle color ramps across animation bands and frame delays.}\hfill
\galcard{Graphic Design}{Durdraw}{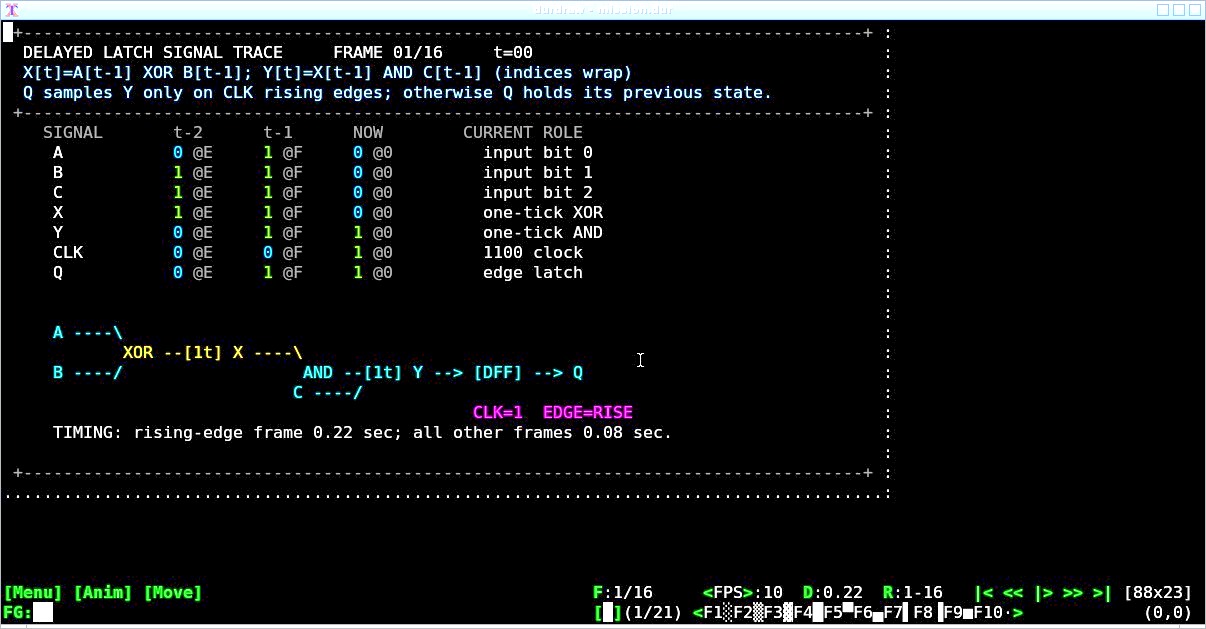}{Animate a 16-frame delayed-latch logic waveform matching XOR, AND, and clock-edge rules.}\hfill
\galcard{Graphic Design}{Textual Paint}{pool/c04_paint_circuit.jpg}{Repair a damaged six-panel circuit diagram by deducing missing traces from gate rules.}\hfill
\galcard{Graphic Design}{Textual Paint}{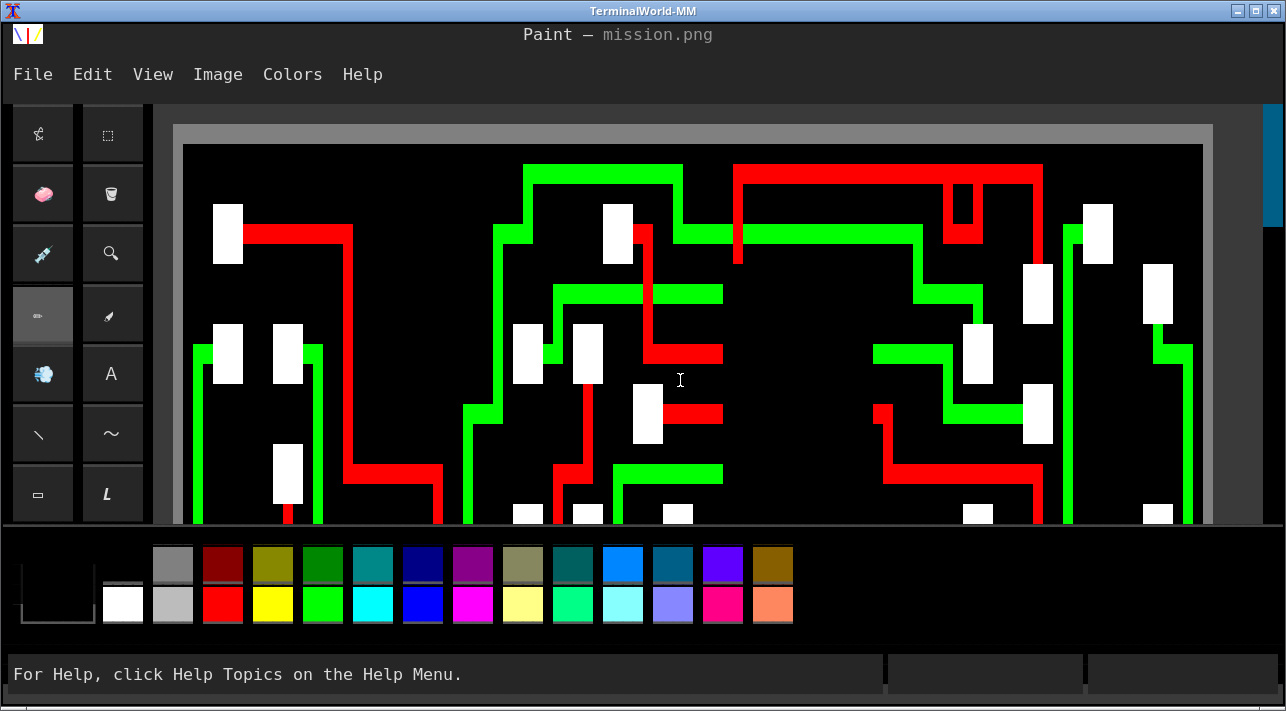}{Reconstruct wiped two-layer PCB copper traces and magenta vias under strict routing rules.}\\[4pt]
\galcard{Graphic Design}{Textual Paint}{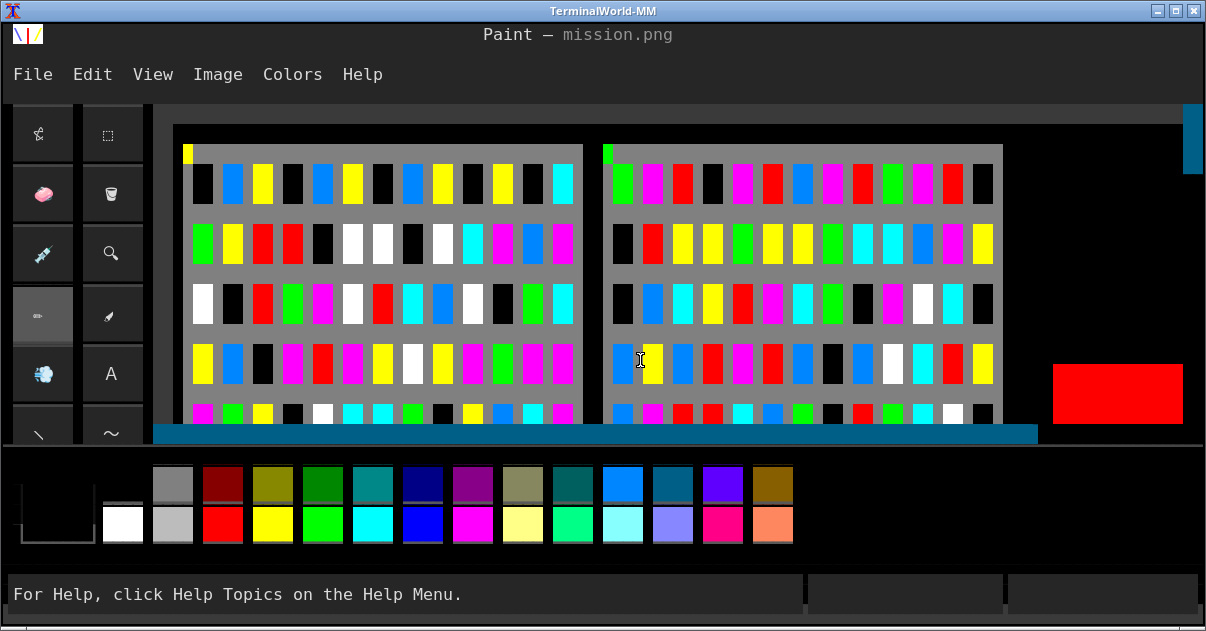}{Recover missing cells in a four-panel modular heatmap atlas using cross-panel parity rules.}\hfill
\galcard{Graphic Design}{Textual Paint}{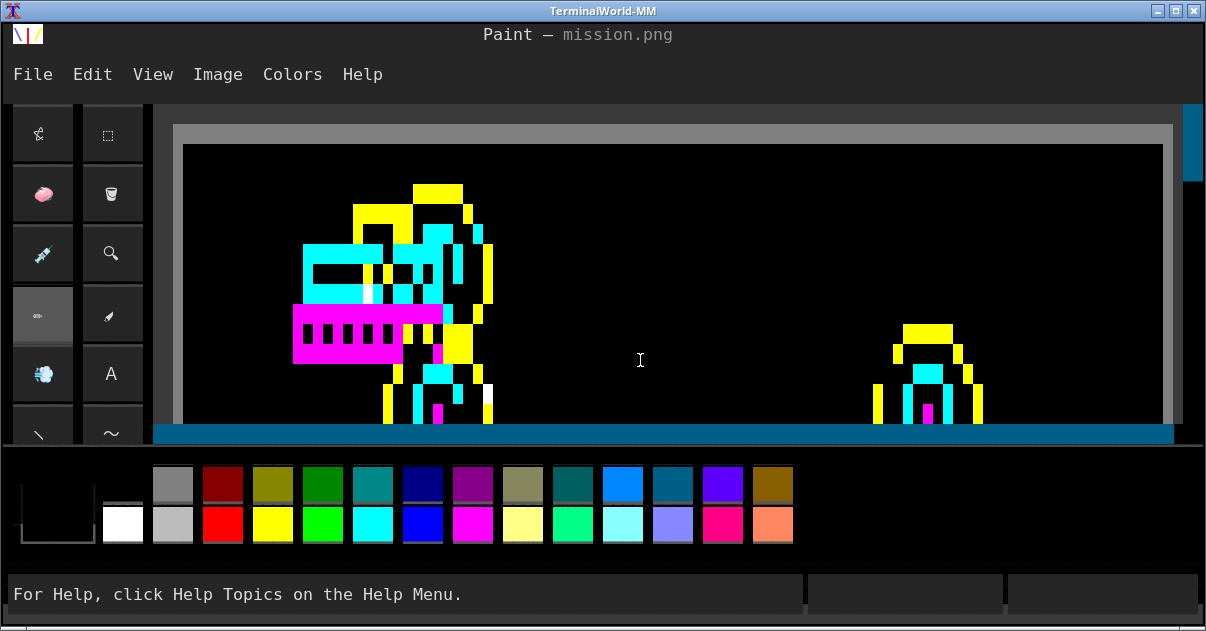}{Complete occluded pixel shapes behind a foreground mask using palette and symmetry cues.}\hfill
\galcard{3D Modeling}{PyVista TUI}{pool/c08_pyvista_course.jpg}{Inspect a 3D obstacle course and five trajectories in Sixel to find the collision-free path.}\hfill
\galcard{3D Modeling}{PyVista TUI}{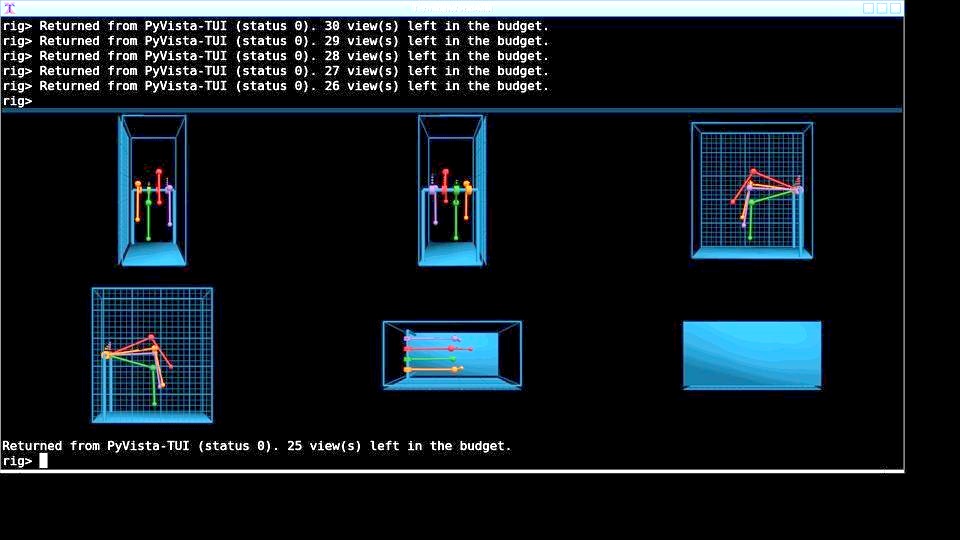}{Inspect a six-view Sixel 3D viewport of articulated linkages across viewing angles.}\\[4pt]
\galcard{3D Modeling}{PyVista TUI}{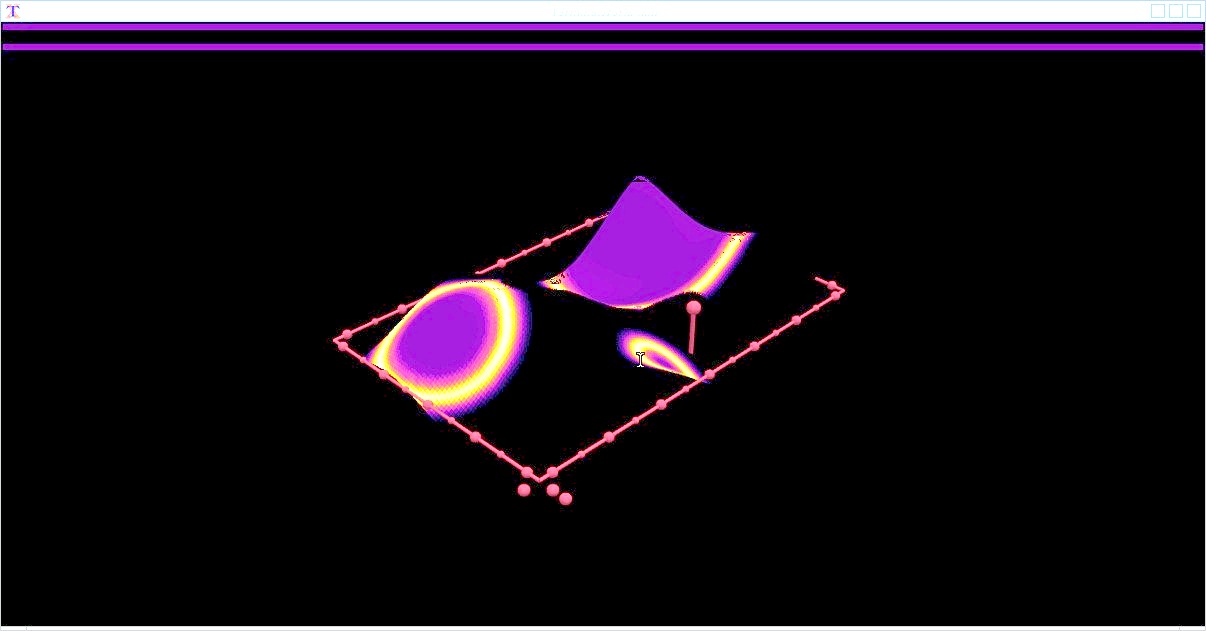}{Examine Sixel wave-amplitude snapshots on a 3D sheet to localize hidden sources and onset times.}\hfill
\galcard{3D Modeling}{PyVista TUI}{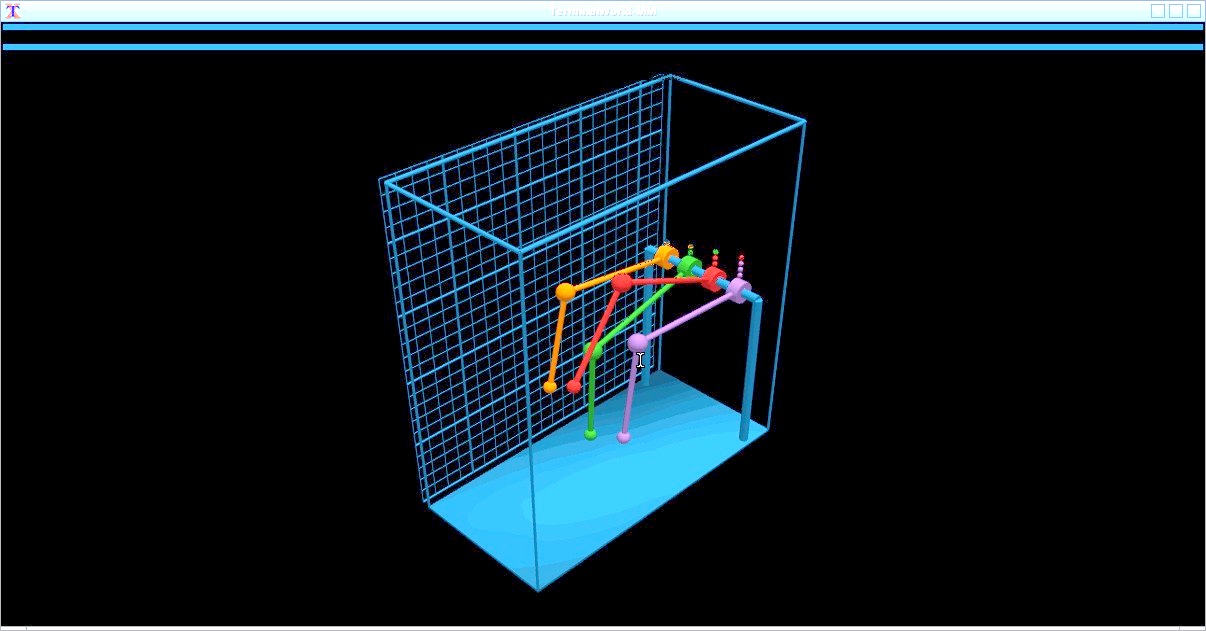}{Inspect four two-link robotic arms across eight poses to recover elbow states and the jammed joint.}\hfill
\galcard{3D Modeling}{vcad}{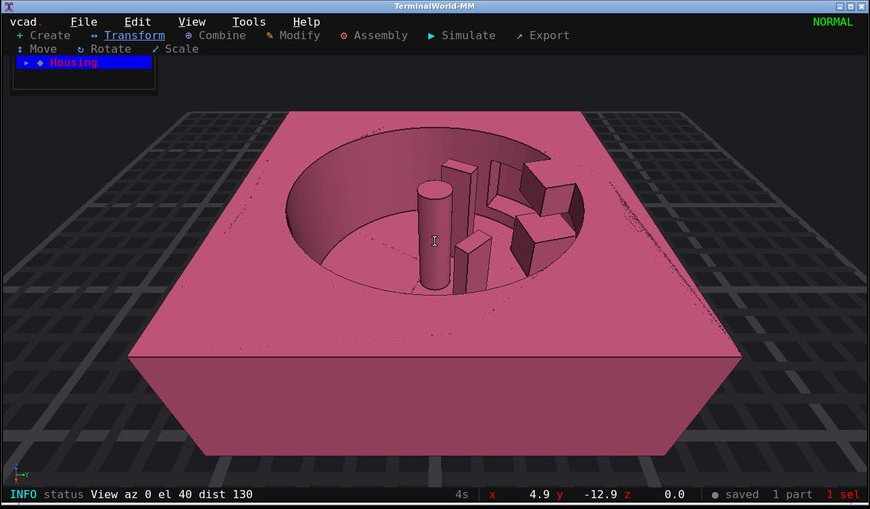}{Inspect an undocumented 3D CAD housing across section cuts and design a mating swing lever.}\hfill
\galcard{3D Modeling}{vcad}{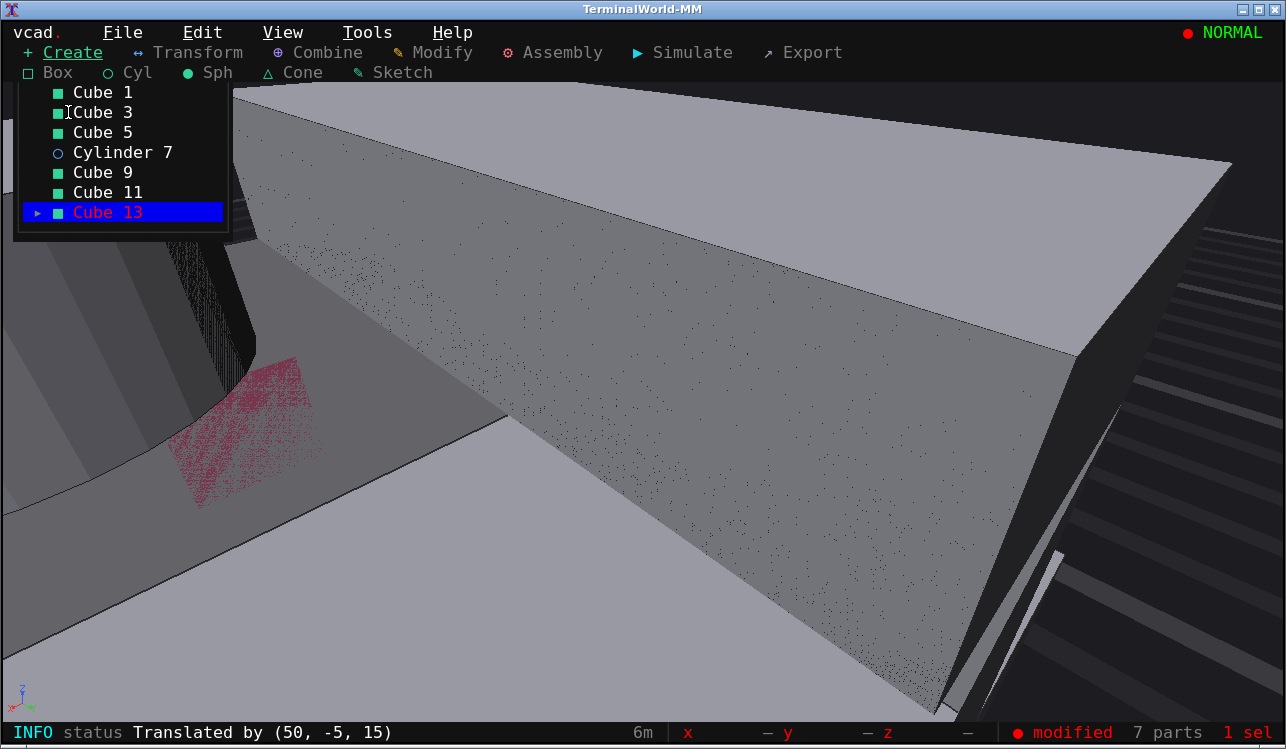}{Analyze a multi-part 3D CAD assembly in the Sixel viewport to infer Boolean build order.}\\[4pt]
\galcard{3D Modeling}{RatsCAD}{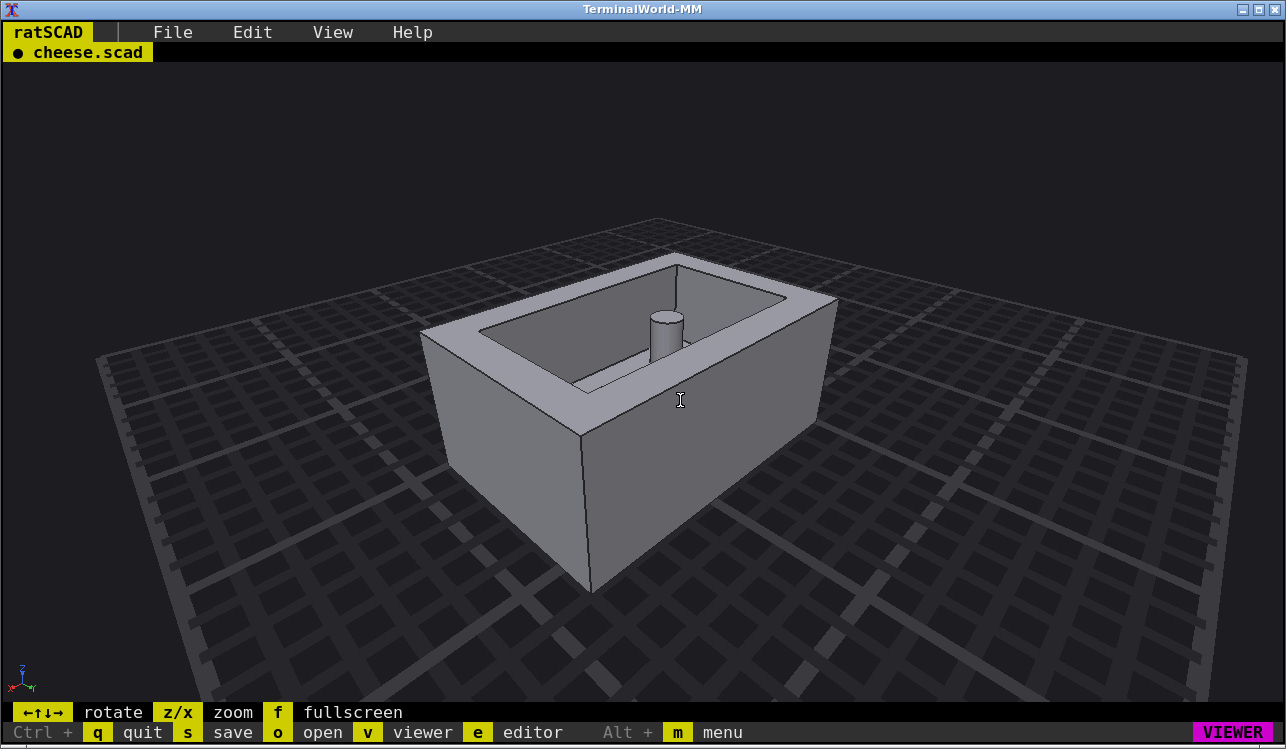}{Inspect internal pocket cross-sections and author an OpenSCAD plug with live Sixel preview.}\hfill
\galcard{3D Modeling}{tortuise}{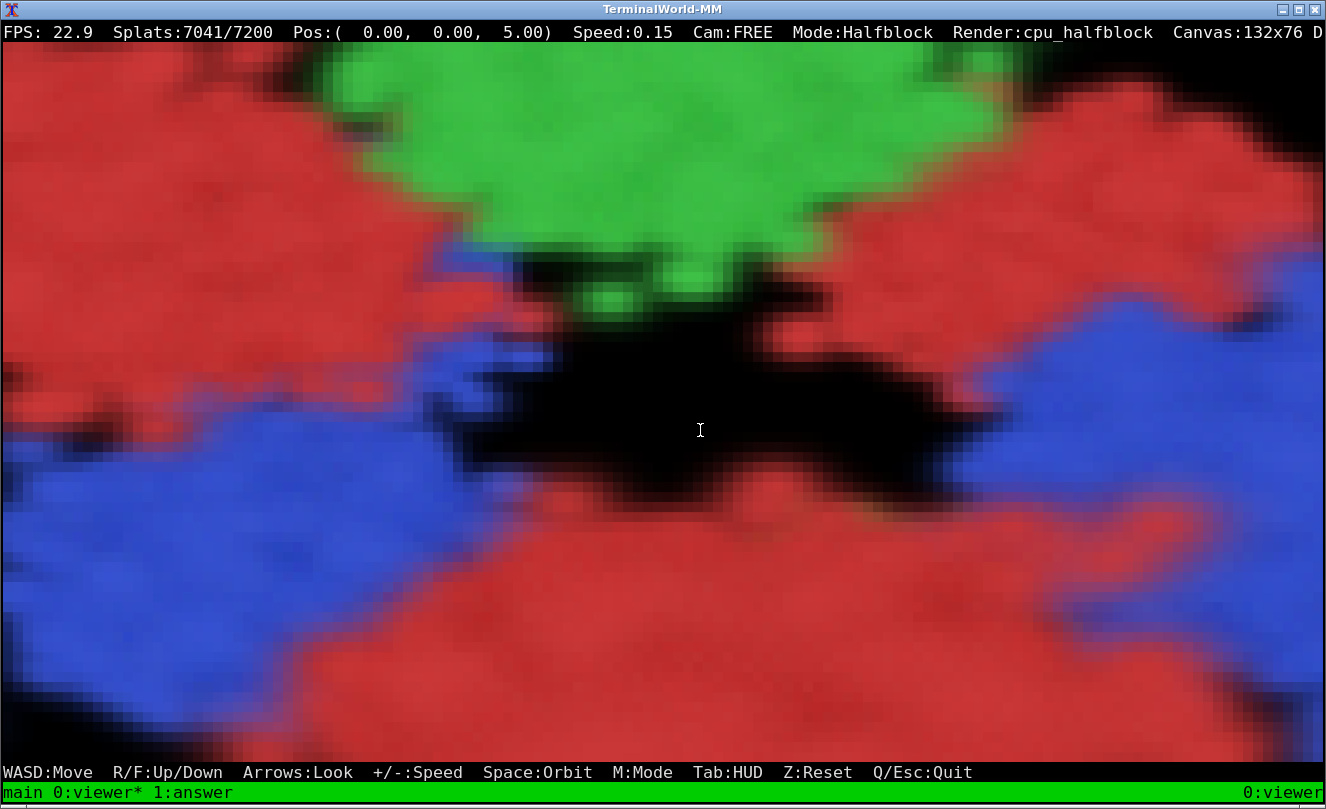}{Navigate a real-time 3D Gaussian-splatting scene in half-block colors to count 3D clusters.}\hfill
\galcard{Software Eng.}{ORCA}{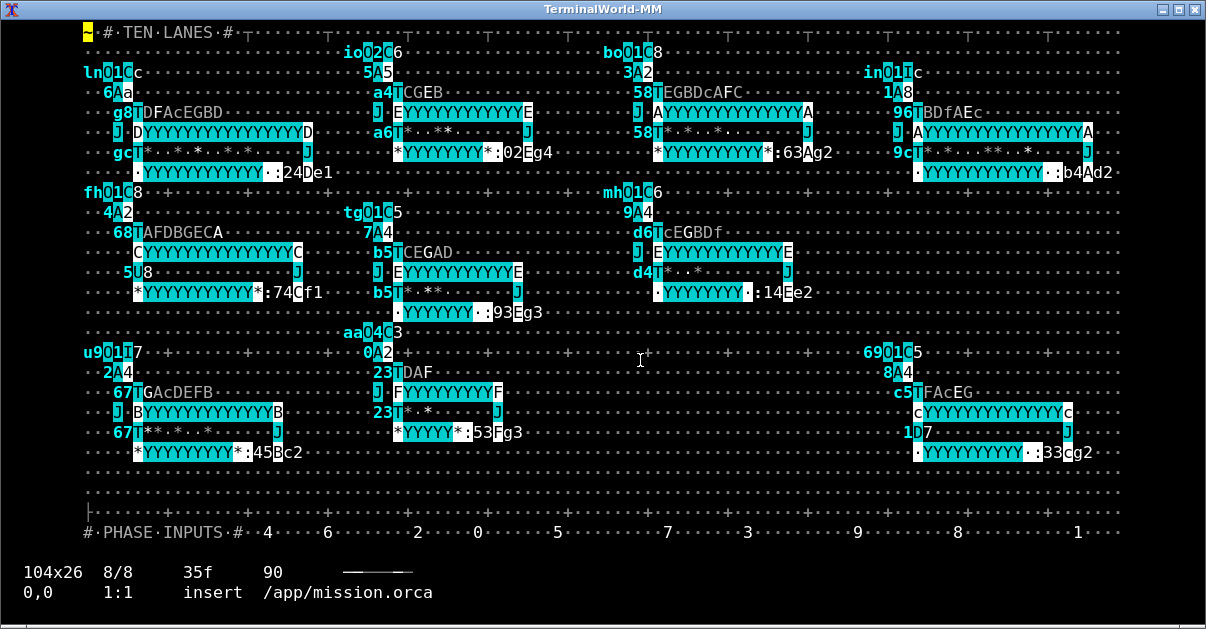}{Refactor a 10-lane 2D live-coding grid to emit identical note events within operator limits.}\hfill
\galcard{Software Eng.}{ORCA}{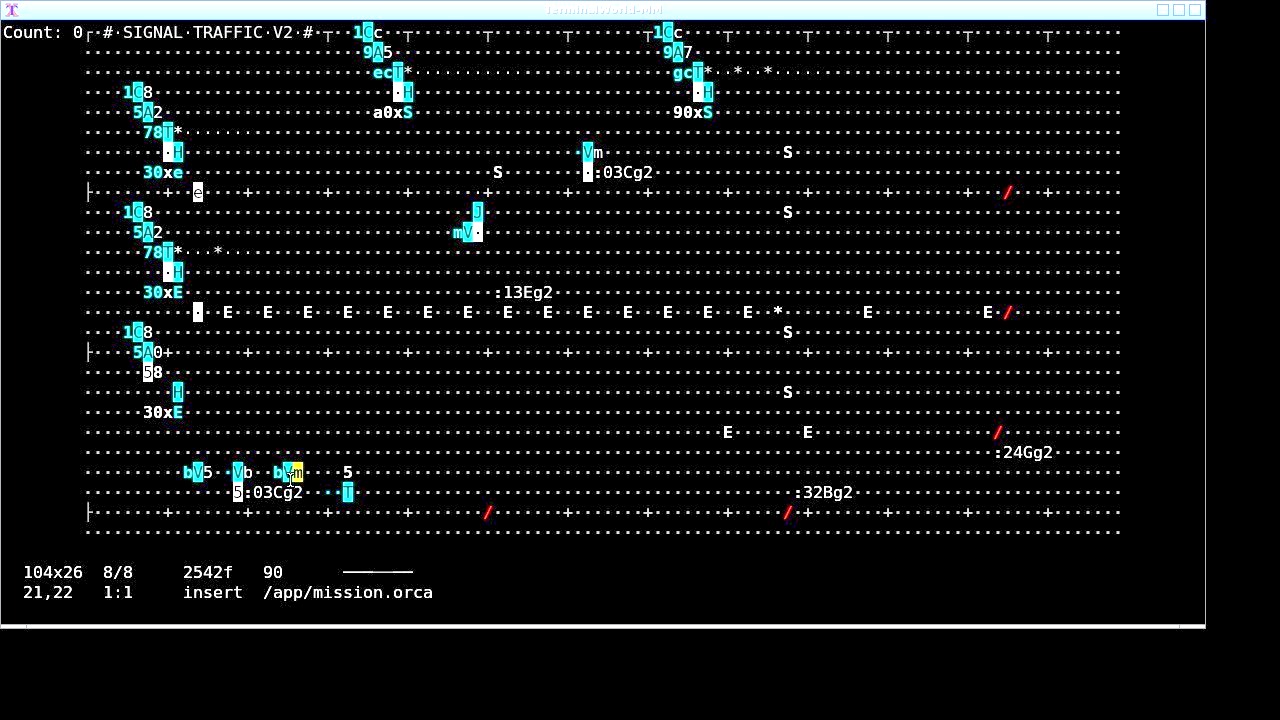}{Repair ticking signal operators on the 2D grid so multi-lane pulses route without collisions.}\\[4pt]
\galcard{Software Eng.}{Lazygit}{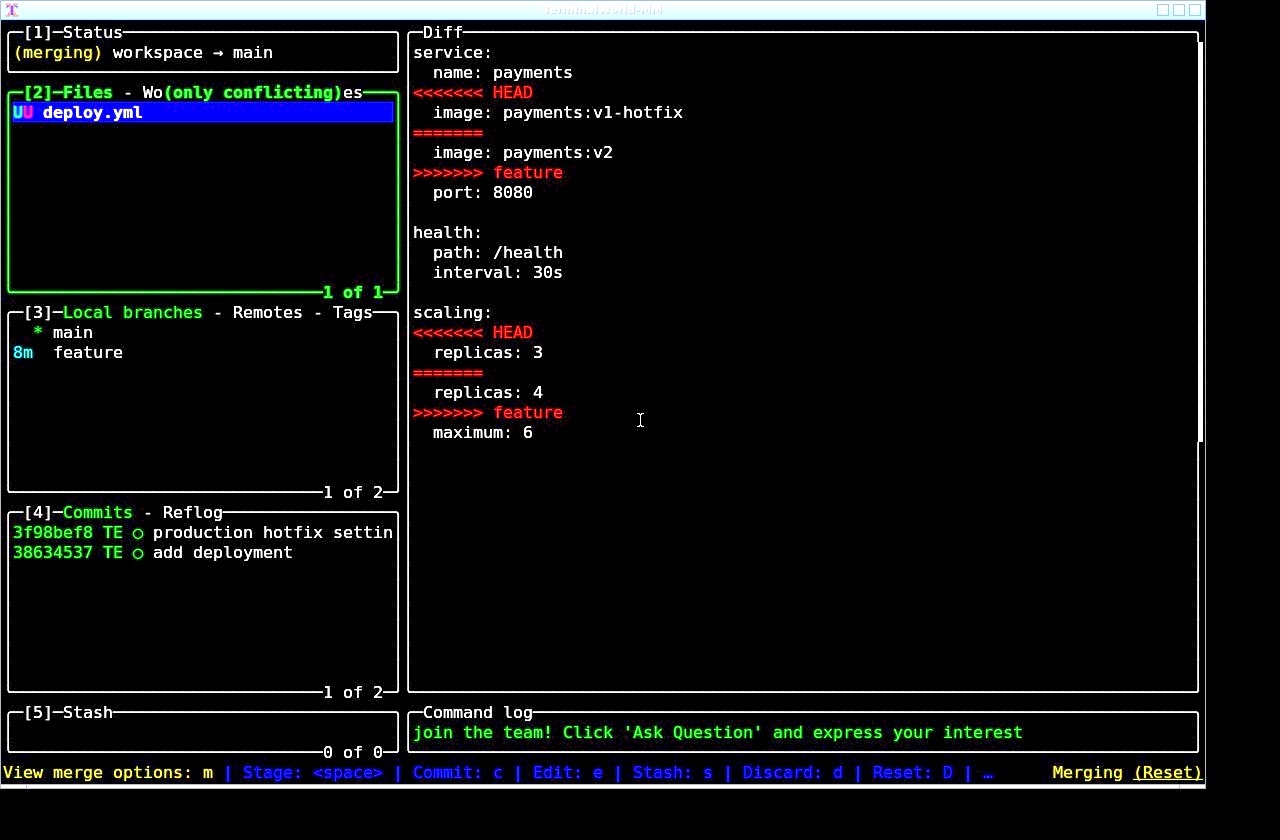}{Inspect colored merge diffs across panels, resolve conflicts, and stage only target hunks.}\hfill
\galcard{Software Eng.}{vim}{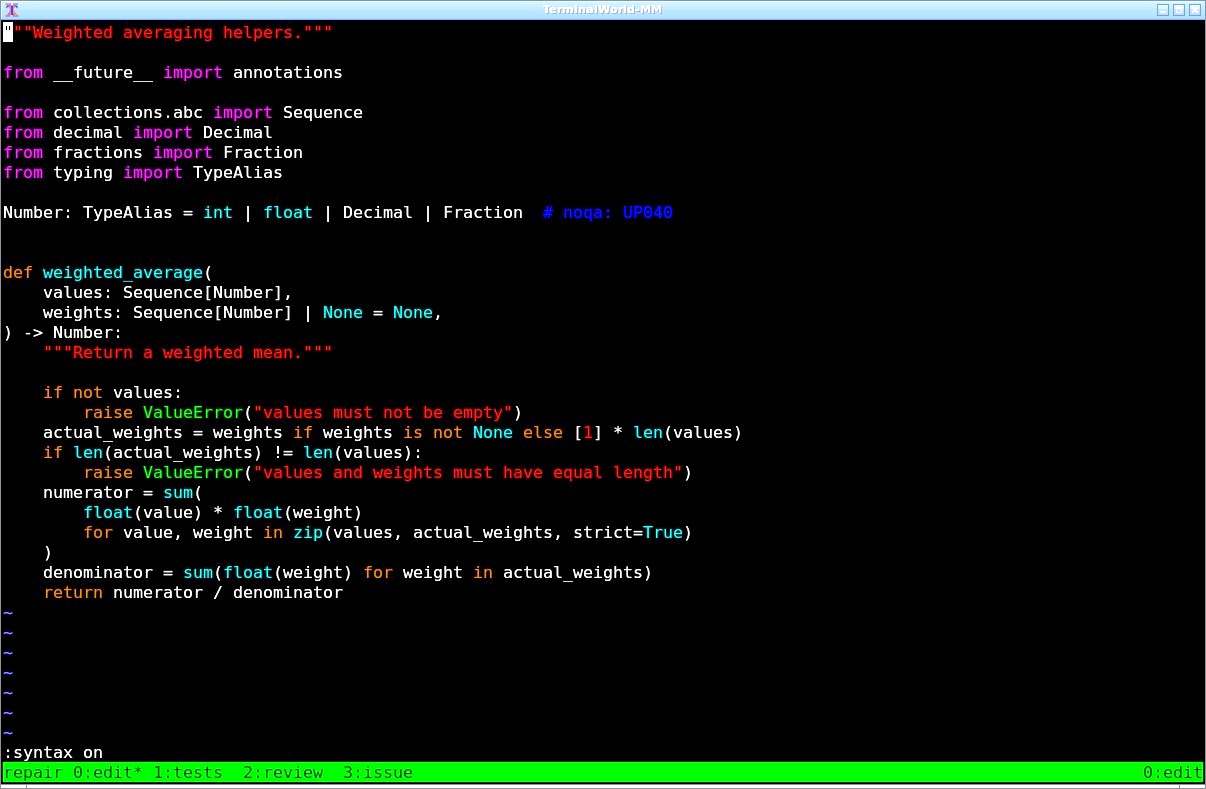}{Edit code and release notes across modal buffers while preserving concurrent edits cleanly.}\hfill
\galcard{Software Eng.}{CGDB}{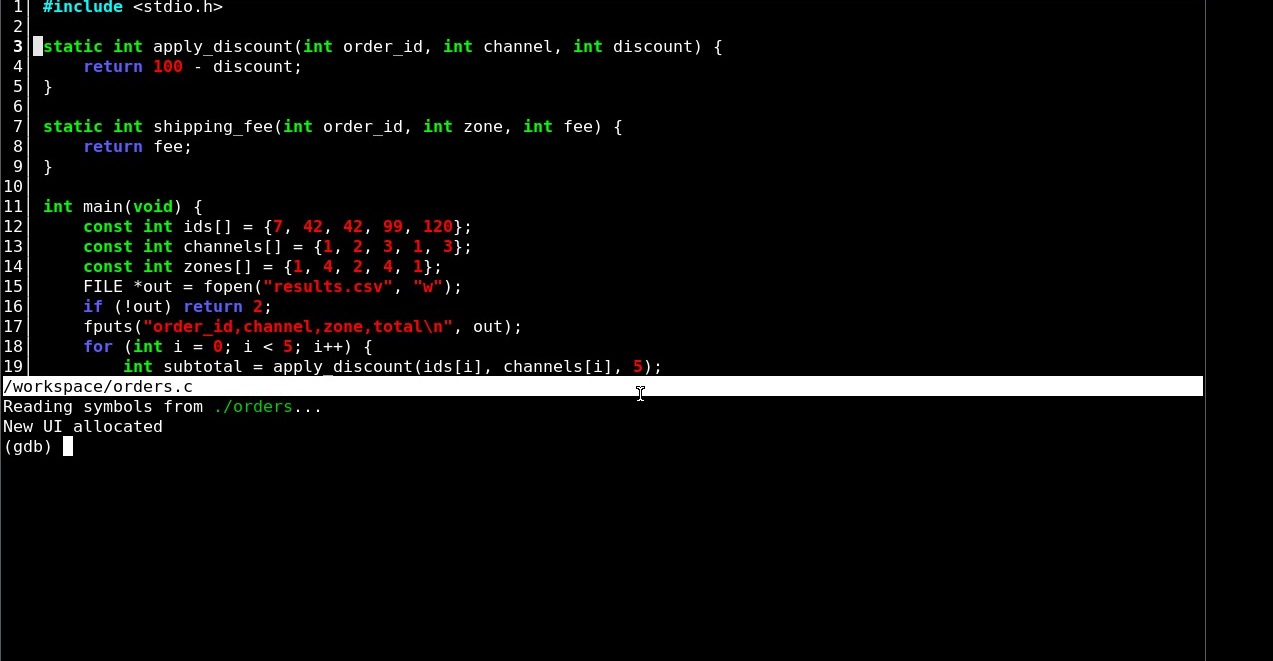}{Step through syntax-colored C source and GDB panes to diagnose and fix a conditional bug.}\hfill
\galcard{Software Eng.}{Tig}{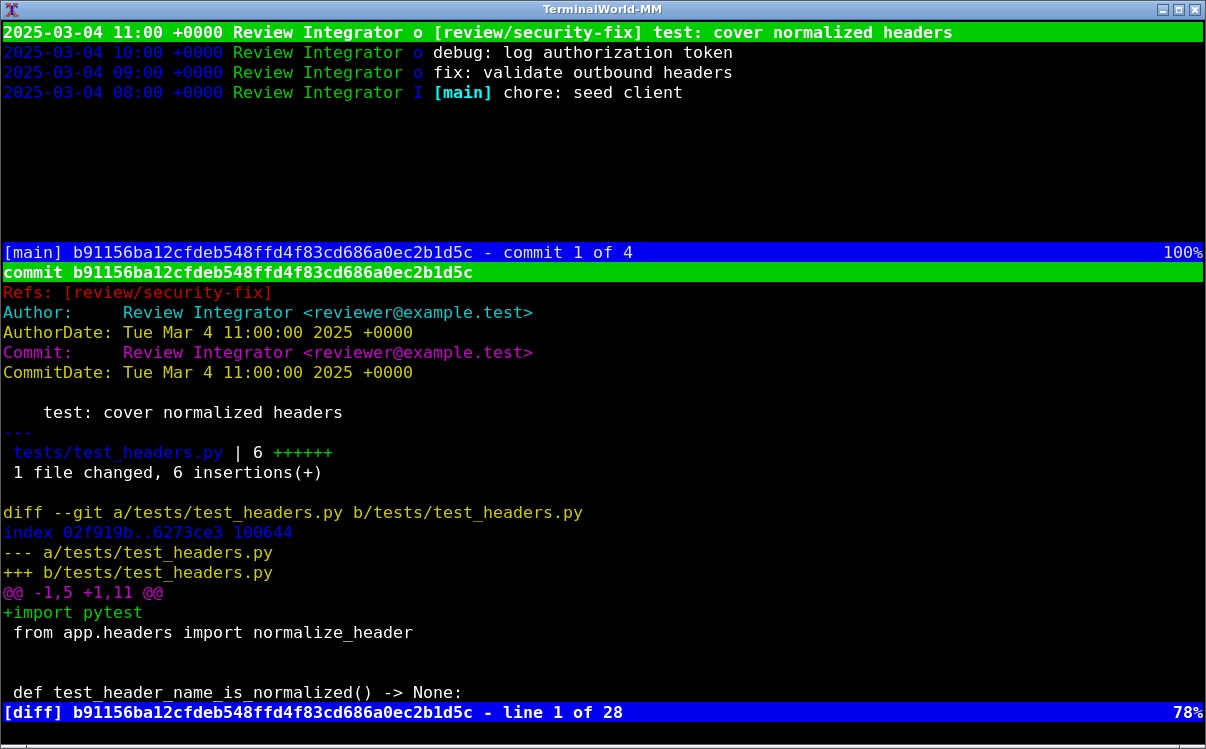}{Browse split commit graphs and colored patch diffs to review regressions and cherry-pick commits.}
\caption{\textbf{Qualitative task examples (Part 2: \textit{Graphic Design}, \textit{3D Modeling}, and \textit{Software Engineering}).} Pixel editing, ANSI logic animation, Sixel 3D viewports, CAD, Gaussian splatting, live coding, and developer tools.}
\label{fig:gallery-part2}
\end{figure*}

\begin{figure*}[!p]
\centering
\galcard{System Admin.}{k9s}{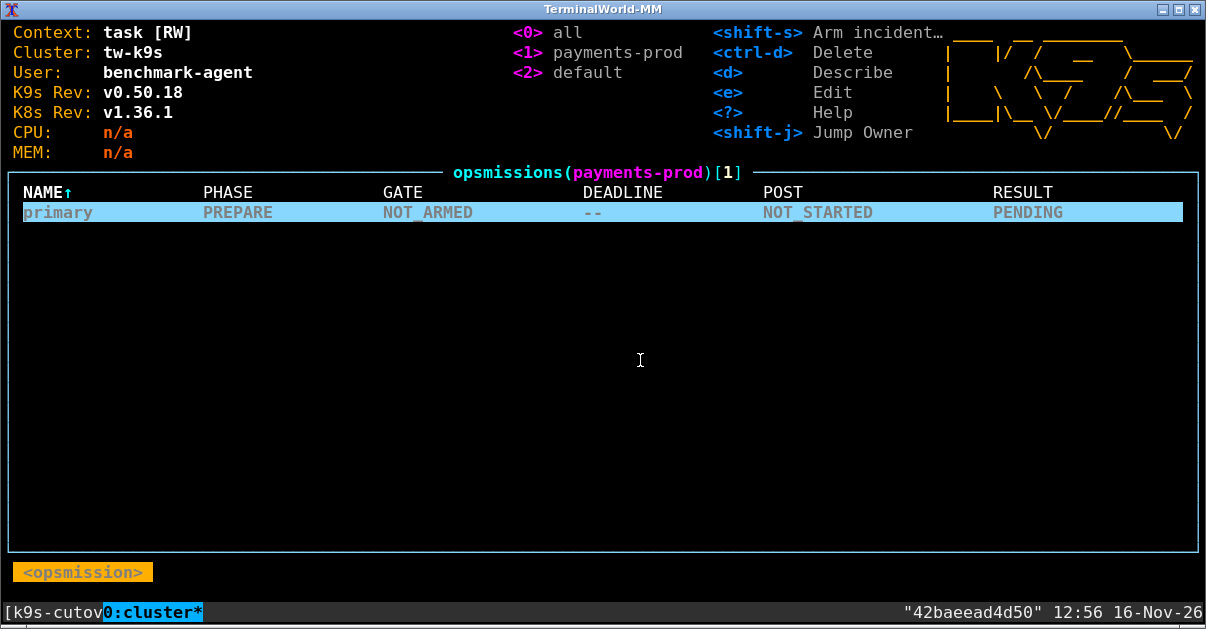}{Monitor a live Kubernetes namespace during an asynchronous canary cutover without SLO breaks.}\hfill
\galcard{System Admin.}{GoAccess}{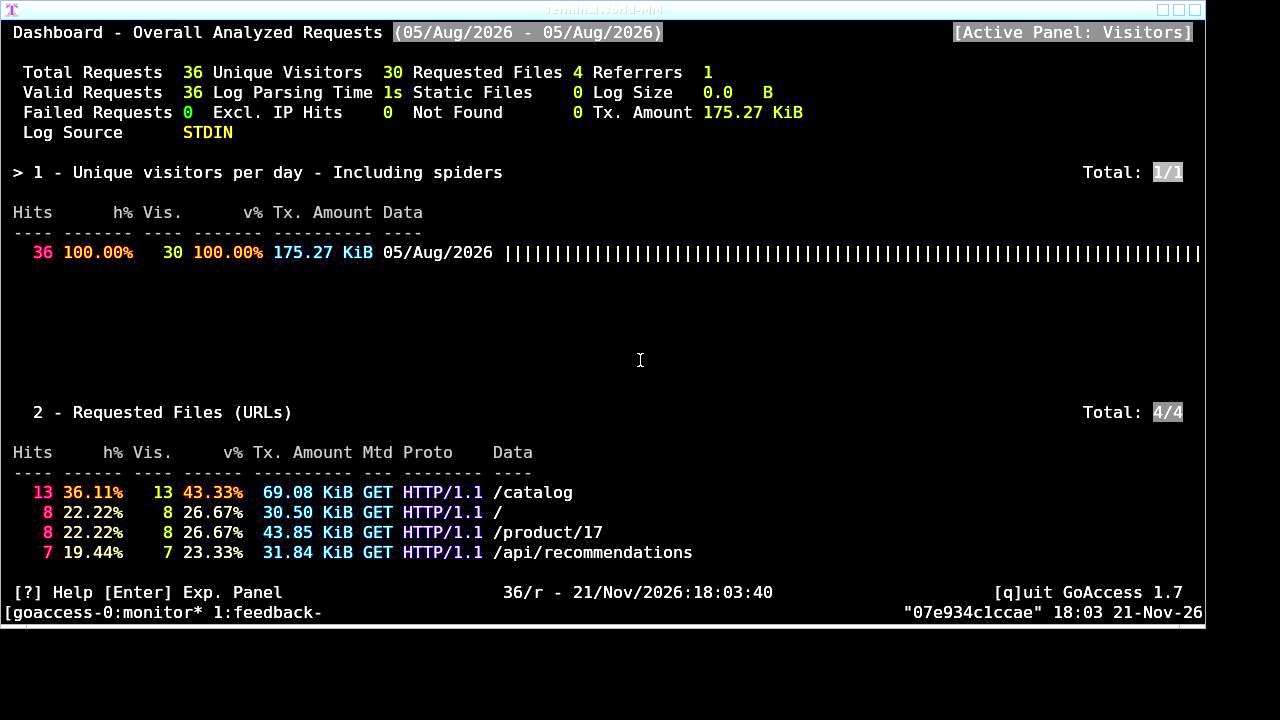}{Inspect real-time web traffic and host panels to triage suspicious scraping and attack bursts.}\hfill
\galcard{System Admin.}{Termshark}{pool/c15_termshark_pcap.jpg}{Trace a retried shop order from raw TCP payloads across packet, protocol, and hex panes.}\hfill
\galcard{System Admin.}{Termshark}{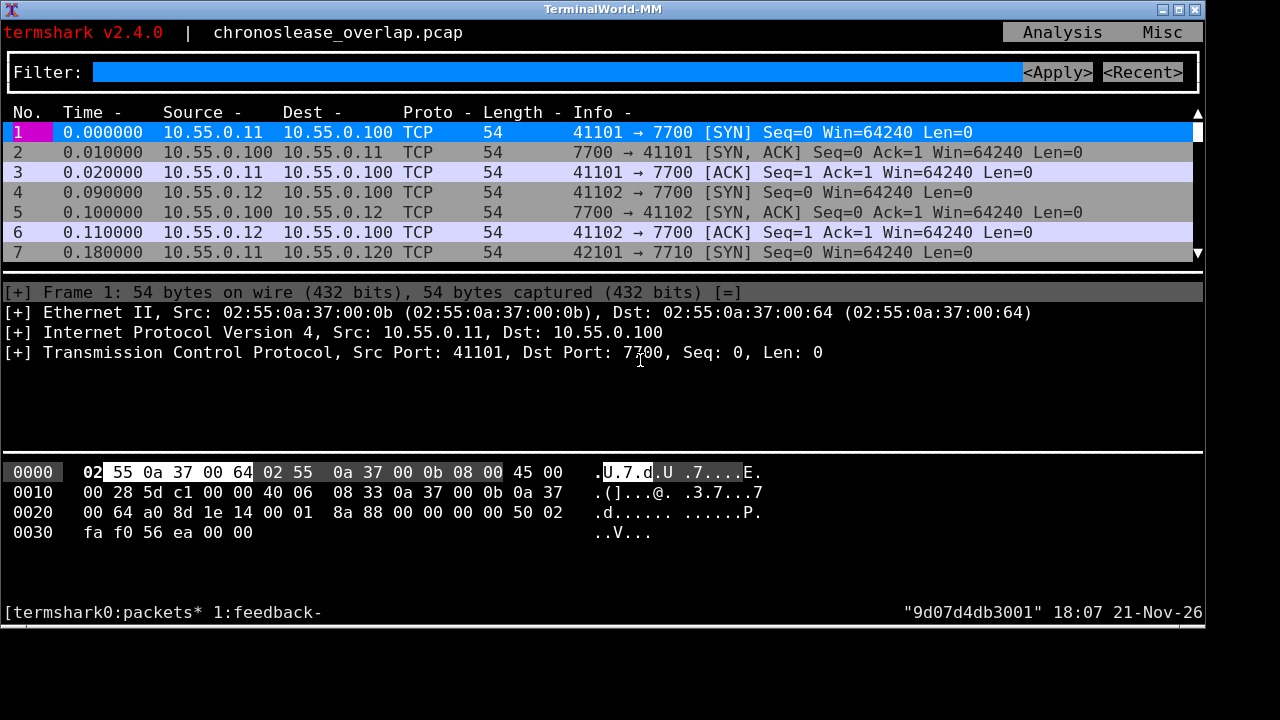}{Audit TCP packet lists, protocol trees, and hex payloads to detect clock-skew lease overlaps.}\\[4pt]
\galcard{System Admin.}{Sampler}{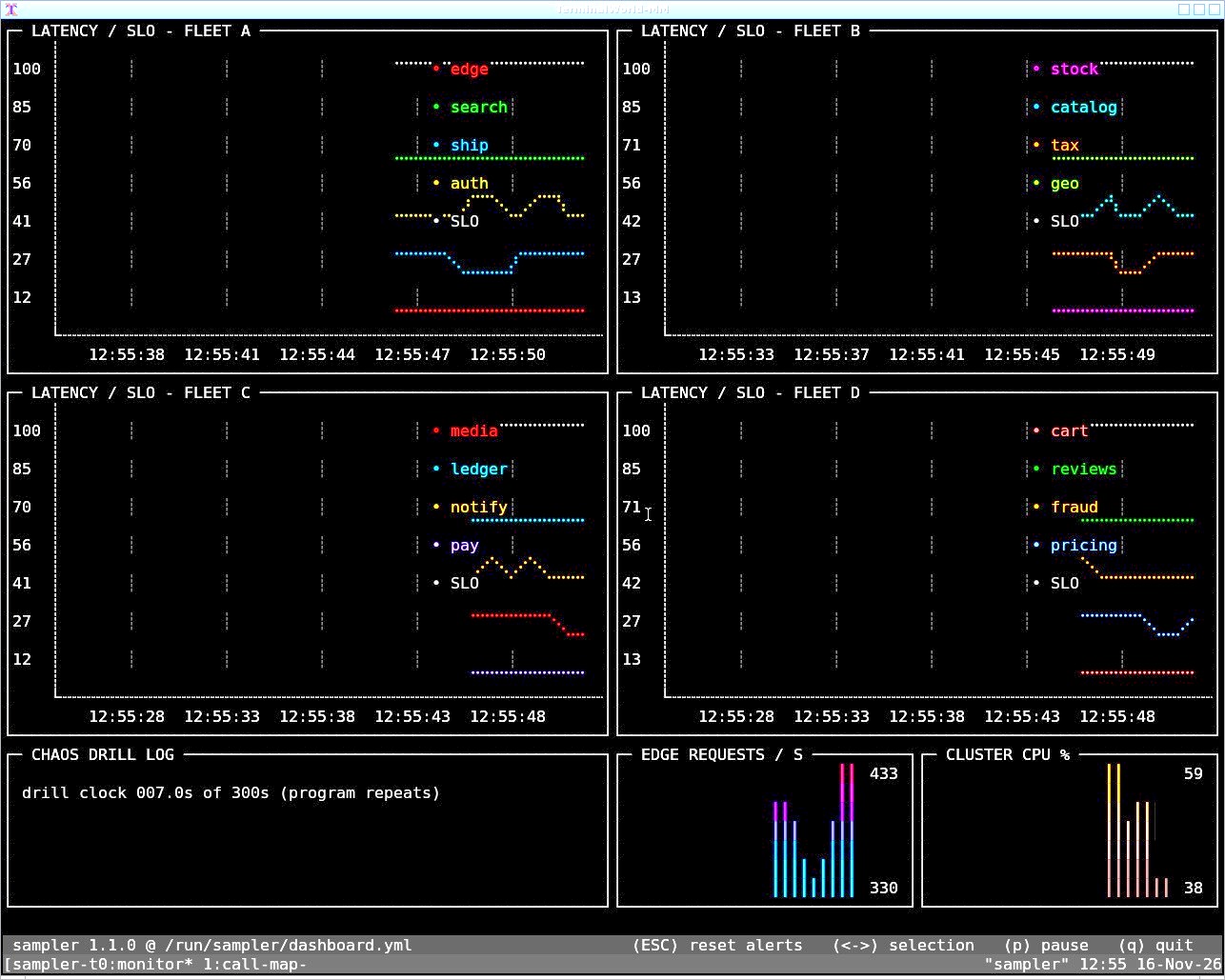}{Track live latency sparklines across 16 services during a chaos drill to infer the call graph.}\hfill
\galcard{System Admin.}{ncdu}{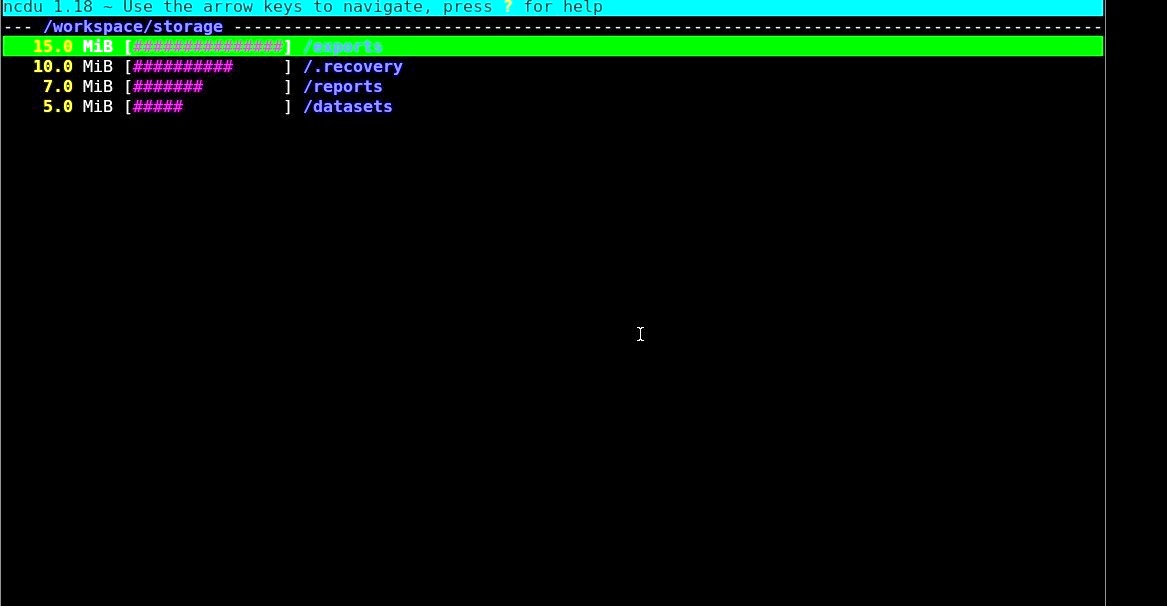}{Browse directory trees and size bars to reclaim disk space while preserving required archives.}\hfill
\galcard{System Admin.}{tmux}{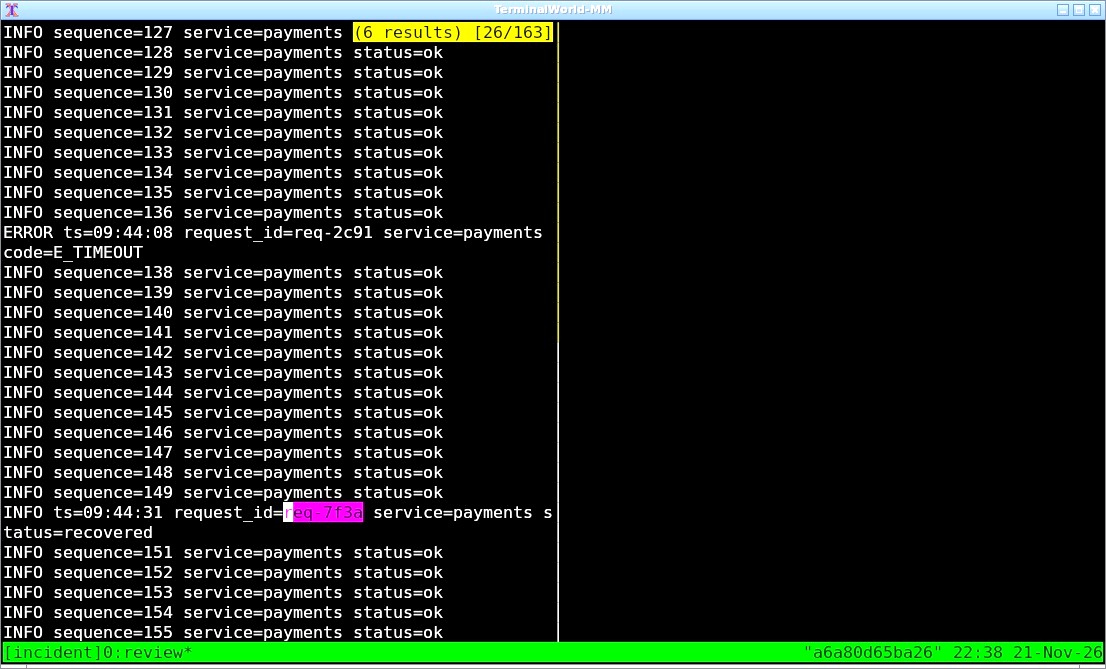}{Navigate split terminal panes and scrollback logs to locate and extract incident records.}\hfill
\galcard{System Admin.}{aptitude}{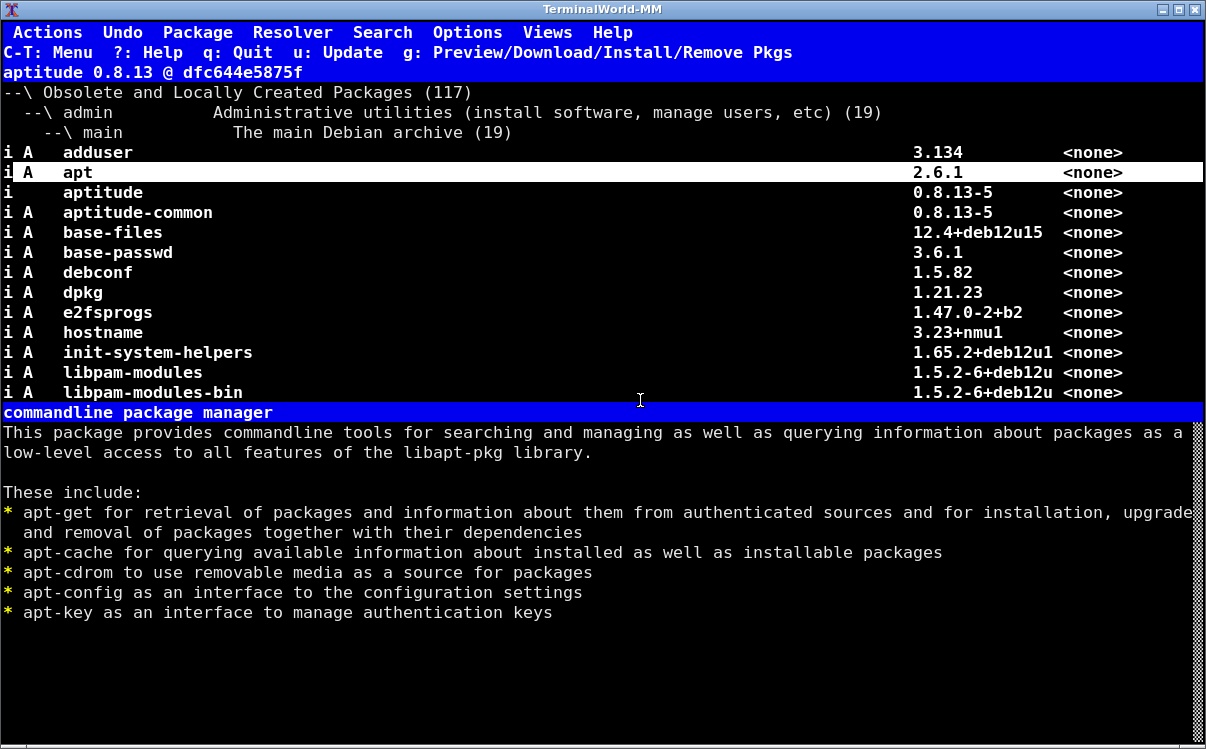}{Inspect hierarchical package trees and dependency previews to plan safe package maintenance.}\\[4pt]
\galcard{System Admin.}{htop}{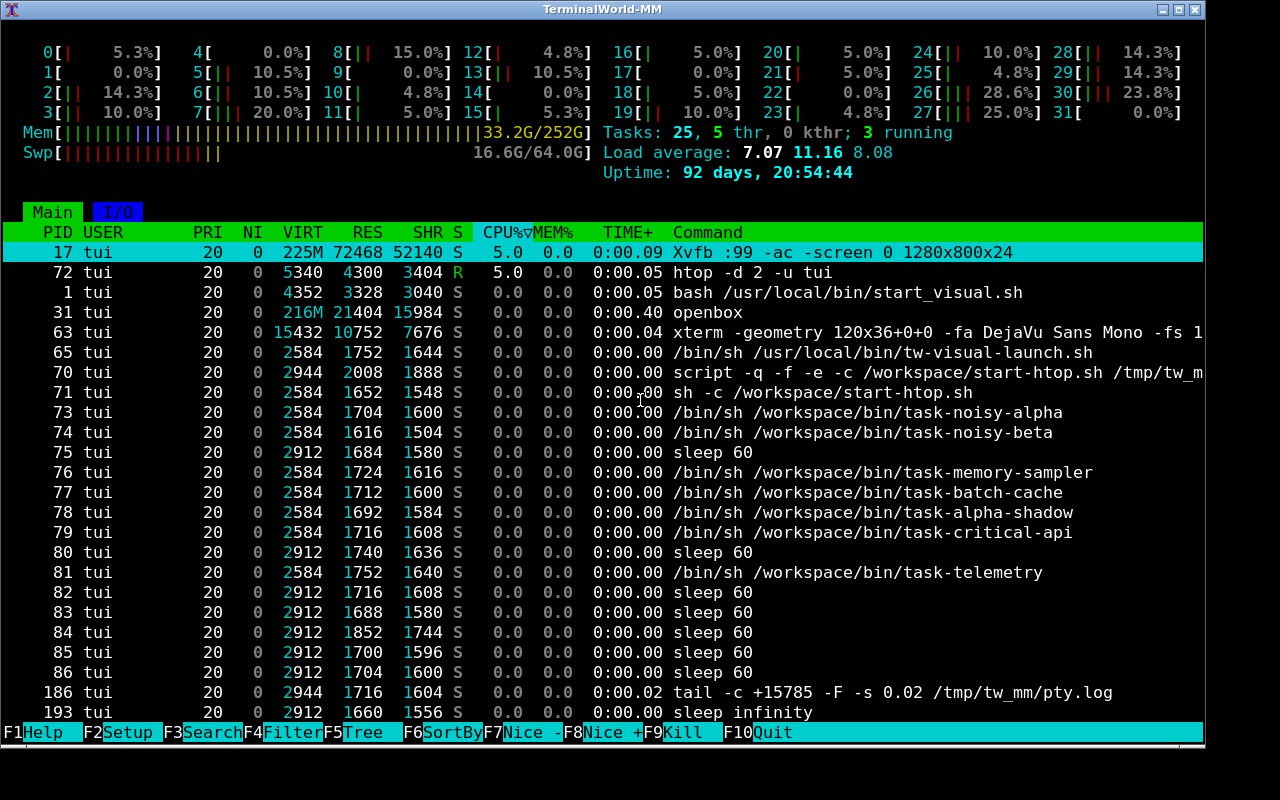}{Monitor live CPU/memory bars and process trees to isolate and terminate runaway workers.}\hfill
\galcard{System Admin.}{lnav}{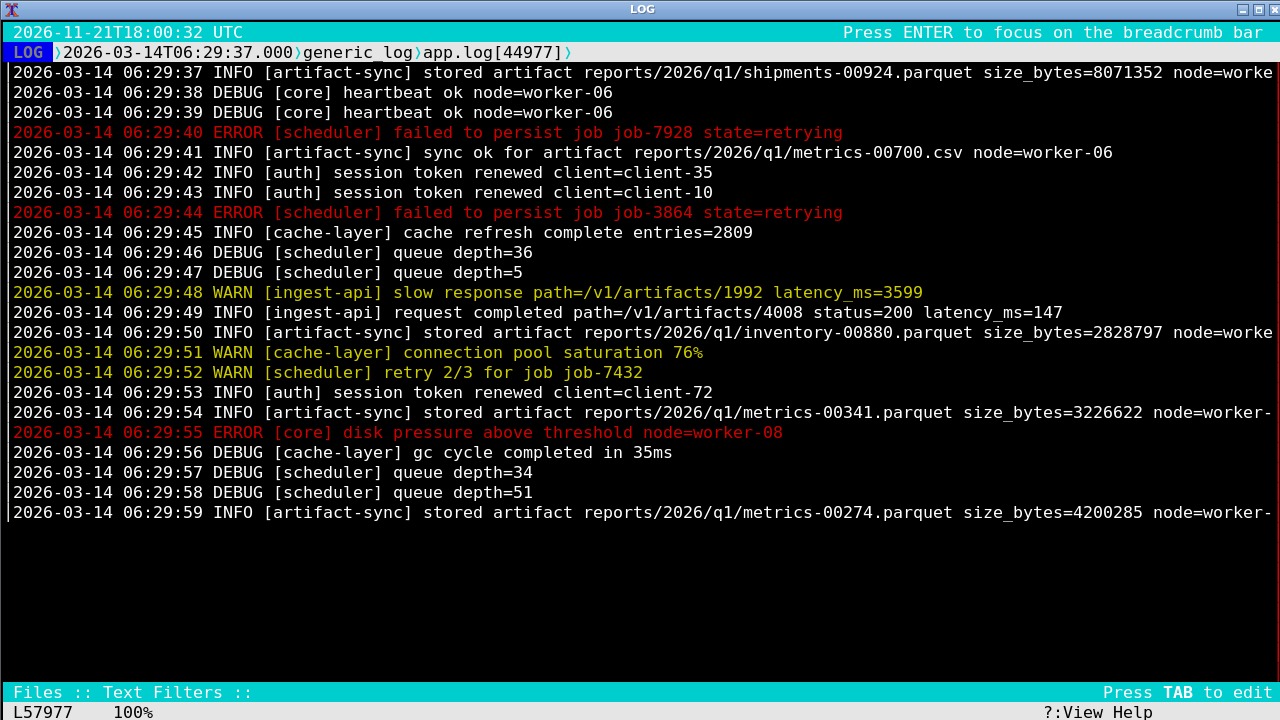}{Scan merged, color-coded log timelines and severity histograms to export matching error lines.}\hfill
\galcard{Productivity}{Yazi}{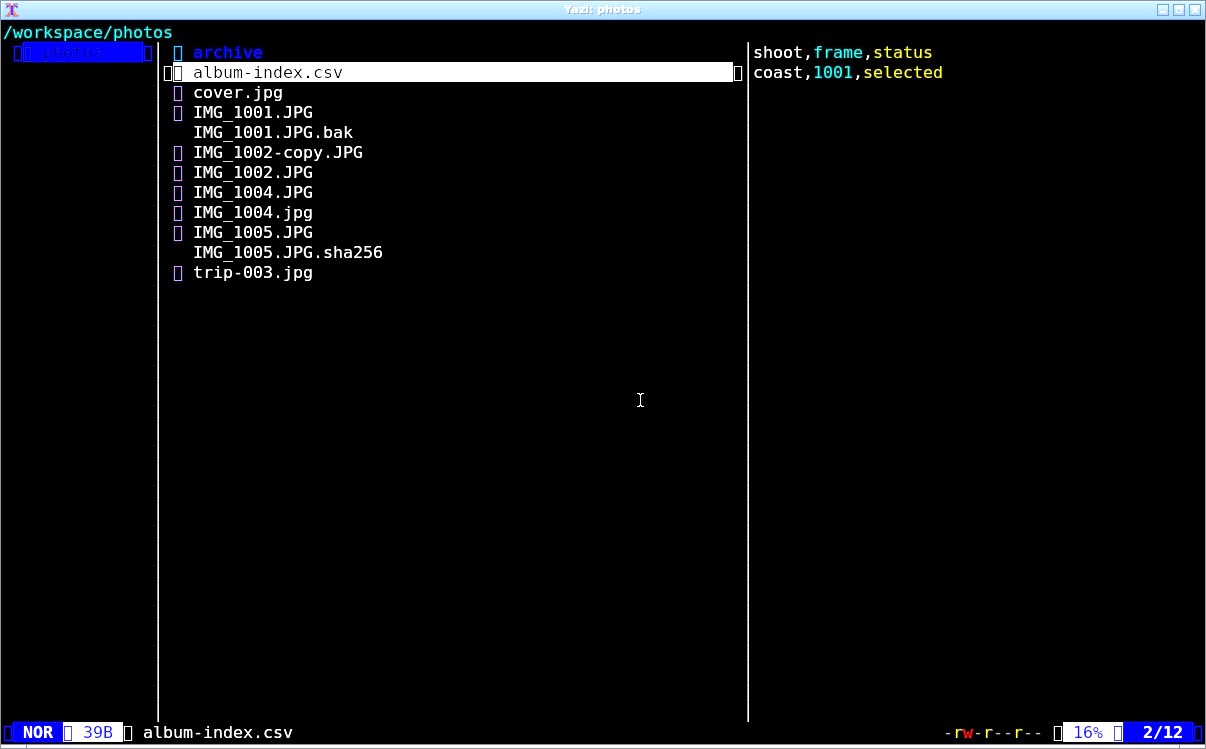}{Use three-column directory and preview panes to bulk-rename and organize workspace files.}\hfill
\galcard{Productivity}{Calcurse}{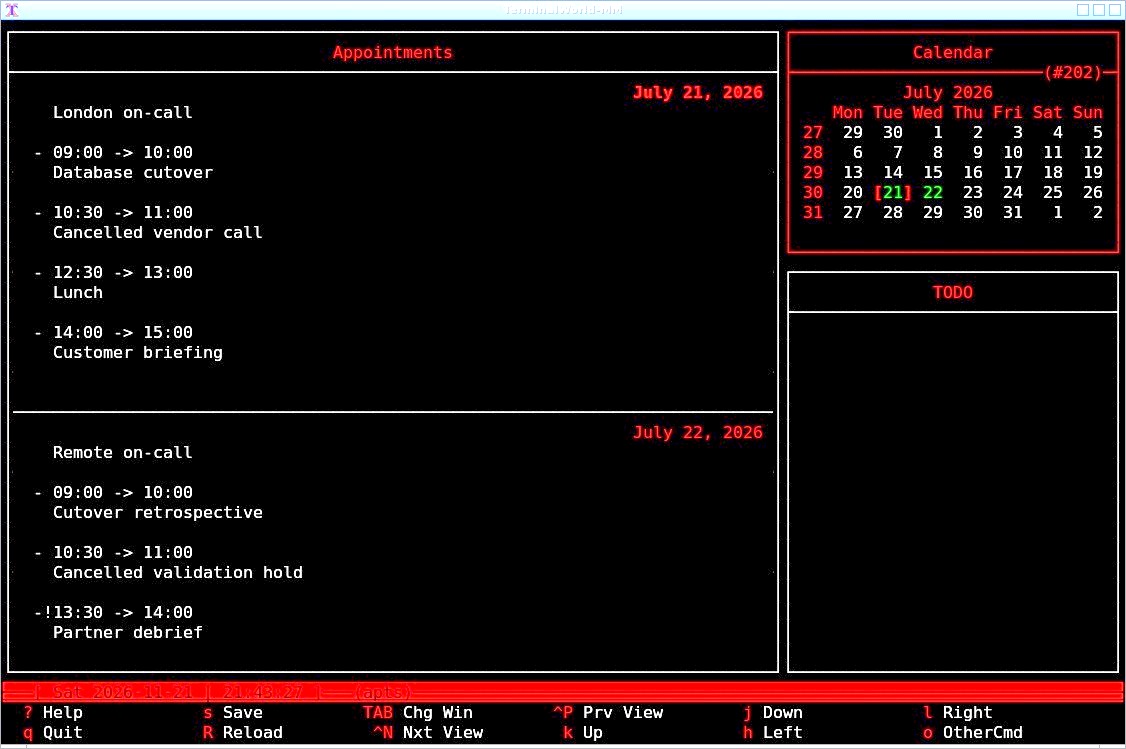}{Reconcile monthly calendar grids, daily appointments, and prioritized todo items.}\\[4pt]
\galcard{Productivity}{lynx}{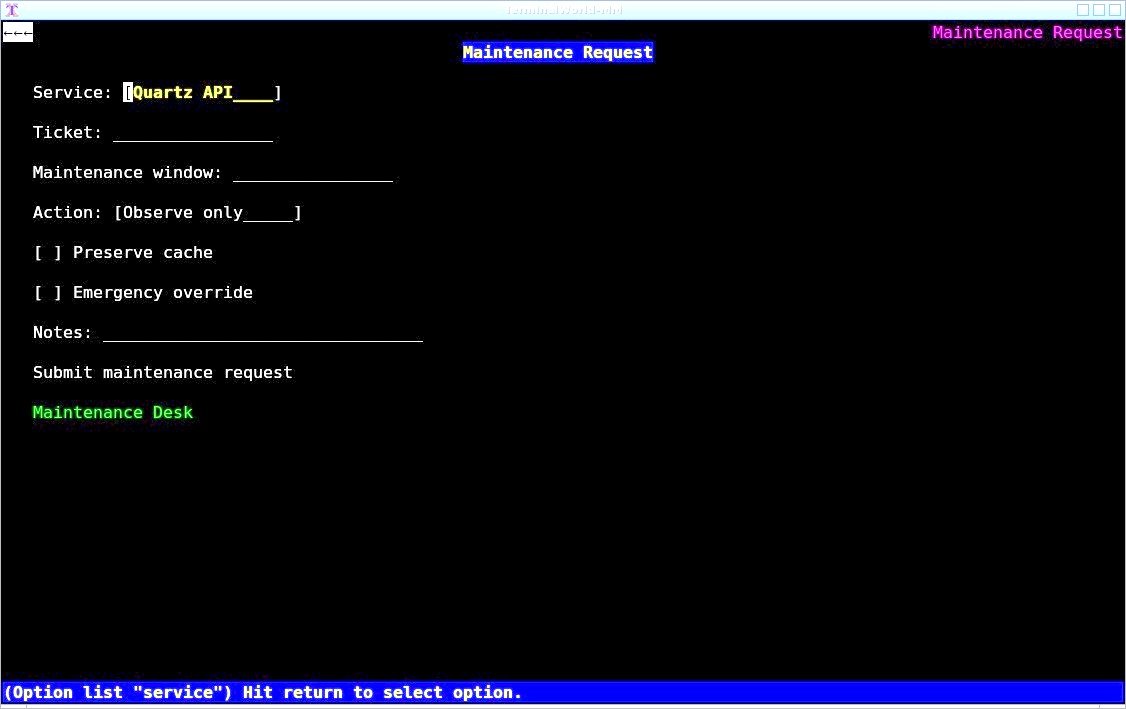}{Navigate highlighted links and submit structured HTML maintenance forms inside the terminal.}\hfill
\galcard{Productivity}{NeoMutt}{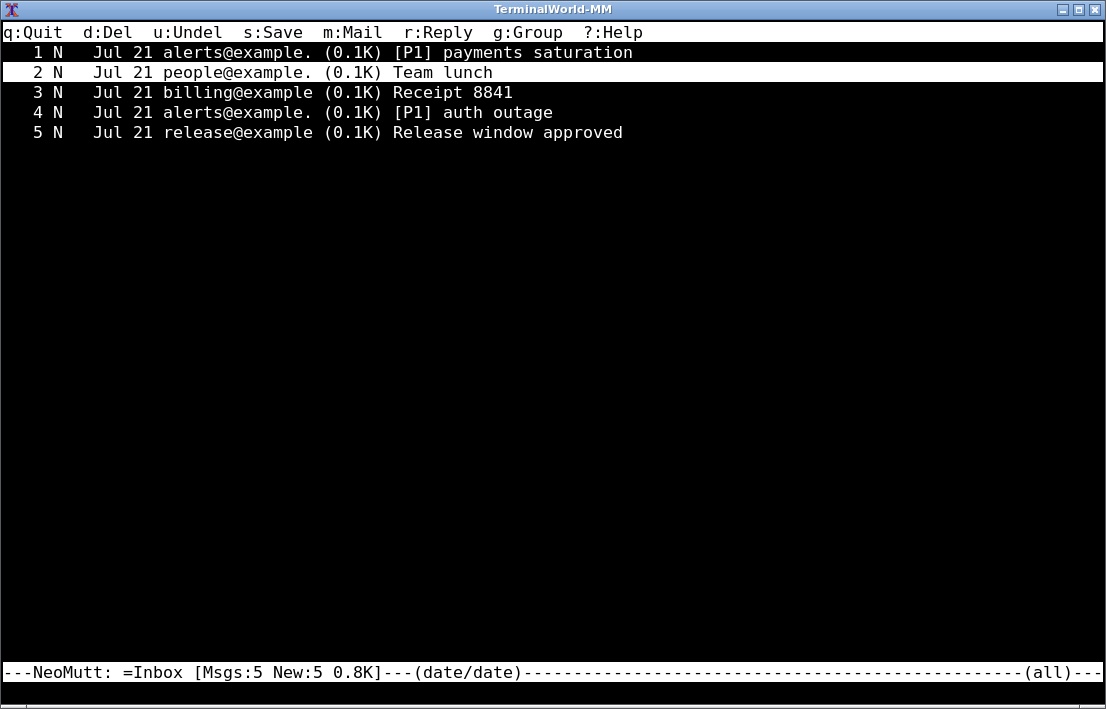}{Triage threaded incident emails, inspect message details, and update mailbox status flags.}\hfill
\galcard{Productivity}{Newsboat}{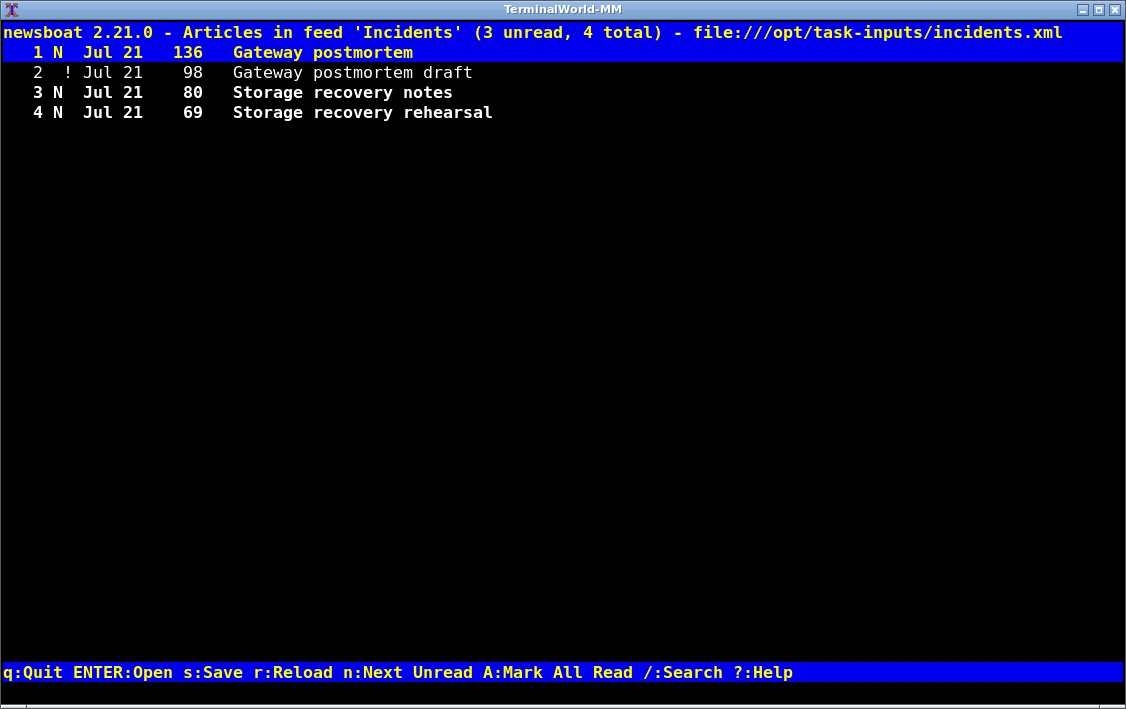}{Read unread RSS/Atom postmortem feeds, flag relevant articles, and export signal summaries.}\hfill
\galcard{Productivity}{WeeChat}{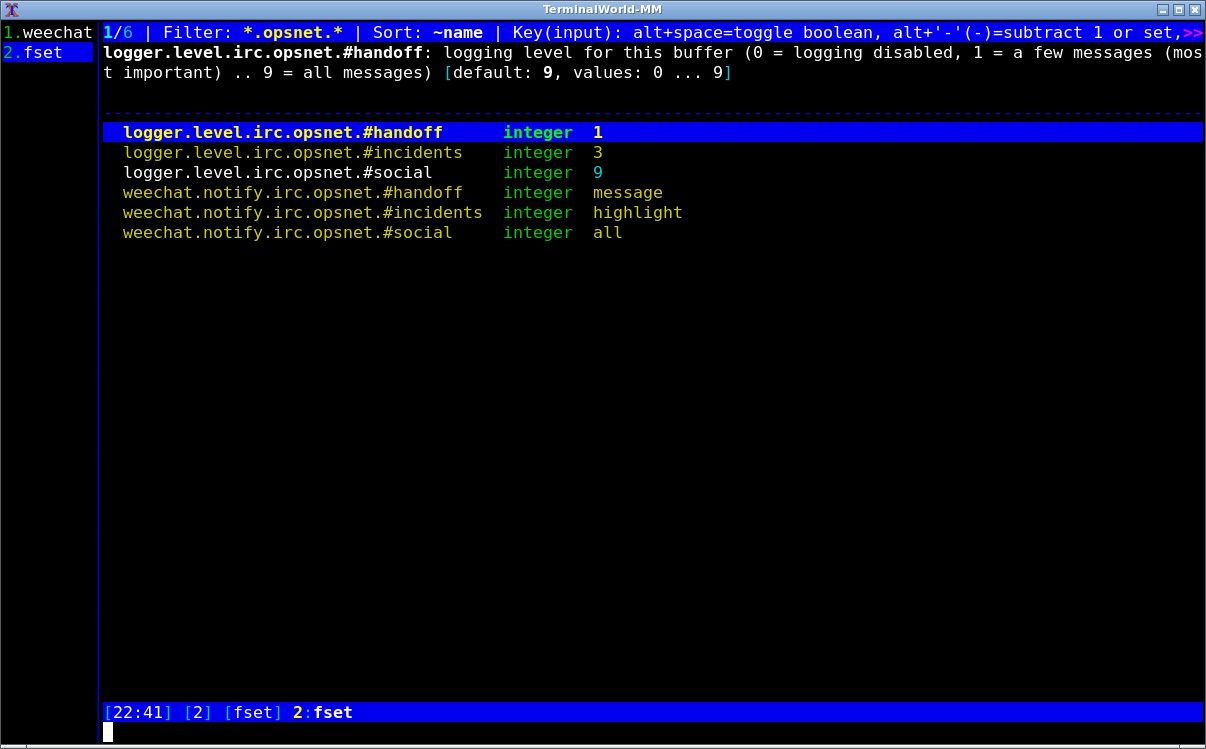}{Configure multi-buffer chat channels, notification filters, and offline handoff policies.}\\[4pt]
\galcard{Data Analysis}{VisiData}{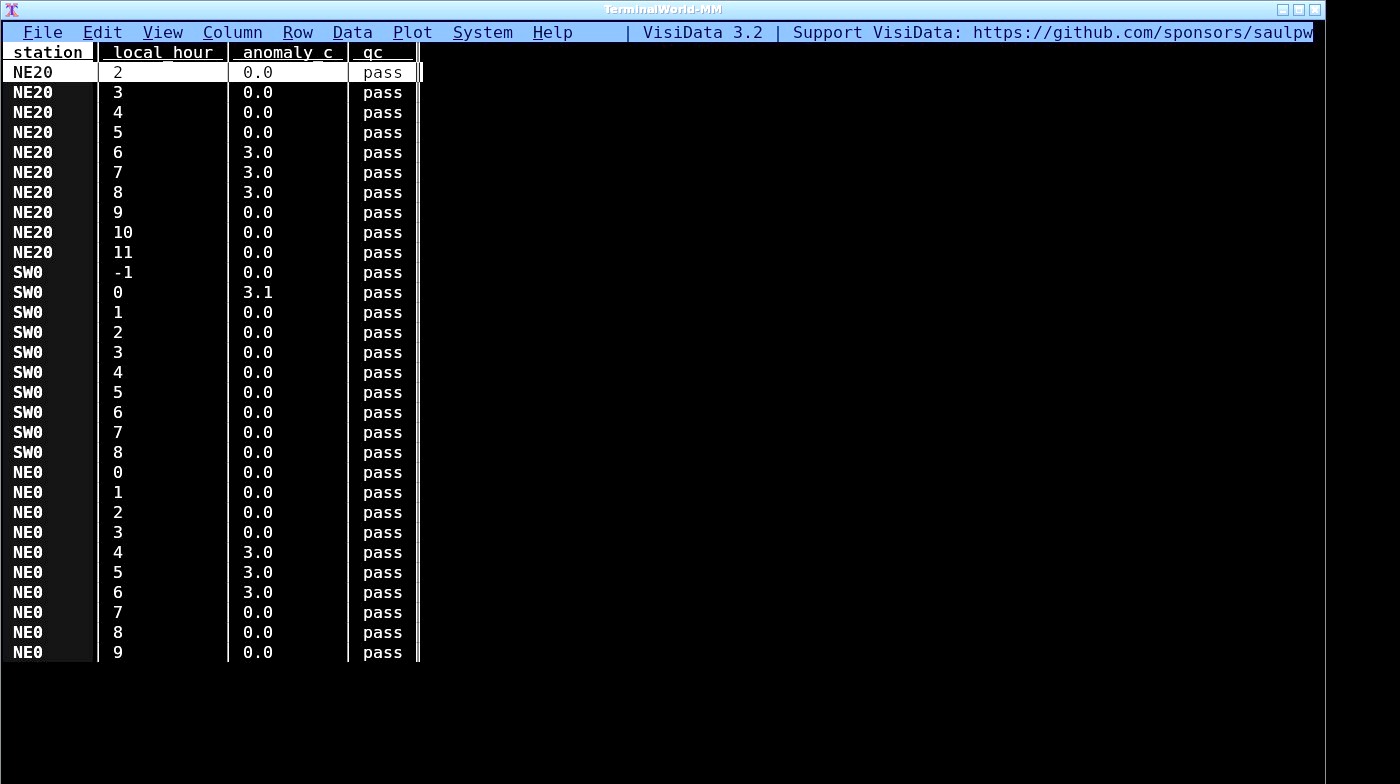}{Inspect, join, filter, and export typed TSV/CSV tables across standalone and cross-app tasks.}\hfill
\galcard{Data Analysis}{DigiSurf}{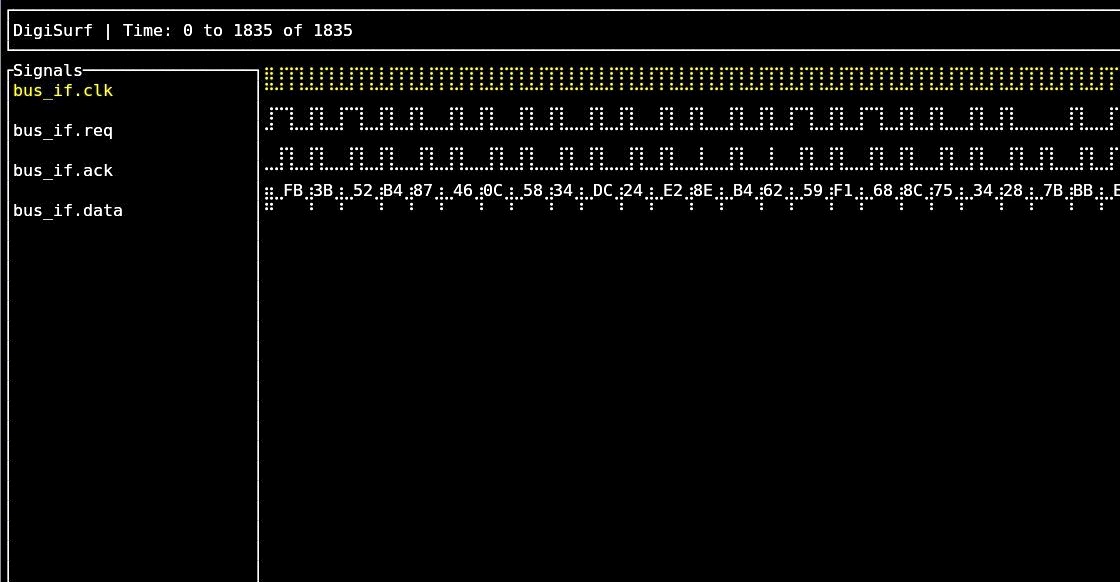}{Load multi-lane digital bus waveforms, place timing markers, and pinpoint protocol glitches.}\hfill
\galcard{Data Analysis}{Harlequin}{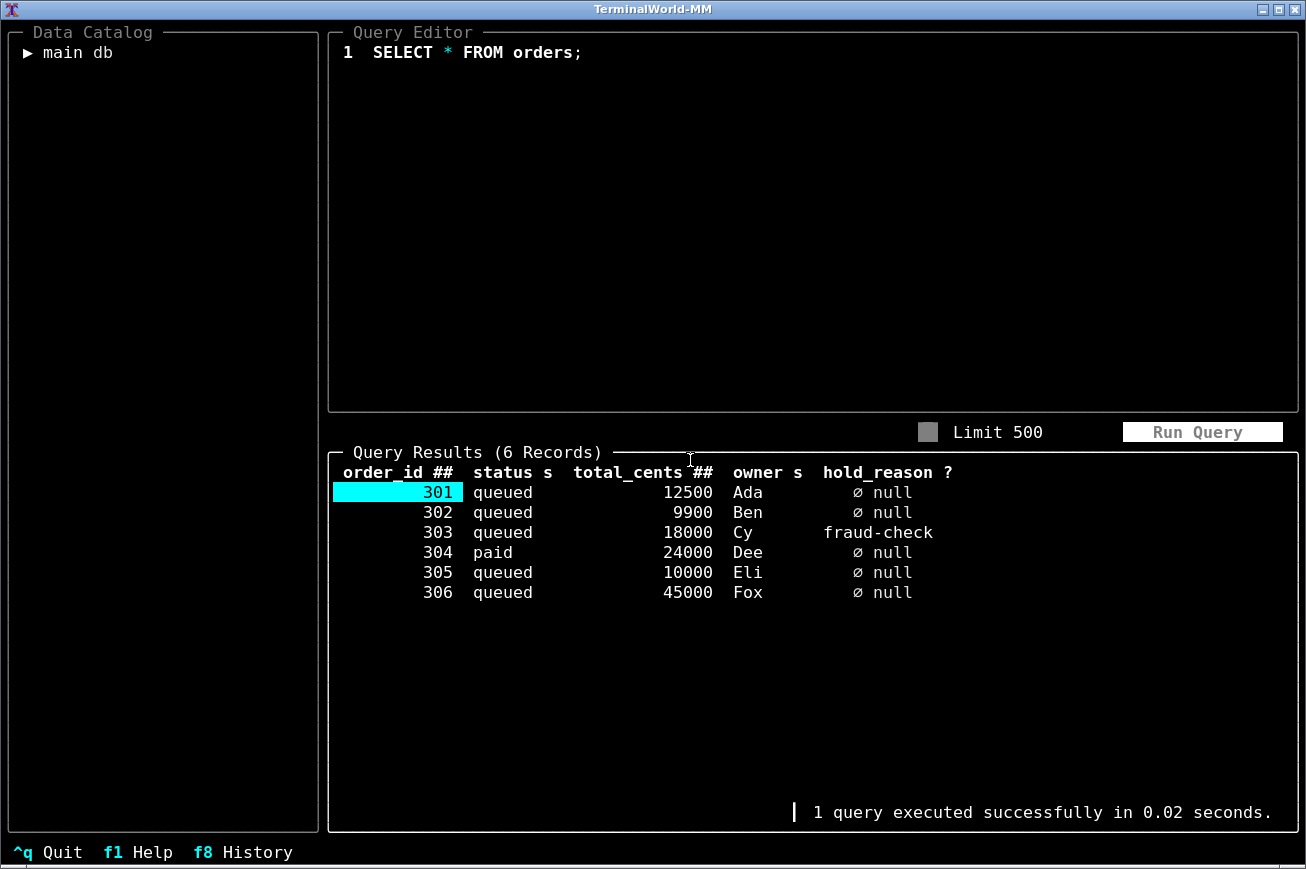}{Browse database catalogs and run SQL queries across editor and scrollable result panes.}\hfill
\galcard{Music \& Audio}{ncmpcpp}{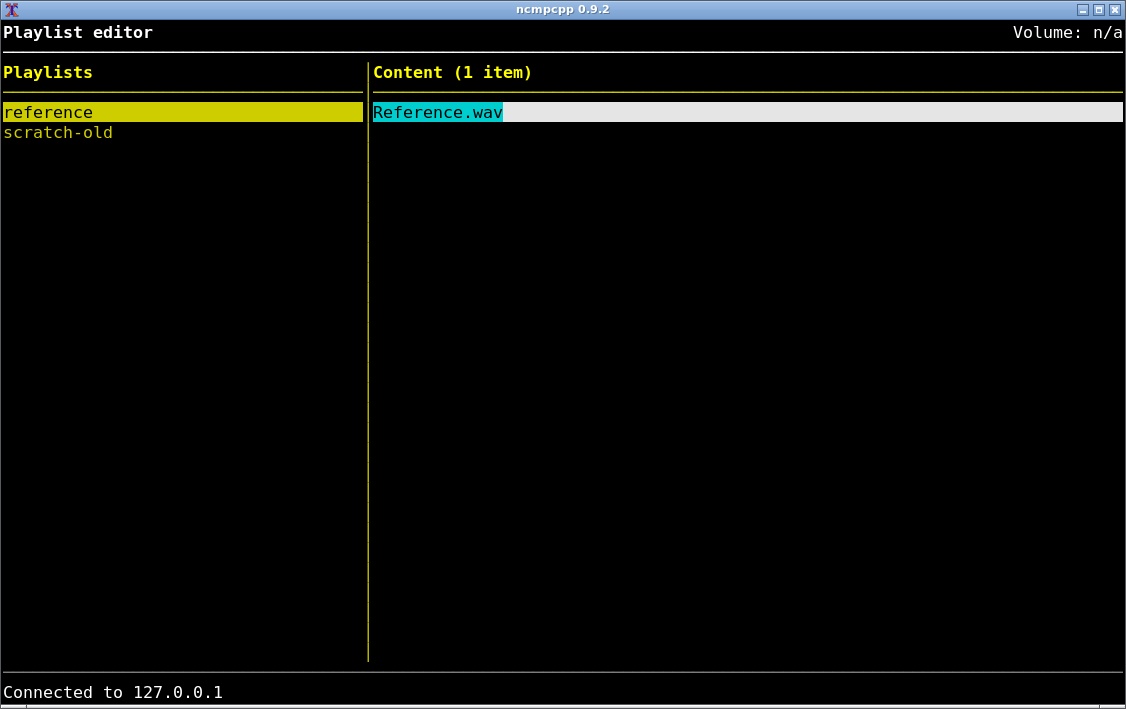}{Inspect MPD playlists, track metadata, and queue order to recover a valid playback handoff.}
\caption{\textbf{Qualitative task examples (Part 3: \textit{System Administration}, \textit{Productivity}, \textit{Data Analysis}, and \textit{Music \& Audio}).} System dashboards, workspace apps, digital waveforms, SQL, and audio playback.}
\label{fig:gallery-part3}
\end{figure*}

\begin{figure*}[!p]
\centering
\galcard{Music \& Audio}{bvi}{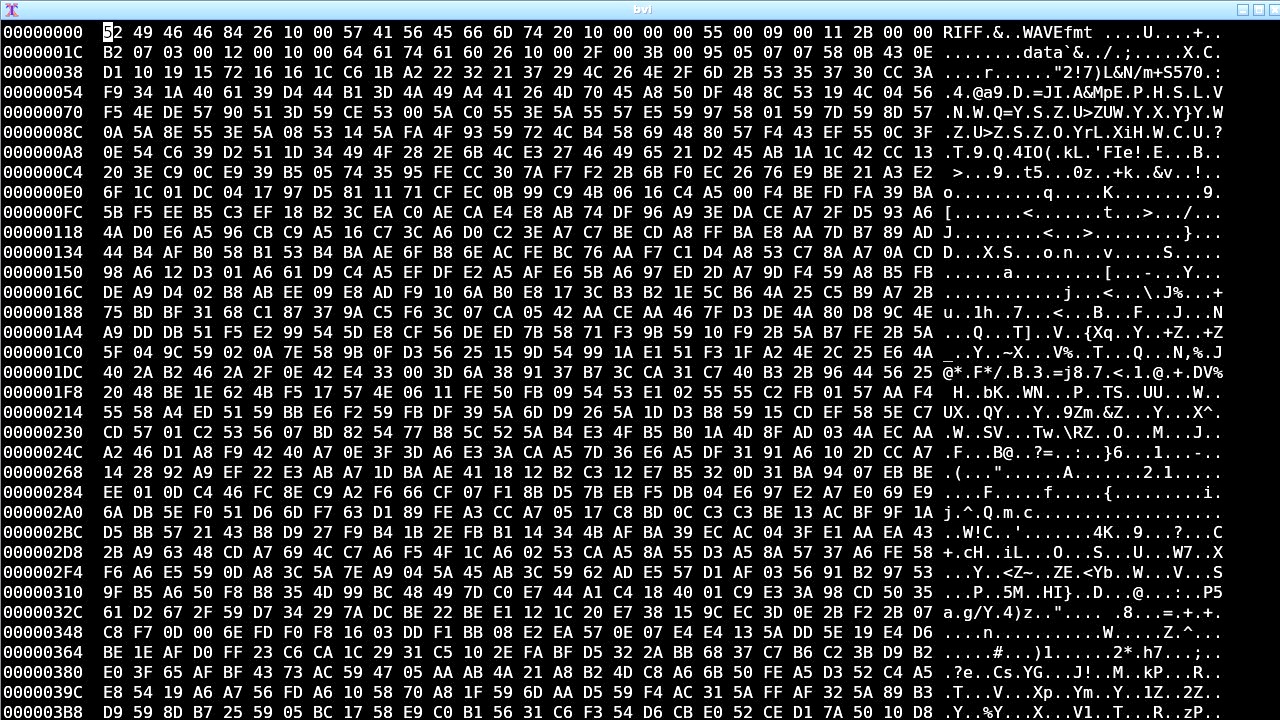}{Examine synchronized hex and ASCII byte panes to repair a corrupted WAV audio header.}\hfill
\galcard{Music \& Audio}{Ecasound}{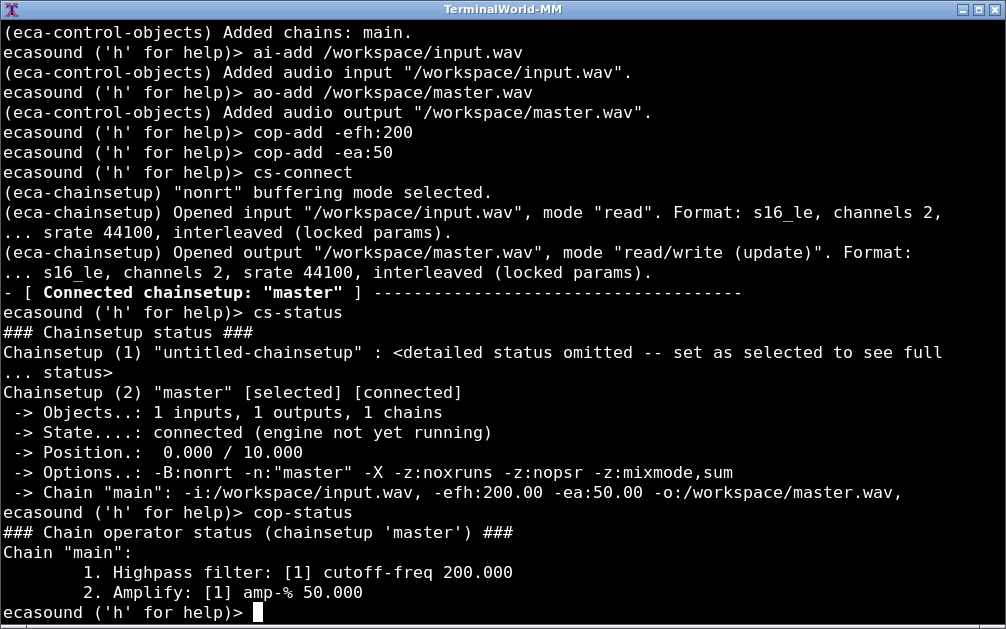}{Configure interactive multitrack audio processing chains and monitor operator parameters.}\hfill
\galcard{Music \& Audio}{midish}{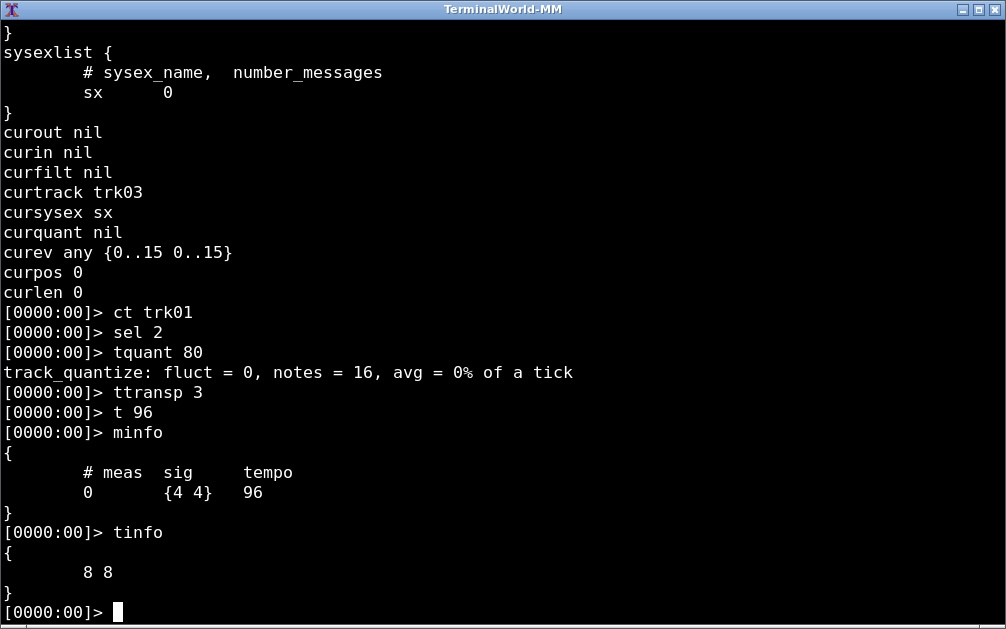}{Inspect MIDI tracks, channels, and tempo maps to edit and quantize sequence events.}\hfill
\galcard{Astronomy}{ttymap}{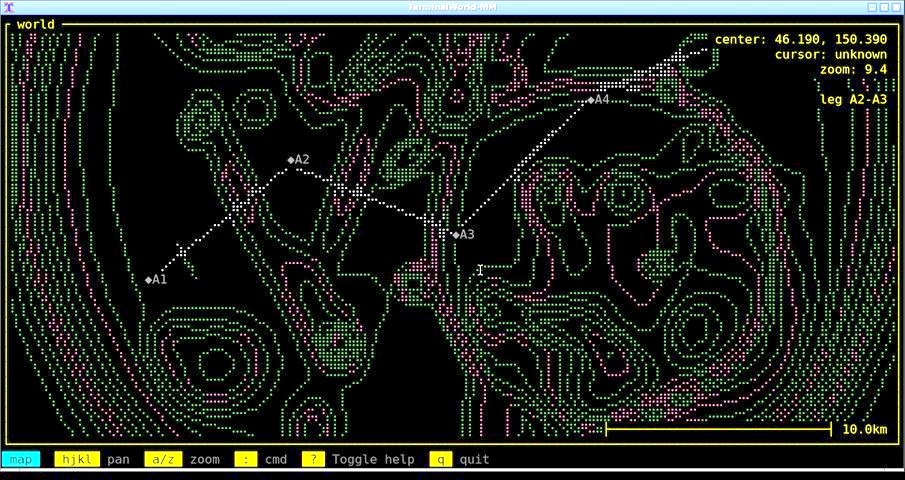}{Read topographic contour maps to grade eight proposed road corridors against slope limits.}\\[4pt]
\galcard{Astronomy}{ttymap}{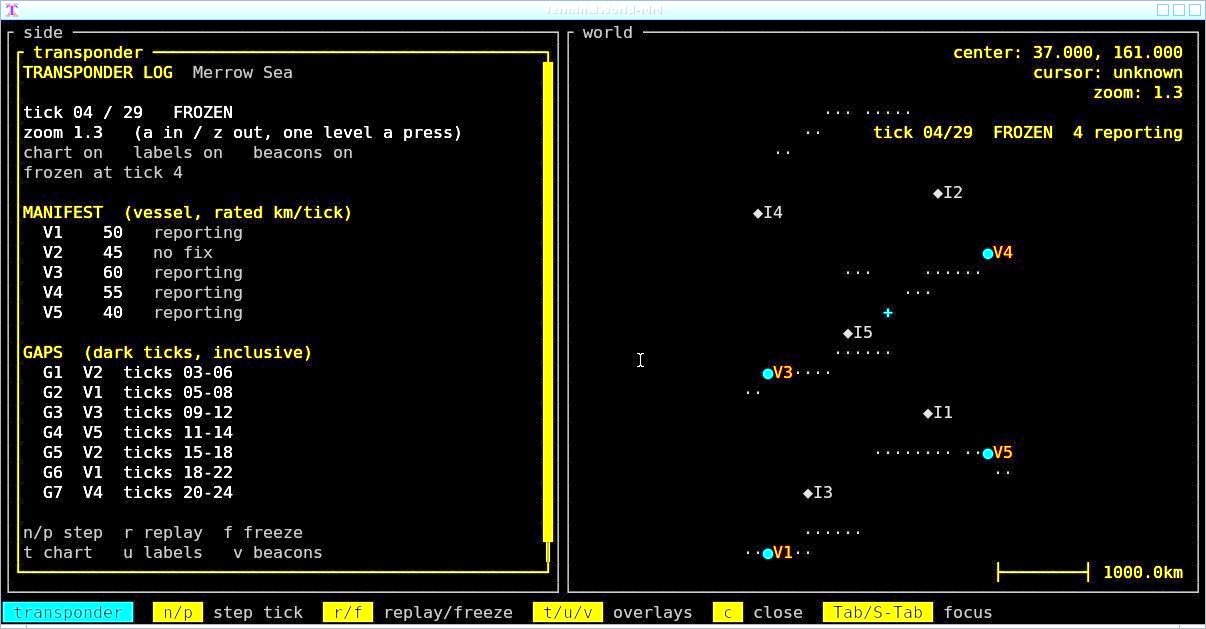}{Replay 30 map ticks across five vessel tracks to classify each transponder dark-tick gap.}\hfill
\galcard{Astronomy}{astroterm}{pool/c31_astroterm_zoom.jpg}{Read an all-sky star chart at a fixed site and UTC time to check visible bright stars.}\hfill
\galcard{Astronomy}{uterm}{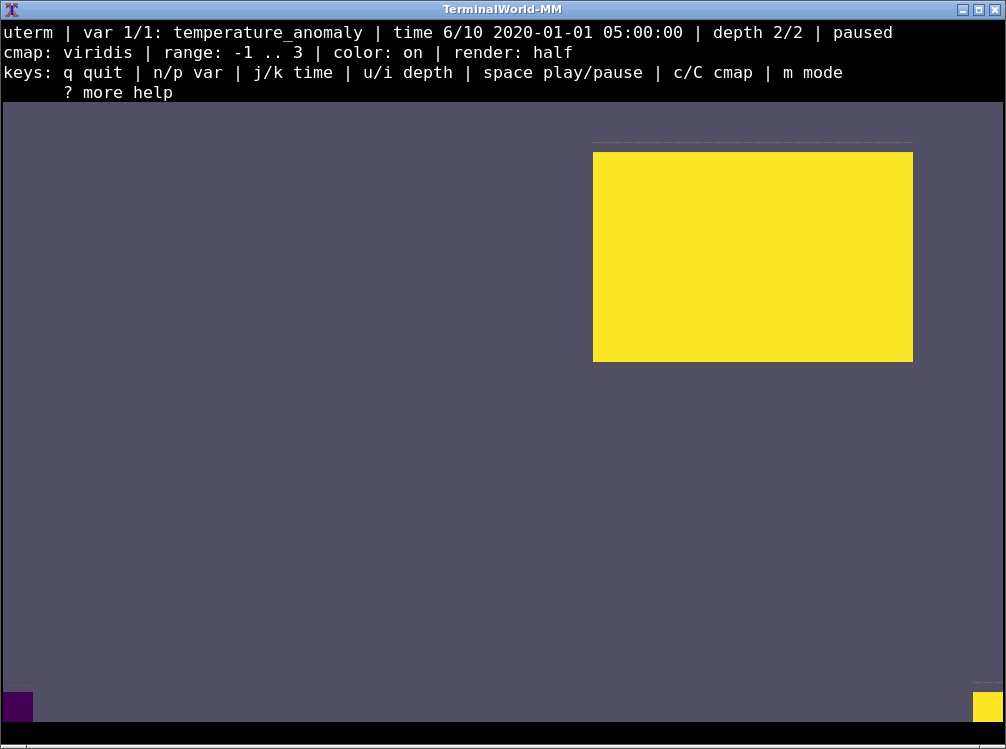}{Browse gridded 2D depth and time slices of ocean temperature anomalies (with \texttt{VisiData}).}\hfill
\galcard{Biophysics}{ProteinView}{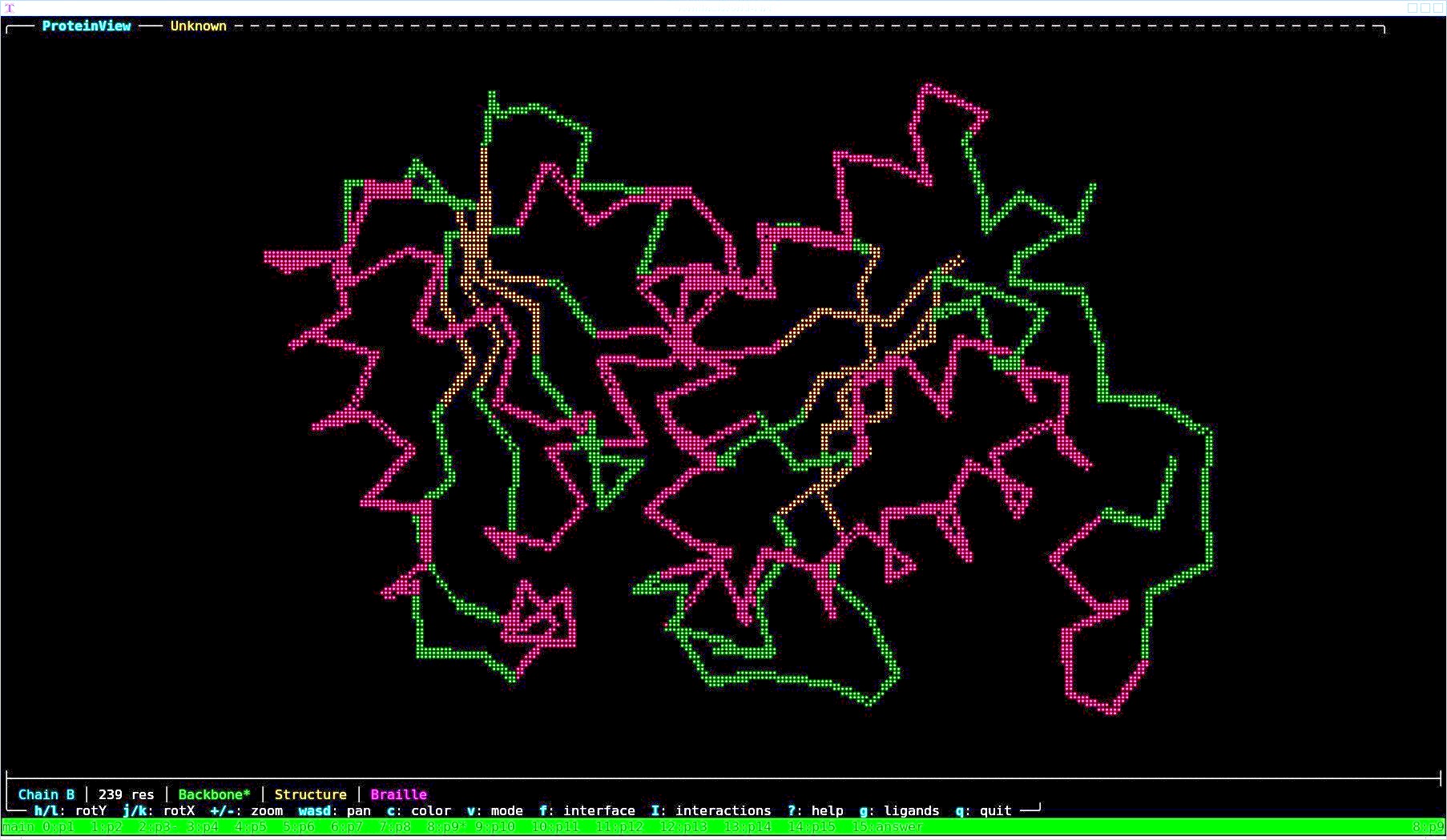}{Rotate 15 anonymized 3D protein structures across \texttt{tmux} windows to find CATH fold twins.}\\[4pt]
\galcard{Biophysics}{ProteinView}{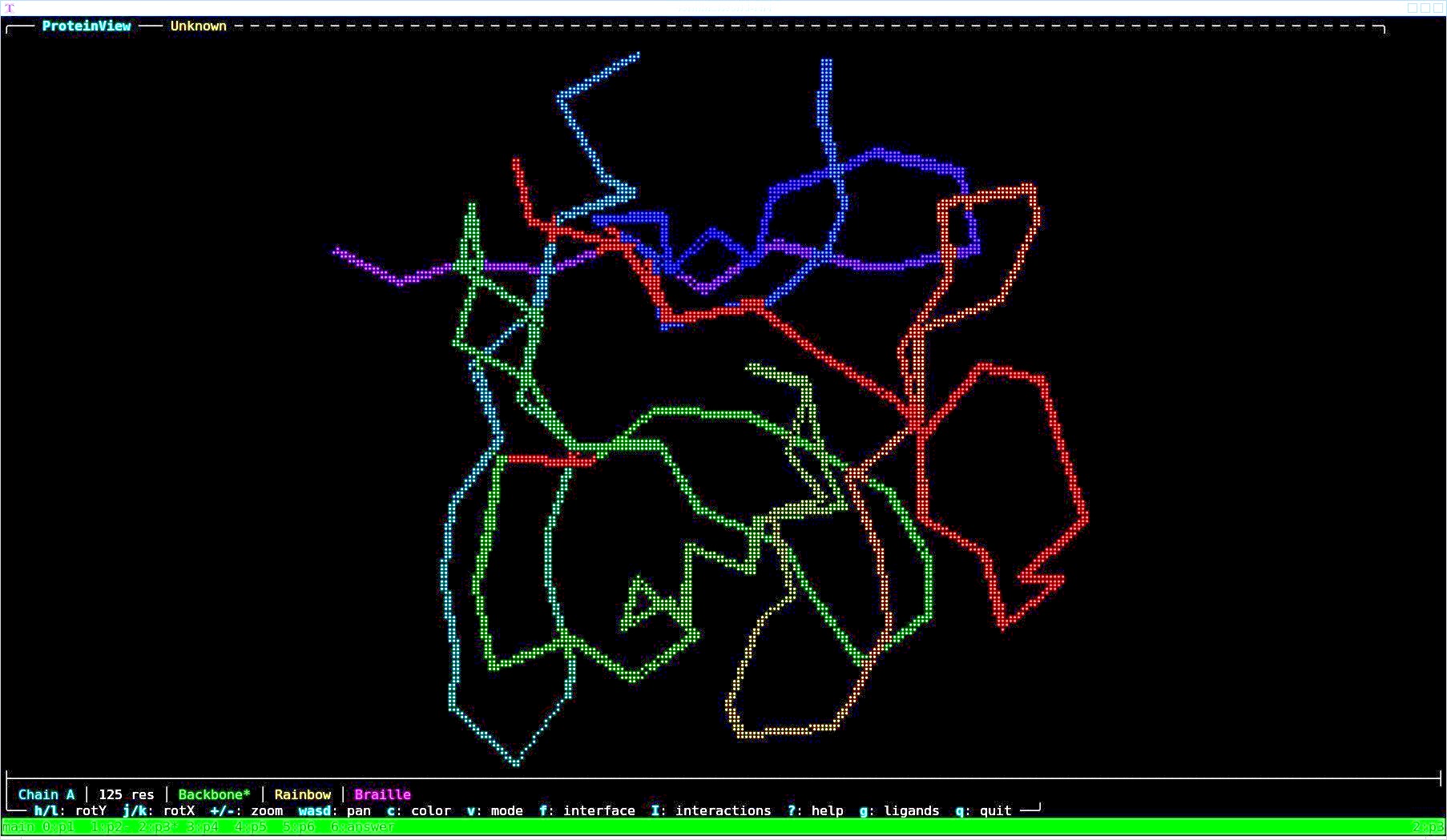}{Classify 3D protein fold architectures from rainbow Braille backbones across viewing angles.}\hfill
\galcard{Biophysics}{ProteinView+VisiData}{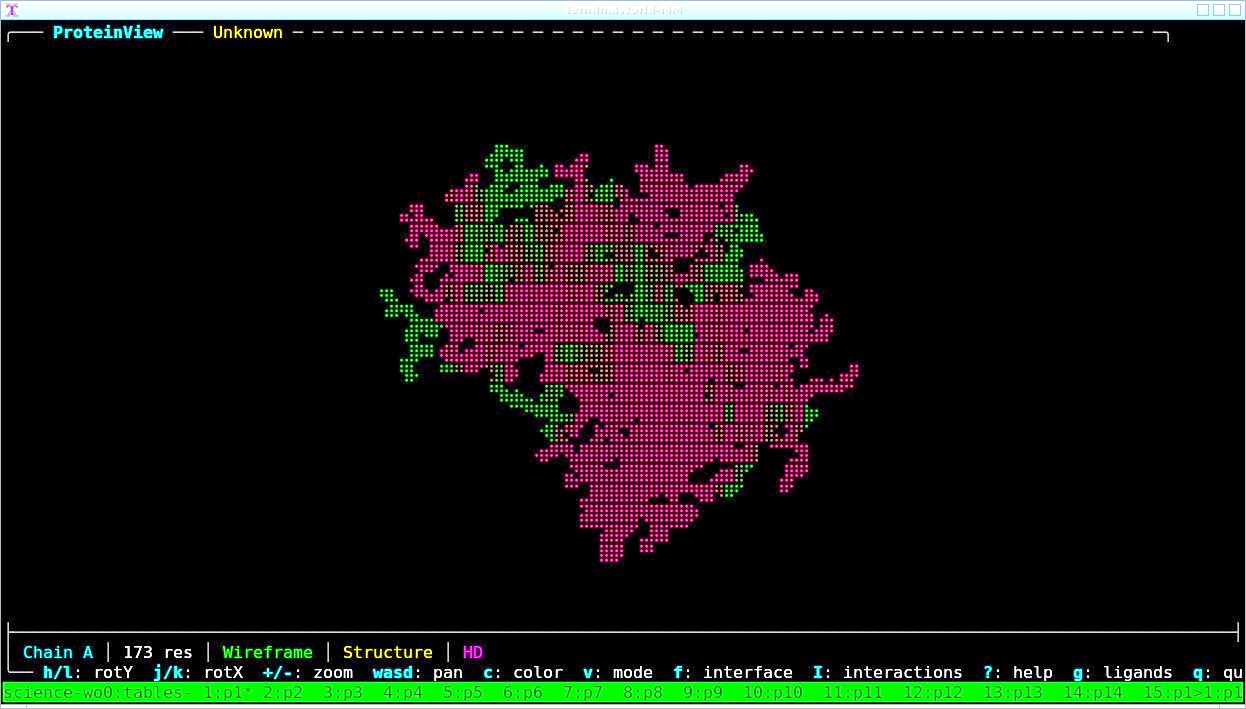}{Inspect 3D structures in HD half-block mode and switch to \texttt{VisiData} to join and export records.}\hfill
\galcard{Biophysics}{StrucTTY}{pool/c26_structty_16x9.jpg}{Compare two superposed protein conformations in 3D to locate divergent backbone regions.}\hfill
\galcard{Biophysics}{StrucTTY}{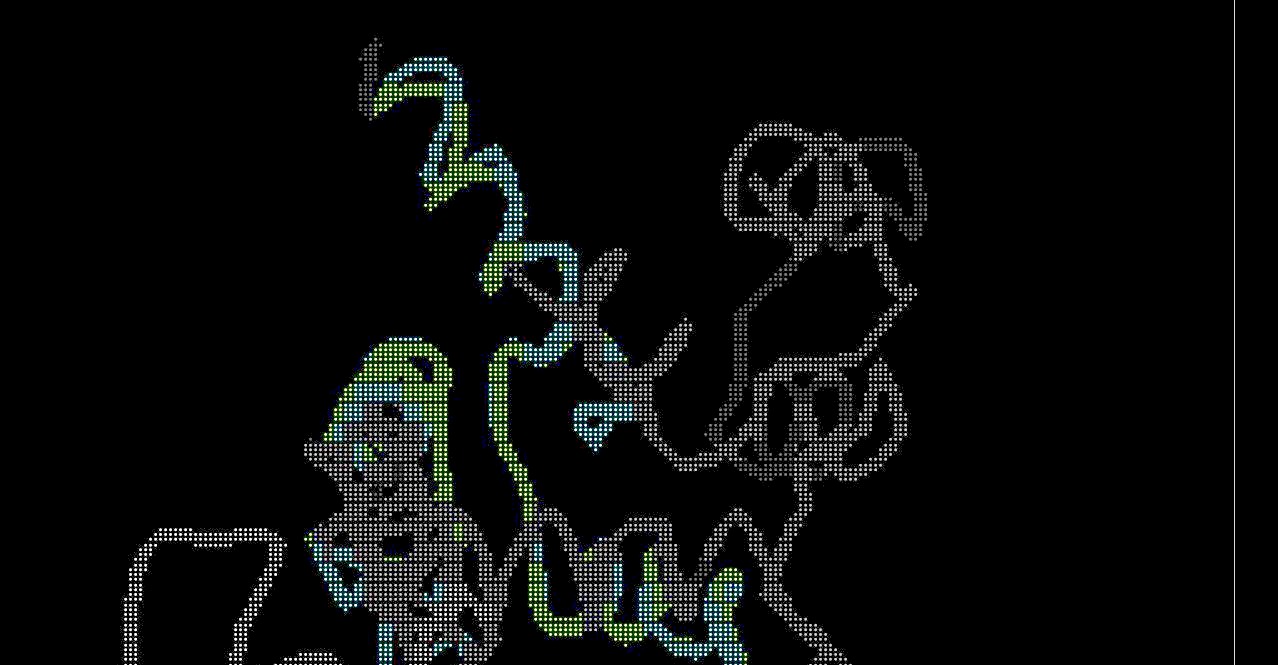}{Rotate aligned conformational pairs to identify local shifts and verify lDDT and TM-scores.}\\[4pt]
\galcard{Chemistry}{molTUI}{pool/c27_moltui_vdw.jpg}{Watch animated space-filling normal modes of menthol to classify dominant C--H swings.}\hfill
\galcard{Chemistry}{molTUI}{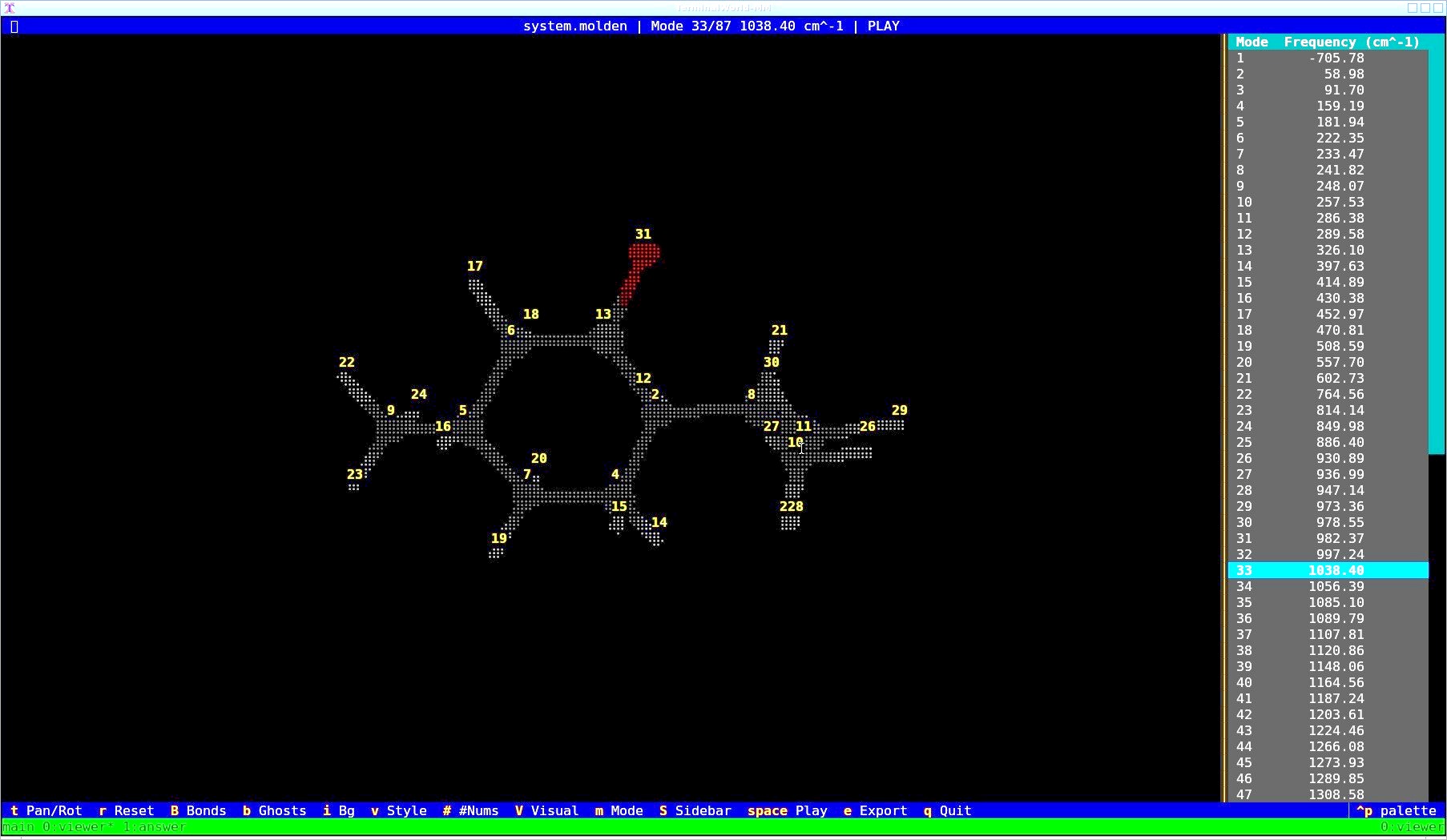}{Inspect animated wireframe vibrational modes to classify functional-group motions and phases.}\hfill
\galcard{Chemistry}{asciiMol}{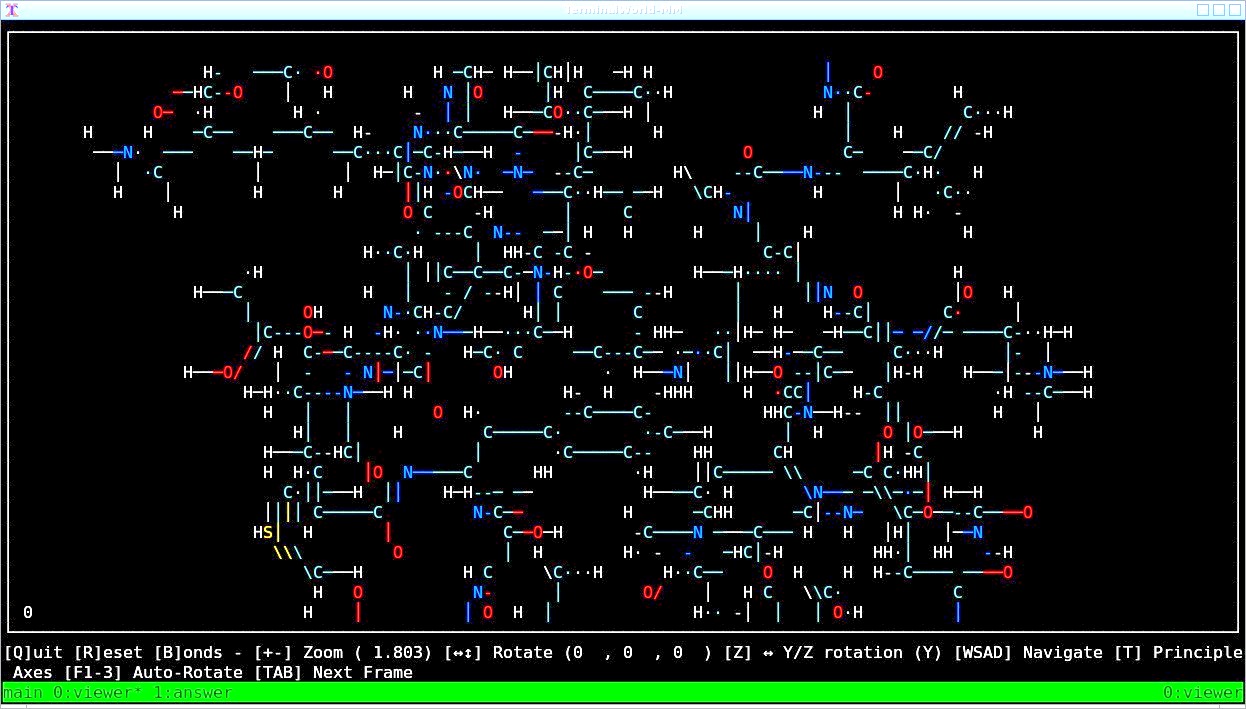}{Scrub and rotate a 180-frame 3D molecular trajectory to pinpoint permanent bond breaks.}\hfill
\galcard{Bioinformatics}{termal}{pool/c29_termal_16x9.jpg}{Scroll a 300-sequence, 718-column Pfam alignment to locate strictly invariant motif columns.}\\[4pt]
\galcard{Bioinformatics}{termal}{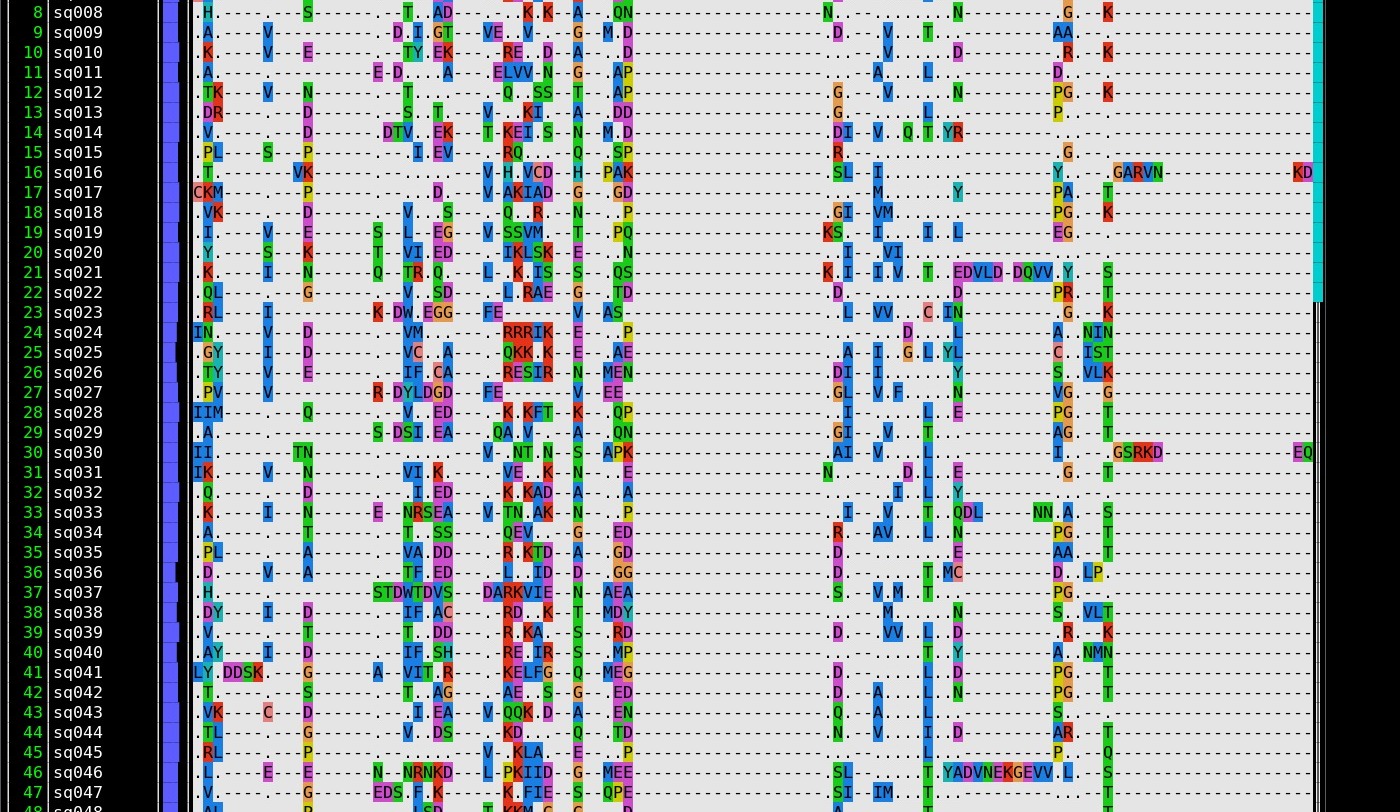}{Scan wide color-coded protein family alignments to identify conserved catalytic positions.}\hfill
\galcard{Bioinformatics}{salti}{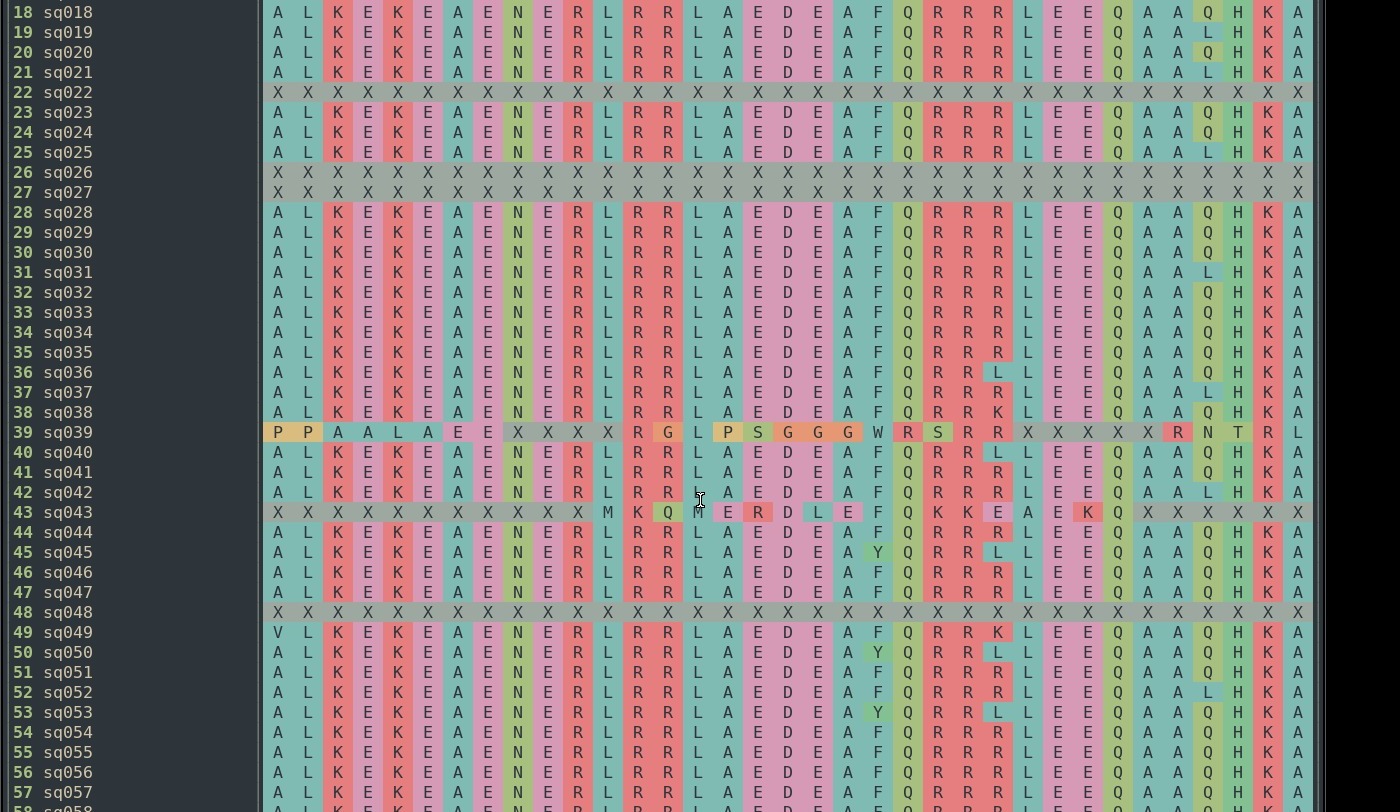}{Inspect three-frame coding sequence translations to identify pathogenic premature stop codons.}\hfill
\galcard{Bioinformatics}{samtools tview}{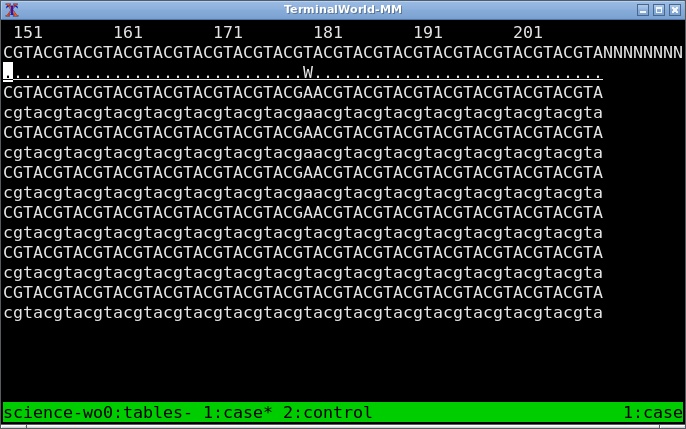}{Navigate genomic read pileups and base mismatches to audit candidate variants with \texttt{VisiData}.}\hfill
\galcard{Bioinformatics}{ASCIIGenome}{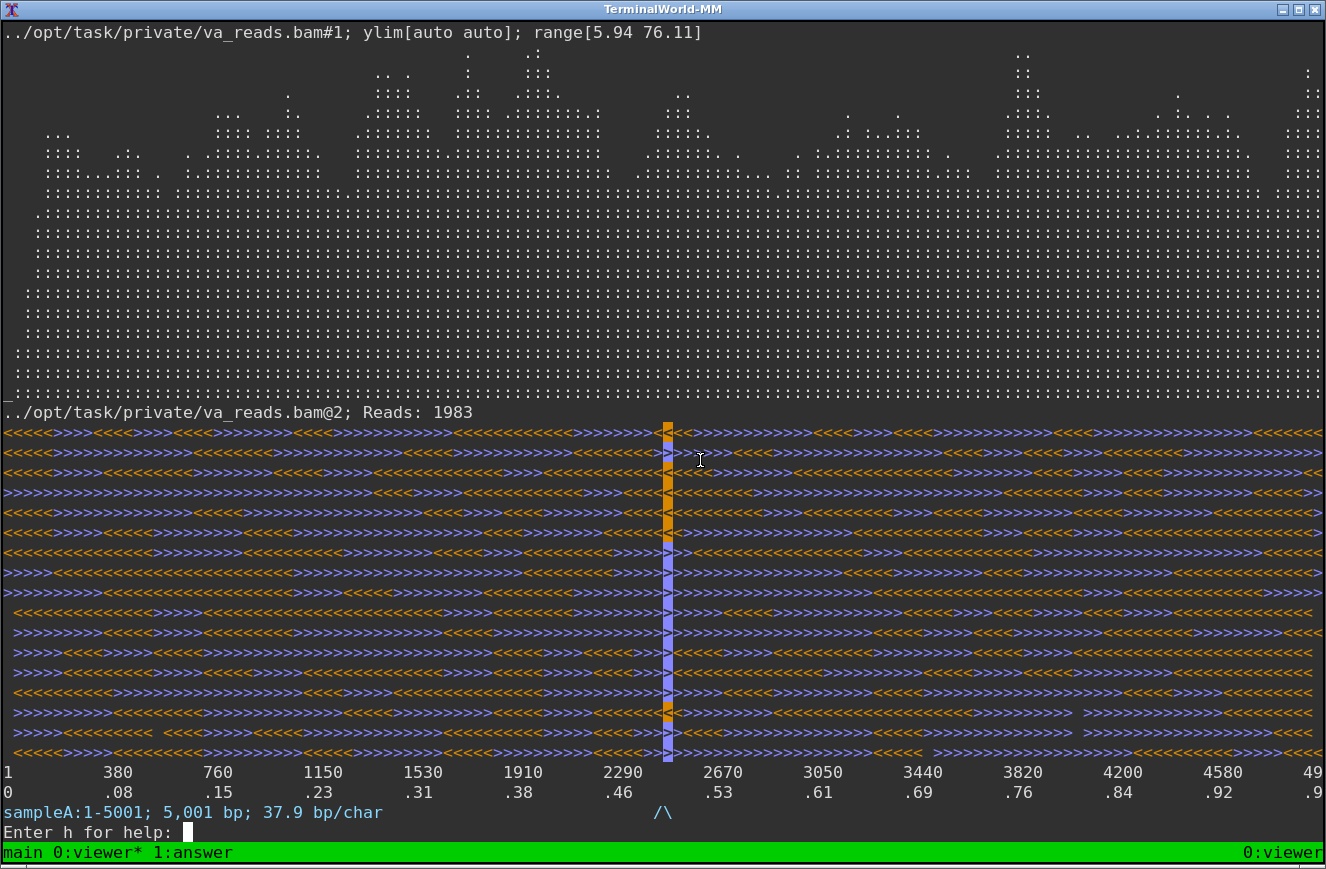}{Examine sequencing coverage histograms and aligned read tracks to triage heterozygous variants.}
\caption{\textbf{Qualitative task examples (Part 4: \textit{Music \& Audio} and Scientific Domains).} Completing all audio, \textit{Astronomy}, \textit{Biophysics}, \textit{Chemistry}, and \textit{Bioinformatics} applications.}
\label{fig:gallery-part4}
\end{figure*}

%% file: tables/models-setup.tex
\begin{table}[t]
\centering
\caption{\textbf{Evaluated models, official agent harnesses, and API pricing.} All 12 models are evaluated on the 200-task \textit{hard} subset under pixel observations with reasoning effort set to \textit{high}. Pricing lists Standard API rates per 1M tokens (uncached input / cached input / output, USD) used in~\cref{fig:pareto,fig:scaling}.}
\label{tab:models}
\small
\setlength{\tabcolsep}{3.5pt}
\renewcommand{\arraystretch}{1.08}
\resizebox{\columnwidth}{!}{%
\begin{tabular}{@{}lllr@{}}
\toprule
Model & Official Harness & Version & In / Cache / Out (\$) \\
\midrule
\multicolumn{4}{@{}l}{\textit{Proprietary models}} \\
\modelicon{openai} GPT-6 Astra         & Codex            & \texttt{0.159.2}         & 10 / 1 / 50 \\
\modelicon{openai} GPT-6.1 Sol         & Codex            & \texttt{0.159.2}         & 2 / 0.1 / 10 \\
\modelicon{gemini} Gemini 4 Argon      & Antigravity      & \texttt{1.4.8}           & 2 / 0.1 / 10 \\
\modelicon{claude} Claude Opus 5       & Claude Code      & \texttt{2.1.294}         & 5 / 0.5 / 25 \\
\modelicon{meta} Muse Wonder           & Muse Code        & \texttt{1.4.10-R6427.1}  & 4 / 0.2 / 20 \\
\modelicon{meta} Muse Spark 1.3        & Muse Code        & \texttt{1.4.10-R6427.1}  & 1.25 / 0.15 / 4.25 \\
\modelicon{grok} Grok 4.7              & Grok Build       & \texttt{1.0.70}          & 2 / 0.5 / 6 \\
\midrule
\multicolumn{4}{@{}l}{\textit{Open-weight models}} \\
\modelicon{kimi} Kimi K3               & Kimi Code        & \texttt{2.1.1}           & 3 / 0.3 / 15 \\
\modelicon{mistral} Mistral Large 4    & Vibe             & \texttt{2.26.1}          & 0.7 / 0.07 / 2.1 \\
\modelicon{deepseek} DeepSeek-V4.1-Flash & DeepSeek Harness & \texttt{0.2.1rc2}        & 0.15 / 0.003 / 0.6 \\
\modelicon{zai} GLM-5.3-Flash          & ZCode            & \texttt{0.16.9}          & 0.15 / 0.03 / 0.5 \\
\modelicon{minimax} MiniMax-M3.1-Flash & MiniMax Code     & \texttt{0.6.3}           & 0.15 / 0.015 / 0.6 \\
\bottomrule
\end{tabular}%
}
\end{table}

%% file: tables/tool-interface.tex
\begin{table*}[!p]
\centering
\caption{\textbf{Agent tool interface across observation modes.} All 17 tools active in \benchmark, grouped by channel. \texttt{Mode} lists which observation settings expose each tool (\textit{Pixels}, \textit{Grid}, or \textit{Both}). On the 200 \textit{hard} tasks, grid tools are enabled on the 178 non-Sixel tasks, video tools on 151 tasks, and pointer tools ($^*$) only on mouse-enabled tasks (87 for \texttt{mouse\_click}, 25 for \texttt{mouse\_drag}).}
\label{tab:tools}
\scriptsize
\setlength{\tabcolsep}{4pt}
\renewcommand{\arraystretch}{1.08}
\begin{tabular}{@{}l>{\raggedright\arraybackslash}p{0.31\textwidth}l>{\raggedright\arraybackslash}p{0.42\textwidth}@{}}
\toprule
Tool & Key Arguments & Mode & Function \\
\midrule
\multicolumn{4}{@{}l}{\textit{Pixel observation tools}} \\
\texttt{current\_shot} & \textit{none} & Pixels, Both & Capture the live screen as a PNG screenshot with a sequential \texttt{capture\_index}. \\
\texttt{last\_k\_frames} & \texttt{k} (default 4, max 100) & Pixels, Both & Return the last $k$ agent-requested screenshots without taking a new frame. \\
\texttt{video\_start} & \texttt{fps} (5), \texttt{max\_seconds} (120, max 600) & Pixels, Both & Start recording the virtual display to an MP4 clip. \\
\texttt{video\_stop} & \texttt{frame\_fps} (optional) & Pixels, Both & Stop recording, return a reusable \texttt{artifact\_id}, and attach frames if within budget. \\
\texttt{video\_status} & \textit{none} & Pixels, Both & Report whether pixel recording is active, with duration and metadata. \\
\texttt{view\_video} & \texttt{artifact\_id}, \texttt{start\_time}, \texttt{end\_time}, \texttt{frame\_fps} & Pixels, Both & Inspect a time interval of a saved recording within the per-turn frame cap. \\
\midrule
\multicolumn{4}{@{}l}{\textit{2D character-grid observation tools}} \\
\texttt{observe\_grid} & \texttt{format} (\texttt{plain}, \texttt{grid}, \texttt{styled-grid}, \texttt{markup}, \texttt{json}), \texttt{settle} (true) & Grid, Both & Read the live screen as a character grid with cursor state and screen hash. \\
\texttt{last\_k\_grids} & \texttt{k} (default 4, max 100) & Grid, Both & Return the last $k$ agent-requested text grids in chronological order. \\
\texttt{grid\_video\_start} & \texttt{fps} (5), \texttt{max\_seconds} (120, max 600) & Grid, Both & Start recording the live character grid with colors and styles. \\
\texttt{grid\_video\_stop} & \texttt{frame\_fps} (opt.), \texttt{format} (\texttt{styled-grid}) & Grid, Both & Stop grid recording, return \texttt{artifact\_id}, and attach frames within the per-turn cap. \\
\texttt{grid\_video\_status} & \textit{none} & Grid, Both & Report whether grid recording is active, with duration and metadata. \\
\texttt{view\_grid\_video} & \texttt{artifact\_id}, \texttt{start\_time}, \texttt{end\_time}, \texttt{frame\_fps}, \texttt{format} & Grid, Both & Inspect a time interval of a saved grid recording within the per-turn cap. \\
\texttt{wait} & \texttt{mode} (\texttt{delay}, \texttt{idle}, \texttt{text}, \texttt{regex}, \texttt{change}), \texttt{timeout\_ms} (5000), \texttt{value}, \texttt{format} & Grid, Both & Wait up to 60\,s for a screen or timing condition and return the resulting grid. \\
\midrule
\multicolumn{4}{@{}l}{\textit{Action and termination tools}} \\
\texttt{keystroke} & \texttt{keys}, \texttt{delay\_ms} (20), \texttt{wait\_after} (0.2) & All & Send VimGolf-style keystrokes (max 200 semantic presses per call) to \texttt{xterm}. \\
\texttt{mouse\_click} & \texttt{(x, y, based\_on\_capture\_index)} or named \texttt{column}, \texttt{row} & All$^*$ & Move pointer and send one left click; returns a post-click screenshot in pixel mode. \\
\texttt{mouse\_drag} & \texttt{(start\_x/y, end\_x/y, idx)} or cells, \texttt{steps} (30), \texttt{duration\_ms} (400) & All$^*$ & Hold left button and drag with interpolated motion between distinct endpoints. \\
\texttt{finish} & \textit{none} & All & End the episode once and hand the sandbox to the hidden verifier. \\
\bottomrule
\end{tabular}
\end{table*}

%% file: terminalworld_multimodal.bbl
\begin{thebibliography}{73}
\providecommand{\natexlab}[1]{#1}
\providecommand{\url}[1]{\texttt{#1}}
\expandafter\ifx\csname urlstyle\endcsname\relax
  \providecommand{\doi}[1]{doi: #1}\else
  \providecommand{\doi}{doi: \begingroup \urlstyle{rm}\Url}\fi

\bibitem[Agrawal et~al.(2025)Agrawal, Schoop, Pan, Mahajan, Seff, Feng, Cheng, Teran, Gomez, Sundararajan, Huang, Swearngin, Moorthy, Nichols, and Toshev]{agrawal2025uinavbench}
Harsh Agrawal, Eldon Schoop, Xinlei Pan, Anuj Mahajan, Ari Seff, Di Feng, Ruijia Cheng, Andres Romero Mier~Y Teran, Esteban Gomez, Abhishek Sundararajan, Forrest Huang, Amanda Swearngin, Mohana Prasad~Sathya Moorthy, Jeff Nichols, and Alexander Toshev.
\newblock {UINavBench}: A framework for comprehensive evaluation of interactive digital agents.
\newblock In \emph{Proceedings of the IEEE/CVF International Conference on Computer Vision (ICCV)}, pages 23353--23363, 2025.

\bibitem[Ai et~al.(2026)Ai, Feng, Zhang, Sun, Li, Li, Chang, Wu, Wang, Zhai, and Zhang]{ai2026prosoftarena}
Jiaxin Ai, Yukang Feng, Fanrui Zhang, Jianwen Sun, Zizhen Li, Chuanhao Li, Yifan Chang, Wenxiao Wu, Ruoxi Wang, Mingliang Zhai, and Kaipeng Zhang.
\newblock {ProSoftArena}: Benchmarking hierarchical capabilities of multi-modal agents in professional software environments.
\newblock In \emph{{IEEE/CVF} Conference on Computer Vision and Pattern Recognition, {CVPR} 2026, Denver, CO, USA, June 3-7, 2026}, pages 34586--34595. Computer Vision Foundation, 2026.

\bibitem[{Anthropic}(2025)]{anthropic2025claudecode}
{Anthropic}.
\newblock {Claude Code}.
\newblock \url{https://github.com/anthropics/claude-code}, 2025.
\newblock Accessed: 2026-11-16.

\bibitem[{Anthropic}(2026)]{anthropic2026opus5}
{Anthropic}.
\newblock Introducing {Claude} {Opus} 5.
\newblock \url{https://www.anthropic.com/news/claude-opus-5}, 2026.
\newblock Accessed: 2026-11-16.

\bibitem[{Astropy Collaboration}(2022)]{astropy2022}
{Astropy Collaboration}.
\newblock The {Astropy} project: Sustaining and growing a community-oriented open-source project and the latest major release (v5.0) of the core package.
\newblock \emph{The Astrophysical Journal}, 935\penalty0 (2):\penalty0 167, 2022.

\bibitem[Berman et~al.(2000)Berman, Westbrook, Feng, Gilliland, Bhat, Weissig, Shindyalov, and Bourne]{berman2000pdb}
Helen~M. Berman, John Westbrook, Zukang Feng, Gary Gilliland, T.~N. Bhat, Helge Weissig, Ilya~N. Shindyalov, and Philip~E. Bourne.
\newblock The {Protein Data Bank}.
\newblock \emph{Nucleic Acids Research}, 28\penalty0 (1):\penalty0 235--242, 2000.

\bibitem[Bonatti et~al.(2025)Bonatti, Zhao, Bonacci, Dupont, Abdali, Li, Lu, Wagle, Koishida, Bucker, Jang, and Hui]{bonatti2025windows_agent_arena}
Rogerio Bonatti, Dan Zhao, Francesco Bonacci, Dillon Dupont, Sara Abdali, Yinheng Li, Yadong Lu, Justin Wagle, Kazuhito Koishida, Arthur Bucker, Lawrence~Keunho Jang, and Zheng Hui.
\newblock {Windows Agent Arena}: Evaluating multi-modal {OS} agents at scale.
\newblock In \emph{Forty-second International Conference on Machine Learning, {ICML} 2025, Vancouver, BC, Canada, July 13-19, 2025}, pages 4874--4910. {PMLR} / OpenReview.net, 2025.

\bibitem[Cao et~al.(2024)Cao, Lei, Wu, Chen, Fu, Gao, Xiong, Zhang, Mao, Hu, Xie, Xu, Zhang, Wang, Sun, Yin, Xiong, Ni, Liu, Zhong, Chen, Yu, and Yu]{cao2024spider2v}
Ruisheng Cao, Fangyu Lei, Haoyuan Wu, Jixuan Chen, Yeqiao Fu, Hongcheng Gao, Xinzhuang Xiong, Hanchong Zhang, Yuchen Mao, Wenjing Hu, Tianbao Xie, Hongshen Xu, Danyang Zhang, Sida Wang, Ruoxi Sun, Pengcheng Yin, Caiming Xiong, Ansong Ni, Qian Liu, Victor Zhong, Lu Chen, Kai Yu, and Tao Yu.
\newblock {Spider2-V}: How far are multimodal agents from automating data science and engineering workflows?
\newblock In \emph{Advances in Neural Information Processing Systems 37: Annual Conference on Neural Information Processing Systems 2024, NeurIPS 2024, Vancouver, BC, Canada, December 10 - 15, 2024}, pages 107703--107744, 2024.

\bibitem[Chu et~al.(2026)Chu, Hu, Jiang, Zou, Li, Peng, O'Hearn, Barr, Harman, Sarro, and Ye]{chu2026terminalworld}
Zhaoyang Chu, Jiarui Hu, Xingyu Jiang, Pengyu Zou, Han Li, Chao Peng, Peter O'Hearn, Earl~T. Barr, Mark Harman, Federica Sarro, and He Ye.
\newblock {TerminalWorld}: Benchmarking agents on real-world terminal tasks.
\newblock In \emph{Advances in Neural Information Processing Systems (NeurIPS)}, 2026.

\bibitem[Dai et~al.(2026)Dai, Qi, Liu, Li, Chen, Dou, Zeng, Kang, Sun, Wang, Zhou, Wang, Du, Bo, Lin, Yuan, Lu, Dillmann, Shi, Su, Xin, Liu, Wang, Huang, Zhang, Nie, Yang, Tang, Li, Xuan, and Liu]{dai2026osworldscience}
Dingyuan Dai, Heli Qi, Lei Liu, Yinxi Li, Baiding Chen, Zijun Dou, Qingcheng Zeng, Qi Kang, Oliver Sun, Eric Wang, Bo Zhou, Haixin Wang, Yufan Du, Shi Bo, Ruihan Lin, Mengqi Yuan, Dunjie Lu, Steven Dillmann, Yiming Shi, Tina Su, Amy Xin, Minghao Liu, Xi Wang, Xu Huang, Ge Zhang, Pengyu Nie, Zhen Yang, Jie Tang, Juanzi Li, Weihao Xuan, and Tianyu Liu.
\newblock {OSWorld-Science}: A benchmark of computer use agents for learning and using scientific software.
\newblock \emph{CoRR}, abs/2609.39903, 2026.

\bibitem[{DeepSeek-AI}(2026)]{deepseek2026v41flash}
{DeepSeek-AI}.
\newblock {DeepSeek-V4.1-Flash}: Pushing the limits of {KV} cache compression.
\newblock \emph{CoRR}, abs/2609.19969, 2026.

\bibitem[Deng et~al.(2023)Deng, Gu, Zheng, Chen, Stevens, Wang, Sun, and Su]{deng2023mind2web}
Xiang Deng, Yu Gu, Boyuan Zheng, Shijie Chen, Samuel Stevens, Boshi Wang, Huan Sun, and Yu Su.
\newblock {Mind2Web}: Towards a generalist agent for the web.
\newblock In \emph{Advances in Neural Information Processing Systems 36: Annual Conference on Neural Information Processing Systems 2023, NeurIPS 2023, New Orleans, LA, USA, December 10 - 16, 2023}, pages 28091--28114, 2023.

\bibitem[{Digital Equipment Corporation}(1988)]{dec1988sixel}
{Digital Equipment Corporation}.
\newblock \emph{{VT330/VT340} Programmer Reference Manual, Volume 2: Graphics Programming}.
\newblock Digital Equipment Corporation, second edition, 1988.
\newblock EK-VT3XX-GP-002, Chapter 14: Sixel Graphics.

\bibitem[Echols et~al.(2003)Echols, Milburn, and Gerstein]{echols2003molmovdb}
Nathaniel Echols, Duncan Milburn, and Mark Gerstein.
\newblock {MolMovDB}: analysis and visualization of conformational change and structural flexibility.
\newblock \emph{Nucleic Acids Research}, 31\penalty0 (1):\penalty0 478--482, 2003.

\bibitem[{Ecma International}(1991)]{ecma48}
{Ecma International}.
\newblock {ECMA-48}: Control functions for coded character sets.
\newblock Technical report, Ecma International, 1991.
\newblock Also published as ISO/IEC 6429.

\bibitem[Gao et~al.(2024)Gao, Ji, Bai, Ouyang, Li, Mao, Wu, Zhang, Wang, Guo, Wang, Zhou, and Shou]{gao2024assistgui}
Difei Gao, Lei Ji, Zechen Bai, Mingyu Ouyang, Peiran Li, Dongxing Mao, Qinchen Wu, Weichen Zhang, Peiyi Wang, Xiangwu Guo, Hengxu Wang, Luowei Zhou, and Mike~Zheng Shou.
\newblock {AssistGUI}: Task-oriented {PC} graphical user interface automation.
\newblock In \emph{Proceedings of the IEEE/CVF Conference on Computer Vision and Pattern Recognition (CVPR)}, pages 13289--13298, 2024.

\bibitem[Garrison(2019)]{garrison2019awesometuis}
Justin Garrison.
\newblock {Awesome TUIs}.
\newblock \url{https://github.com/rothgar/awesome-tuis}, 2019.
\newblock Accessed: 2026-11-16.

\bibitem[{Google DeepMind}(2026)]{google2026gemini4argon}
{Google DeepMind}.
\newblock Introducing {Gemini} 4 {Argon}.
\newblock \url{https://blog.google/innovation-and-ai/models-and-research/gemini-models/gemini-4-argon/}, 2026.
\newblock Accessed: 2026-11-16.

\bibitem[Gou et~al.(2025)Gou, Wang, Zheng, Xie, Chang, Shu, Sun, and Su]{gou2025uground}
Boyu Gou, Demi~Ruohan Wang, Boyuan Zheng, Yanan Xie, Cheng Chang, Yiheng Shu, Huan Sun, and Yu Su.
\newblock Navigating the digital world as humans do: Universal visual grounding for {GUI} agents.
\newblock In \emph{The Thirteenth International Conference on Learning Representations, {ICLR} 2025, Singapore, April 24-28, 2025}, pages 30851--30883. OpenReview.net, 2025.

\bibitem[Goyal(2026)]{goyal2026kittygraphics}
Kovid Goyal.
\newblock Terminal graphics protocol.
\newblock \url{https://sw.kovidgoyal.net/kitty/graphics-protocol/}, 2026.
\newblock Accessed: 2026-11-16.

\bibitem[Gu et~al.(2025)Gu, Huang, Je, Yang, and Guibas]{gu2025blendergym}
Yunqi Gu, Ian Huang, Jihyeon Je, Guandao Yang, and Leonidas Guibas.
\newblock {BlenderGym}: Benchmarking foundational model systems for graphics editing.
\newblock In \emph{Proceedings of the IEEE/CVF Conference on Computer Vision and Pattern Recognition (CVPR)}, pages 18574--18583, 2025.

\bibitem[Heo et~al.(2026)Heo, Kim, Kwon, Kim, Park, Lee, and Ok]{heo2026mmtb}
Chiyeong Heo, Jaechang Kim, Junhyuk Kwon, Hoyoung Kim, Dongmin Park, Jonghyun Lee, and Jungseul Ok.
\newblock {MMTB}: Evaluating terminal agents on multimedia-file tasks.
\newblock \emph{CoRR}, abs/2605.10966, 2026.

\bibitem[Herrero et~al.(2016)Herrero, Muffato, Beal, Fitzgerald, Gordon, Pignatelli, Vilella, Searle, Amode, Brent, Spooner, Kulesha, Yates, and Flicek]{herrero2016ensemblcompara}
Javier Herrero, Matthieu Muffato, Kathryn Beal, Stephen Fitzgerald, Leo Gordon, Miguel Pignatelli, Albert~J. Vilella, Stephen M.~J. Searle, Ridwan Amode, Simon Brent, William Spooner, Eugene Kulesha, Andrew Yates, and Paul Flicek.
\newblock {Ensembl} comparative genomics resources.
\newblock \emph{Database}, 2016:\penalty0 bav096, 2016.

\bibitem[Hong et~al.(2024)Hong, Wang, Lv, Xu, Yu, Ji, Wang, Wang, Dong, Ding, and Tang]{hong2024cogagent}
Wenyi Hong, Weihan Wang, Qingsong Lv, Jiazheng Xu, Wenmeng Yu, Junhui Ji, Yan Wang, Zihan Wang, Yuxiao Dong, Ming Ding, and Jie Tang.
\newblock {CogAgent}: A visual language model for {GUI} agents.
\newblock In \emph{Proceedings of the IEEE/CVF Conference on Computer Vision and Pattern Recognition (CVPR)}, pages 14281--14290, 2024.

\bibitem[III(2022)]{johnson2022cccbdb}
Russell D.~Johnson III.
\newblock {NIST} computational chemistry comparison and benchmark database, {NIST} standard reference database number 101.
\newblock \url{https://cccbdb.nist.gov/}, 2022.

\bibitem[Jia et~al.(2026)Jia, Yue, Huang, Qin, Liu, Lin, You, and Zhai]{jia2026asciieval}
Qi Jia, Xiang Yue, Shanshan Huang, Ziheng Qin, Yizhu Liu, Bill~Yuchen Lin, Yang You, and Guangtao Zhai.
\newblock {ASCIIEval}: Benchmarking models' visual perception in text strings via {ASCII} art.
\newblock In \emph{The Fourteenth International Conference on Learning Representations, {ICLR} 2026, Rio de Janeiro, Brazil, April 23-27, 2026}, pages 61322--61347. proceedings.iclr.cc, 2026.

\bibitem[Jimenez et~al.(2024)Jimenez, Yang, Wettig, Yao, Pei, Press, and Narasimhan]{jimenez2024swebench}
Carlos~E. Jimenez, John Yang, Alexander Wettig, Shunyu Yao, Kexin Pei, Ofir Press, and Karthik Narasimhan.
\newblock {SWE-bench}: Can language models resolve real-world {GitHub} issues?
\newblock In \emph{The Twelfth International Conference on Learning Representations, {ICLR} 2024, Vienna, Austria, May 7-11, 2024}, pages 54107--54157. OpenReview.net, 2024.

\bibitem[Kabor{\'e} et~al.(2023)Kabor{\'e}, Barr, Klein, and Bissyand{\'e}]{kabore2023codegrid}
Abdoul~Kader Kabor{\'e}, Earl~T. Barr, Jacques Klein, and Tegawend{\'e}~F. Bissyand{\'e}.
\newblock {CodeGrid}: A grid representation of code.
\newblock In \emph{Proceedings of the 32nd ACM SIGSOFT International Symposium on Software Testing and Analysis (ISSTA)}, pages 1357--1369, 2023.

\bibitem[Kapoor et~al.(2024)Kapoor, Butala, Russak, Koh, Kamble, AlShikh, and Salakhutdinov]{kapoor2024omniact}
Raghav Kapoor, Yash~Parag Butala, Melisa Russak, Jing~Yu Koh, Kiran Kamble, Waseem AlShikh, and Ruslan Salakhutdinov.
\newblock {OmniACT}: A dataset and benchmark for enabling multimodal generalist autonomous agents for desktop and web.
\newblock In \emph{Computer Vision -- {ECCV} 2024}, pages 161--178. Springer, 2024.

\bibitem[Kim et~al.(2025)Kim, Chen, Cheng, Gindulyte, He, He, Li, Shoemaker, Thiessen, Yu, Zaslavsky, Zhang, and Bolton]{kim2025pubchem}
Sunghwan Kim, Jie Chen, Tiejun Cheng, Asta Gindulyte, Jia He, Siqian He, Qingliang Li, Benjamin~A. Shoemaker, Paul~A. Thiessen, Bo Yu, Leonid Zaslavsky, Jian Zhang, and Evan~E. Bolton.
\newblock {PubChem} 2025 update.
\newblock \emph{Nucleic Acids Research}, 53\penalty0 (D1):\penalty0 D1516--D1525, 2025.

\bibitem[{Kimi Team}(2026)]{kimi2026kimik3}
{Kimi Team}.
\newblock {Kimi K3}: Open frontier intelligence.
\newblock \emph{CoRR}, abs/2607.24653, 2026.

\bibitem[Koh et~al.(2024)Koh, Lo, Jang, Duvvur, Lim, Huang, Neubig, Zhou, Salakhutdinov, and Fried]{koh2024visualwebarena}
Jing~Yu Koh, Robert Lo, Lawrence Jang, Vikram Duvvur, Ming Lim, Po{-}Yu Huang, Graham Neubig, Shuyan Zhou, Russ Salakhutdinov, and Daniel Fried.
\newblock {VisualWebArena}: Evaluating multimodal agents on realistic visual web tasks.
\newblock In \emph{Proceedings of the 62nd Annual Meeting of the Association for Computational Linguistics (Volume 1: Long Papers)}, pages 881--905. Association for Computational Linguistics, 2024.

\bibitem[Krissinel and Henrick(2007)]{krissinel2007pisa}
Evgeny Krissinel and Kim Henrick.
\newblock Inference of macromolecular assemblies from crystalline state.
\newblock \emph{Journal of Molecular Biology}, 372\penalty0 (3):\penalty0 774--797, 2007.

\bibitem[Landrum et~al.(2020)Landrum, Chitipiralla, Brown, Chen, Gu, Hart, Hoffman, Jang, Kaur, Liu, Lyoshin, Maddipatla, Maiti, Mitchell, O'Leary, Riley, Shi, Zhou, Schneider, Maglott, Holmes, and Kattman]{landrum2020clinvar}
Melissa~J. Landrum, Shanmuga Chitipiralla, Garth~R. Brown, Chao Chen, Baoshan Gu, Jennifer Hart, Douglas Hoffman, Wonhee Jang, Kuljeet Kaur, Chunlei Liu, Vitaly Lyoshin, Zenith Maddipatla, Rama Maiti, Joseph Mitchell, Nuala O'Leary, George~R. Riley, Wenyao Shi, George Zhou, Valerie Schneider, Donna Maglott, J.~Bradley Holmes, and Brandi~L. Kattman.
\newblock {ClinVar}: improvements to accessing data.
\newblock \emph{Nucleic Acids Research}, 48\penalty0 (D1):\penalty0 D835--D844, 2020.

\bibitem[Lin et~al.(2025)Lin, Li, Gao, Yang, Wu, Bai, Lei, Wang, and Shou]{lin2025showui}
Kevin~Qinghong Lin, Linjie Li, Difei Gao, Zhengyuan Yang, Shiwei Wu, Zechen Bai, Stan~Weixian Lei, Lijuan Wang, and Mike~Zheng Shou.
\newblock {ShowUI}: One vision-language-action model for {GUI} visual agent.
\newblock In \emph{Proceedings of the IEEE/CVF Conference on Computer Vision and Pattern Recognition (CVPR)}, pages 19498--19508, 2025.

\bibitem[Liu et~al.(2026)Liu, Pan, Gao, Yang, Shi, Liu, Wu, and Li]{liu2026dynamicguibench}
Enqi Liu, Liyuan Pan, Zhi Gao, Yan Yang, Chenrui Shi, Yang Liu, Jingrong Wu, and Qing Li.
\newblock Benchmarking and improving {GUI} agents in high-dynamic environments.
\newblock \emph{CoRR}, abs/2604.25380, 2026.

\bibitem[Liu et~al.(2024)Liu, Yu, Zhang, Xu, Lei, Lai, Gu, Ding, Men, Yang, Zhang, Deng, Zeng, Du, Zhang, Shen, Zhang, Su, Sun, Huang, Dong, and Tang]{liu2024agentbench}
Xiao Liu, Hao Yu, Hanchen Zhang, Yifan Xu, Xuanyu Lei, Hanyu Lai, Yu Gu, Hangliang Ding, Kaiwen Men, Kejuan Yang, Shudan Zhang, Xiang Deng, Aohan Zeng, Zhengxiao Du, Chenhui Zhang, Sheng Shen, Tianjun Zhang, Yu Su, Huan Sun, Minlie Huang, Yuxiao Dong, and Jie Tang.
\newblock {AgentBench}: Evaluating {LLMs} as agents.
\newblock In \emph{The Twelfth International Conference on Learning Representations, {ICLR} 2024, Vienna, Austria, May 7-11, 2024}, pages 52989--53046. OpenReview.net, 2024.

\bibitem[Lu et~al.(2025)Lu, Shao, Liu, Du, Meng, Li, Chen, Huang, Zhang, and Luo]{lu2025guiodyssey}
Quanfeng Lu, Wenqi Shao, Zitao Liu, Lingxiao Du, Fanqing Meng, Boxuan Li, Botong Chen, Siyuan Huang, Kaipeng Zhang, and Ping Luo.
\newblock {GUIOdyssey}: A comprehensive dataset for cross-app {GUI} navigation on mobile devices.
\newblock In \emph{2025 IEEE/CVF International Conference on Computer Vision (ICCV)}, pages 22404--22414. IEEE, 2025.

\bibitem[Magne et~al.(2026)Magne, Awadalla, Wang, Xu, Belofsky, Hu, Kim, Schmidt, Gkioxari, Kautz, Yue, Choi, Zhu, and Fan]{magne2026nitrogen}
Lo{\"\i}c Magne, Anas Awadalla, Guanzhi Wang, Yinzhen Xu, Joshua Belofsky, Fengyuan Hu, Joohwan Kim, Ludwig Schmidt, Georgia Gkioxari, Jan Kautz, Yisong Yue, Yejin Choi, Yuke Zhu, and Linxi Fan.
\newblock {NitroGen}: An open foundation model for generalist gaming agents.
\newblock In \emph{Proceedings of the IEEE/CVF Conference on Computer Vision and Pattern Recognition (CVPR)}, pages 21511--21521, 2026.

\bibitem[Merrill et~al.(2026)Merrill, Shaw, Carlini, Li, Raj, Bercovich, Shi, Shin, Walshe, Buchanan, Shen, Ye, Lin, Poulos, Wang, Nezhurina, Lu, Menis{-}Mastromichalakis, Xu, Chen, Liu, Zhang, Chen, Kashyap, Uslu, Li, Wu, Yan, Bian, Sharma, Sun, Dillmann, Anand, Lanpouthakoun, Koopah, Hu, Guha, Dreiman, Zhu, Krauth, Zhong, Muennighoff, Amanfu, Tan, Pimpalgaonkar, Aggarwal, Lin, Lan, Zhao, Liang, Wang, Wang, Zhou, Heineman, Liu, Trivedi, Yang, Lin, Shetty, Yang, Omi, Raoof, Li, Zhuo, Lin, Dai, Wang, Chai, Zhou, Wahdany, She, Hu, Dong, Zhu, Cui, Saiyed, Kolbeinsson, Rytting, Marten, Wang, Jitsev, Dimakis, Konwinski, and Schmidt]{merrill2026terminalbench}
Mike~A. Merrill, Alexander~Glenn Shaw, Nicholas Carlini, Boxuan Li, Harsh Raj, Ivan Bercovich, Lin Shi, Jeong~Yeon Shin, Thomas Walshe, Estefany~Kelly Buchanan, Junhong Shen, Guanghao Ye, Haowei Lin, Jason Poulos, Maoyu Wang, Marianna Nezhurina, Di Lu, Orfeas Menis{-}Mastromichalakis, Zhiwei Xu, Zizhao Chen, Yue Liu, Robert Zhang, Leon~Liangyu Chen, Anurag Kashyap, Jan{-}Lucas Uslu, Jeffrey Li, Jianbo Wu, Minghao Yan, Song Bian, Vedang Sharma, Ke Sun, Steven Dillmann, Akshay Anand, Andrew Lanpouthakoun, Bardia Koopah, Changran Hu, Etash~Kumar Guha, Gabriel H.~S. Dreiman, Jiacheng Zhu, Karl Krauth, Li Zhong, Niklas Muennighoff, Robert Amanfu, Shangyin Tan, Shreyas Pimpalgaonkar, Tushar Aggarwal, Xiangning Lin, Xin Lan, Xuandong Zhao, Yiqing Liang, Yuanli Wang, Zilong Wang, Changzhi Zhou, David Heineman, Hange Liu, Harsh Trivedi, John Yang, Junhong Lin, Manish Shetty, Michael Yang, Nabil Omi, Negin Raoof, Shanda Li, Terry~Yue Zhuo, Wuwei Lin, Yiwei Dai, Yuxin Wang, Wenhao Chai, Shang Zhou, Dariush Wahdany, Ziyu She, Jiaming Hu, Zhikang Dong, Yuxuan Zhu, Sasha Cui, Ahson Saiyed, Arinbj{\"{o}}rn Kolbeinsson, Christopher~Michael Rytting, Ryan Marten, Yixin Wang, Jenia Jitsev, Alex Dimakis, Andy Konwinski, and Ludwig Schmidt.
\newblock {Terminal-Bench}: Benchmarking agents on hard, realistic tasks in command line interfaces.
\newblock In \emph{The Fourteenth International Conference on Learning Representations, {ICLR} 2026, Rio de Janeiro, Brazil, April 23-27, 2026}, pages 40903--40986. proceedings.iclr.cc, 2026.

\bibitem[{Meta}(2026{\natexlab{a}})]{meta2026musespark13}
{Meta}.
\newblock Introducing {Muse} {Spark} 1.3.
\newblock \url{https://research.meta.ai/blog/introducing-muse-spark-1-3}, 2026{\natexlab{a}}.
\newblock Accessed: 2026-11-17.

\bibitem[{Meta}(2026{\natexlab{b}})]{meta2026musewonder}
{Meta}.
\newblock {Muse} {Wonder}: A frontier model for personal and professional {AI} agents.
\newblock \url{https://research.meta.ai/blog/muse-wonder}, 2026{\natexlab{b}}.
\newblock Accessed: 2026-11-17.

\bibitem[{MiniMax}(2026)]{minimax2026m31flash}
{MiniMax}.
\newblock {MiniMax} {M3.1} {Flash}: Redefining agent performance and cost.
\newblock \url{https://www.minimax.io/blog/minimax-m31f}, 2026.
\newblock Accessed: 2026-11-17.

\bibitem[{Mistral AI}(2026)]{mistral2026large4}
{Mistral AI}.
\newblock {Mistral} {Large} 4 ({Le} {Chonk}) is now open weight.
\newblock \url{https://mistral.ai/news/mistral-large-4-oss/}, 2026.
\newblock Accessed: 2026-11-17.

\bibitem[Mistry et~al.(2021)Mistry, Chuguransky, Williams, Qureshi, Salazar, Sonnhammer, Tosatto, Paladin, Raj, Richardson, Finn, and Bateman]{mistry2021pfam}
Jaina Mistry, Sara Chuguransky, Lowri Williams, Matloob Qureshi, Gustavo~A. Salazar, Erik L.~L. Sonnhammer, Silvio C.~E. Tosatto, Lisanna Paladin, Shriya Raj, Lorna~J. Richardson, Robert~D. Finn, and Alex Bateman.
\newblock {Pfam}: The protein families database in 2021.
\newblock \emph{Nucleic Acids Research}, 49\penalty0 (D1):\penalty0 D412--D419, 2021.

\bibitem[Ong et~al.(2025)Ong, Almahairi, Wu, Chiang, Wu, Gonzalez, Kadous, and Stoica]{ong2025routellm}
Isaac Ong, Amjad Almahairi, Vincent Wu, Wei-Lin Chiang, Tianhao Wu, Joseph~E. Gonzalez, M.~Waleed Kadous, and Ion Stoica.
\newblock {RouteLLM}: Learning to route {LLMs} with preference data.
\newblock In \emph{The Thirteenth International Conference on Learning Representations (ICLR)}, 2025.

\bibitem[{OpenAI}(2025)]{openai2025codex}
{OpenAI}.
\newblock {Codex CLI}.
\newblock \url{https://github.com/openai/codex}, 2025.
\newblock Accessed: 2026-11-16.

\bibitem[{OpenAI}(2026{\natexlab{a}})]{openai2026gpt61sol}
{OpenAI}.
\newblock Introducing {GPT-6.1} {Sol}.
\newblock \url{https://openai.com/index/introducing-gpt-6-1-sol/}, 2026{\natexlab{a}}.
\newblock Accessed: 2026-11-17.

\bibitem[{OpenAI}(2026{\natexlab{b}})]{openai2026gpt6astra}
{OpenAI}.
\newblock {GPT-6} {Astra}: A new generation of intelligence.
\newblock \url{https://openai.com/index/gpt-6-astra/}, 2026{\natexlab{b}}.
\newblock Accessed: 2026-11-16.

\bibitem[Paglieri et~al.(2025)Paglieri, Cupia{\l}, Coward, Piterbarg, Wo{\l}czyk, Khan, Pignatelli, Kuci{\'{n}}ski, Pinto, Fergus, Foerster, Parker{-}Holder, and Rockt{\"{a}}schel]{paglieri2025balrog}
Davide Paglieri, Bart{\l}omiej Cupia{\l}, Samuel Coward, Ulyana Piterbarg, Maciej Wo{\l}czyk, Akbir Khan, Eduardo Pignatelli, {\L}ukasz Kuci{\'{n}}ski, Lerrel Pinto, Rob Fergus, Jakob~Nicolaus Foerster, Jack Parker{-}Holder, and Tim Rockt{\"{a}}schel.
\newblock {BALROG}: Benchmarking agentic {LLM} and {VLM} reasoning on games.
\newblock In \emph{The Thirteenth International Conference on Learning Representations, {ICLR} 2025, Singapore, April 24-28, 2025}, pages 96666--96702. OpenReview.net, 2025.

\bibitem[Rawles et~al.(2025)Rawles, Clinckemaillie, Chang, Waltz, Lau, Fair, Li, Bishop, Li, Campbell{-}Ajala, Toyama, Berry, Tyamagundlu, Lillicrap, and Riva]{rawles2025androidworld}
Christopher Rawles, Sarah Clinckemaillie, Yifan Chang, Jonathan Waltz, Gabrielle Lau, Marybeth Fair, Alice Li, William~E. Bishop, Wei Li, Folawiyo Campbell{-}Ajala, Daniel~Kenji Toyama, Robert~James Berry, Divya Tyamagundlu, Timothy~P. Lillicrap, and Oriana Riva.
\newblock {AndroidWorld}: {A} dynamic benchmarking environment for autonomous agents.
\newblock In \emph{The Thirteenth International Conference on Learning Representations, {ICLR} 2025, Singapore, April 24-28, 2025}, pages 406--441. OpenReview.net, 2025.

\bibitem[Ribeiro et~al.(2018)Ribeiro, Holliday, Furnham, Tyzack, Ferris, and Thornton]{ribeiro2018mcsa}
Ant{\'o}nio J.~M. Ribeiro, Gemma~L. Holliday, Nicholas Furnham, Jonathan~D. Tyzack, Katherine Ferris, and Janet~M. Thornton.
\newblock Mechanism and catalytic site atlas ({M-CSA}): a database of enzyme reaction mechanisms and active sites.
\newblock \emph{Nucleic Acids Research}, 46\penalty0 (D1):\penalty0 D618--D623, 2018.

\bibitem[Sillitoe et~al.(2021)Sillitoe, Bordin, Dawson, Waman, Ashford, Scholes, Pang, Woodridge, Rauer, Sen, Abbasian, Cornu, Lam, Berka, Varekova, Svobodova, Lees, and Orengo]{sillitoe2021cath}
Ian Sillitoe, Nicola Bordin, Natalie Dawson, Vaishali~P. Waman, Paul Ashford, Harry~M. Scholes, Camilla S.~M. Pang, Laurel Woodridge, Clemens Rauer, Neeladri Sen, Mahnaz Abbasian, Sean~Le Cornu, Su~Datt Lam, Karel Berka, Ivana~Huta{\v{r}}ov{\'a} Varekova, Radka Svobodova, Jon Lees, and Christine~A. Orengo.
\newblock {CATH}: increased structural coverage of functional space.
\newblock \emph{Nucleic Acids Research}, 49\penalty0 (D1):\penalty0 D266--D273, 2021.

\bibitem[Sun et~al.(2020)Sun, Zhang, Banerjee, Bao, Barbry, Blunt, Bogdanov, Booth, Chen, Cui, Eriksen, Gao, Guo, Hermann, Hermes, Koh, Koval, Lehtola, Li, Liu, Mardirossian, McClain, Motta, Mussard, Pham, Pulkin, Purwanto, Robinson, Ronca, Sayfutyarova, Scheurer, Schurkus, Smith, Sun, Sun, Upadhyay, Wagner, Wang, White, Whitfield, Williamson, Wouters, Yang, Yu, Zhu, Berkelbach, Sharma, Sokolov, and Chan]{sun2020pyscf}
Qiming Sun, Xing Zhang, Samragni Banerjee, Peng Bao, Marc Barbry, Nick~S. Blunt, Nikolay~A. Bogdanov, George~H. Booth, Jia Chen, Zhi-Hao Cui, Janus~J. Eriksen, Yang Gao, Sheng Guo, Jan Hermann, Matthew~R. Hermes, Kevin Koh, Peter Koval, Susi Lehtola, Zhendong Li, Junzi Liu, Narbe Mardirossian, James~D. McClain, Mario Motta, Bastien Mussard, Hung~Q. Pham, Artem Pulkin, Wirawan Purwanto, Paul~J. Robinson, Enrico Ronca, Elvira~R. Sayfutyarova, Maximilian Scheurer, Henry~F. Schurkus, James E.~T. Smith, Chong Sun, Shi-Ning Sun, Shiv Upadhyay, Lucas~K. Wagner, Xiao Wang, Alec White, James~Daniel Whitfield, Mark~J. Williamson, Sebastian Wouters, Jun Yang, Jason~M. Yu, Tianyu Zhu, Timothy~C. Berkelbach, Sandeep Sharma, Alexander~Yu. Sokolov, and Garnet Kin-Lic Chan.
\newblock Recent developments in the {PySCF} program package.
\newblock \emph{The Journal of Chemical Physics}, 153\penalty0 (2):\penalty0 024109, 2020.

\bibitem[Sun et~al.(2026)Sun, Liu, Ma, Ding, Xu, Yin, Zhao, Wu, Cheng, Liu, Wang, Li, Tang, Xie, Feng, Li, Kao, Wang, Qi, Kong, and Wu]{sun2026scienceboard}
Qiushi Sun, Zhoumianze Liu, Chang Ma, Zichen Ding, Fangzhi Xu, Zhangyue Yin, Haiteng Zhao, Zhenyu Wu, Kanzhi Cheng, Zhaoyang Liu, Jianing Wang, Qintong Li, Xiangru Tang, Tianbao Xie, Xiachong Feng, Xiang Li, Ben Kao, Wenhai Wang, Biqing Qi, Lingpeng Kong, and Zhiyong Wu.
\newblock {ScienceBoard}: Evaluating multimodal autonomous agents in realistic scientific workflows.
\newblock In \emph{The Fourteenth International Conference on Learning Representations, {ICLR} 2026, Rio de Janeiro, Brazil, April 23-27, 2026}, pages 75694--75731. proceedings.iclr.cc, 2026.

\bibitem[{Terminal Trove}(2023)]{terminaltrove}
{Terminal Trove}.
\newblock {Terminal Trove}.
\newblock \url{https://terminaltrove.com/list/}, 2023.
\newblock Accessed: 2026-11-16.

\bibitem[van Kempen et~al.(2024)van Kempen, Kim, Tumescheit, Mirdita, Lee, Gilchrist, S{\"o}ding, and Steinegger]{vankempen2024foldseek}
Michel van Kempen, Stephanie~S. Kim, Charlotte Tumescheit, Milot Mirdita, Jeongjae Lee, Cameron L.~M. Gilchrist, Johannes S{\"o}ding, and Martin Steinegger.
\newblock Fast and accurate protein structure search with {Foldseek}.
\newblock \emph{Nature Biotechnology}, 42\penalty0 (2):\penalty0 243--246, 2024.

\bibitem[{VimGolf}(2010)]{vimgolf}
{VimGolf}.
\newblock {VimGolf}.
\newblock \url{https://www.vimgolf.com/}, 2010.
\newblock Accessed: 2026-11-16.

\bibitem[Wang et~al.(2026)Wang, Wu, Xie, Ding, Yang, Li, Liu, Li, Dong, Chen, Wang, Zhao, Chen, Duan, Xie, Yang, Su, Yu, Zhang, Yue, Su, Zhu, Shen, Dai, and Wang]{wang2026mmbenchgui}
Xuehui Wang, Zhenyu Wu, JingJing Xie, Zichen Ding, Bowen Yang, Zehao Li, Zhaoyang Liu, Qingyun Li, Xuan Dong, Zhe Chen, Weiyun Wang, Xiangyu Zhao, Jixuan Chen, Haodong Duan, Tianbao Xie, Chenyu Yang, Shiqian Su, Yue Yu, Yanting Zhang, Xiangyu Yue, Weijie Su, Xizhou Zhu, Wei Shen, Jifeng Dai, and Wenhai Wang.
\newblock {MMBench-GUI}: A unified hierarchical evaluation framework for multi-platform {GUI} agents.
\newblock In \emph{Proceedings of the IEEE/CVF Conference on Computer Vision and Pattern Recognition (CVPR)}, pages 6239--6248, 2026.

\bibitem[{xAI}(2026)]{xai2026grok47}
{xAI}.
\newblock Introducing {Grok} 4.7.
\newblock \url{https://x.ai/news/grok-4-7}, 2026.
\newblock Accessed: 2026-11-17.

\bibitem[Xie et~al.(2024)Xie, Zhang, Chen, Li, Zhao, Cao, Hua, Cheng, Shin, Lei, Liu, Xu, Zhou, Savarese, Xiong, Zhong, and Yu]{xie2024osworld}
Tianbao Xie, Danyang Zhang, Jixuan Chen, Xiaochuan Li, Siheng Zhao, Ruisheng Cao, Toh~Jing Hua, Zhoujun Cheng, Dongchan Shin, Fangyu Lei, Yitao Liu, Yiheng Xu, Shuyan Zhou, Silvio Savarese, Caiming Xiong, Victor Zhong, and Tao Yu.
\newblock {OSWorld}: Benchmarking multimodal agents for open-ended tasks in real computer environments.
\newblock In \emph{Advances in Neural Information Processing Systems 37: Annual Conference on Neural Information Processing Systems 2024, NeurIPS 2024, Vancouver, BC, Canada, December 10 - 15, 2024}, pages 52040--52094, 2024.

\bibitem[Xu et~al.(2026)Xu, Xu, Yi, Yuan, Guang, Long, Chen, Wu, Yu, and Wang]{xu2026vsbench}
Zelai Xu, Zhexuan Xu, Xiangmin Yi, Huining Yuan, Mo Guang, Kaiwen Long, Xinlei Chen, Yi Wu, Chao Yu, and Yu Wang.
\newblock {VS-Bench}: Evaluating {VLMs} for strategic abilities in multi-agent environments.
\newblock In \emph{Proceedings of the IEEE/CVF Conference on Computer Vision and Pattern Recognition (CVPR)}, pages 21561--21572, 2026.

\bibitem[Yang et~al.(2023)Yang, Prabhakar, Narasimhan, and Yao]{yang2023intercode}
John Yang, Akshara Prabhakar, Karthik Narasimhan, and Shunyu Yao.
\newblock {InterCode}: Standardizing and benchmarking interactive coding with execution feedback.
\newblock In \emph{Advances in Neural Information Processing Systems 36: Annual Conference on Neural Information Processing Systems 2023, NeurIPS 2023, New Orleans, LA, USA, December 10 - 16, 2023}, pages 23826--23854, 2023.

\bibitem[Yang et~al.(2025)Yang, Jimenez, Zhang, Lieret, Yang, Wu, Press, Muennighoff, Synnaeve, Narasimhan, Yang, Wang, and Press]{yang2025swebenchmm}
John Yang, Carlos~E. Jimenez, Alex~L. Zhang, Kilian Lieret, Joyce Yang, Xindi Wu, Ori Press, Niklas Muennighoff, Gabriel Synnaeve, Karthik~R. Narasimhan, Diyi Yang, Sida~I. Wang, and Ofir Press.
\newblock {SWE-bench Multimodal}: Do {AI} systems generalize to visual software domains?
\newblock In \emph{The Thirteenth International Conference on Learning Representations, {ICLR} 2025, Singapore, April 24-28, 2025}, pages 2794--2829. OpenReview.net, 2025.

\bibitem[Yuan et~al.(2026)Yuan, Zhou, Xiong, Wu, Sun, Song, Cui, Wang, Wu, Li, Lu, Lu, Zhen, Wang, Deng, Yang, Chen, Zheng, Su, Yu, Zou, Agashe, L{\`{u}}, Kaur, Qi, Chen, Sala, Liu, Lin, Yu, Su, Reddy, Wang, Qi, Xie, and Yu]{yuan2026osworld2}
Mengqi Yuan, Zilong Zhou, Xinzhuang Xiong, Weiming Wu, Jiayang Sun, Jiamin Song, Kaiqian Cui, Bowen Wang, Haoyuan Wu, Yitong Li, Dunjie Lu, Haikong Lu, Qi Zhen, Xinyuan Wang, Jiaqi Deng, Yuhao Yang, Cheng Chen, Boyuan Zheng, Alex Su, Xiao Yu, Hao Zou, Saaket Agashe, Xing~Han L{\`{u}}, Manpreet Kaur, Zhengyang Qi, Vincent~Sunn Chen, Frederic Sala, Dayiheng Liu, Junyang Lin, Zhou Yu, Yu Su, Siva Reddy, Xin~Eric Wang, Peng Qi, Tianbao Xie, and Tao Yu.
\newblock {OSWorld 2.0}: Benchmarking computer use agents on long-horizon real-world tasks.
\newblock \emph{CoRR}, abs/2606.29537, 2026.

\bibitem[{Z.ai}(2026)]{zai2026glm53flash}
{Z.ai}.
\newblock {GLM-5.3-Flash}: Frontier intelligence, flash cost.
\newblock \url{https://z.ai/blog/glm-5.3-flash}, 2026.
\newblock Accessed: 2026-11-17.

\bibitem[Zhang et~al.(2026)Zhang, Zhu, Shi, Liu, and Tang]{zhang2026agentforesight}
Boxuan Zhang, Jianing Zhu, Zeru Shi, Dongfang Liu, and Ruixiang Tang.
\newblock {AgentForesight}: Online auditing for early failure prediction in multi-agent systems.
\newblock \emph{CoRR}, abs/2605.08715, 2026.

\bibitem[Zhang and Skolnick(2005)]{zhang2005tmalign}
Yang Zhang and Jeffrey Skolnick.
\newblock {TM-align}: a protein structure alignment algorithm based on the {TM-score}.
\newblock \emph{Nucleic Acids Research}, 33\penalty0 (7):\penalty0 2302--2309, 2005.

\bibitem[Zheng et~al.(2024)Zheng, Gou, Kil, Sun, and Su]{zheng2024seeact}
Boyuan Zheng, Boyu Gou, Jihyung Kil, Huan Sun, and Yu Su.
\newblock {GPT}-4{V}(ision) is a generalist web agent, if grounded.
\newblock In \emph{Proceedings of the 41st International Conference on Machine Learning, {ICML} 2024}, pages 61349--61385. PMLR, 2024.

\bibitem[Zhou and Jacobson(2016)]{zhou2016thingi10k}
Qingnan Zhou and Alec Jacobson.
\newblock {Thingi10K}: A dataset of 10,000 {3D}-printing models.
\newblock \emph{CoRR}, abs/1605.04797, 2016.

\bibitem[Zhou et~al.(2024)Zhou, Xu, Zhu, Zhou, Lo, Sridhar, Cheng, Ou, Bisk, Fried, Alon, and Neubig]{zhou2024webarena}
Shuyan Zhou, Frank~F. Xu, Hao Zhu, Xuhui Zhou, Robert Lo, Abishek Sridhar, Xianyi Cheng, Tianyue Ou, Yonatan Bisk, Daniel Fried, Uri Alon, and Graham Neubig.
\newblock {WebArena}: {A} realistic web environment for building autonomous agents.
\newblock In \emph{The Twelfth International Conference on Learning Representations, {ICLR} 2024, Vienna, Austria, May 7-11, 2024}, pages 15585--15606. OpenReview.net, 2024.

\bibitem[Zook et~al.(2016)Zook, Catoe, McDaniel, Vang, Spies, Sidow, Weng, Liu, Mason, Alexander, Henaff, McIntyre, Chandramohan, Chen, Jaeger, Moshrefi, Pham, Stedman, Liang, Saghbini, Dzakula, Hastie, Cao, Deikus, Schadt, Sebra, Bashir, Truty, Chang, Gulbahce, Zhao, Ghosh, Hyland, Fu, Chaisson, Xiao, Trow, Sherry, Zaranek, Ball, Bobe, Estep, Church, Marks, Kyriazopoulou-Panagiotopoulou, Zheng, Schnall-Levin, Ordonez, Mudivarti, Giorda, Sheng, Rypdal, and Salit]{zook2016giab}
Justin~M. Zook, David Catoe, Jennifer McDaniel, Lindsay Vang, Noah Spies, Arend Sidow, Ziming Weng, Yuling Liu, Christopher~E. Mason, Noah Alexander, Elizabeth Henaff, Alexa B.~R. McIntyre, Dhruva Chandramohan, Feng Chen, Erich Jaeger, Ali Moshrefi, Khoa Pham, William Stedman, Tiffany Liang, Michael Saghbini, Zeljko Dzakula, Alex Hastie, Han Cao, Gintaras Deikus, Eric Schadt, Robert Sebra, Ali Bashir, Rebecca~M. Truty, Christopher~C. Chang, Natali Gulbahce, Keyan Zhao, Srinka Ghosh, Fiona Hyland, Yutao Fu, Mark Chaisson, Chunlin Xiao, Jonathan Trow, Stephen~T. Sherry, Alexander~W. Zaranek, Madeleine Ball, Jason Bobe, Preston Estep, George~M. Church, Patrick Marks, Sofia Kyriazopoulou-Panagiotopoulou, Grace X.~Y. Zheng, Michael Schnall-Levin, Heather~S. Ordonez, Patrice~A. Mudivarti, Kristina Giorda, Ying Sheng, Karoline~Bjarnesdatter Rypdal, and Marc Salit.
\newblock Extensive sequencing of seven human genomes to characterize benchmark reference materials.
\newblock \emph{Scientific Data}, 3\penalty0 (1):\penalty0 160025, 2016.

\bibitem[Zou et~al.(2026)Zou, Deng, Zhang, Hu, Wang, Xing, Zhang, Zhang, Liu, Fei, Wang, and Ouyang]{zou2026labosbench}
Anqi Zou, Han Deng, Chengyu Zhang, Junquan Hu, Yu Wang, Yuxiang Xing, Aokai Zhang, Hanling Zhang, Zhaoyang Liu, Ben Fei, Zhihui Wang, and Wanli Ouyang.
\newblock {LabOSBench}: Benchmarking computer use agents for scientific instrument control.
\newblock \emph{CoRR}, abs/2606.16802, 2026.

\end{thebibliography}
